\documentclass[11pt]{article}

\usepackage[preprint]{acl}

\usepackage{microtype}
\usepackage{graphicx}
\usepackage{subcaption}
\usepackage{booktabs}
\usepackage{colortbl}
\usepackage{array}
\usepackage{multirow}
\usepackage{placeins}
\usepackage{fvextra}

\usepackage{amsmath}
\usepackage{amssymb}
\usepackage{pifont}
\usepackage{mathtools}
\usepackage[capitalize,noabbrev]{cleveref}

\usepackage{fontspec}
\newif\ifdraft
\drafttrue
\definecolor{todocolor}{rgb}{0.75,0.05,0.05}

\definecolor{sftcolor}{HTML}{6366F1}
\definecolor{gspocolor}{HTML}{10B981}
\definecolor{soupcolor}{HTML}{F43F5E}

\newcommand{\xmark}{\scalebox{0.85}{\ding{55}}}
\definecolor{gaingreen}{HTML}{22A06B}
\definecolor{lossred}{HTML}{E5484D}
\newcommand{\gainlo}{\cellcolor{gaingreen!15}}
\newcommand{\gainmid}{\cellcolor{gaingreen!32}}
\newcommand{\gainhi}{\cellcolor{gaingreen!52}}
\newcommand{\loss}{\cellcolor{lossred!22}}
\newcommand{\gainkey}[2]{{\setlength{\fboxsep}{1pt}\colorbox{#1}{#2}}}
\newcommand{\tg}[1]{\,{\scriptsize\color{black!60}(#1)}}
\newcommand{\rs}[3][]{\makebox[2.9em][r]{#2}\makebox[3.3em][l]{#1\tg{#3}}}
\newcommand{\smark}[1]{\tikzmark{#1}}
\newcommand{\souplinks}[1]{%
  \begin{tikzpicture}[remember picture, overlay]
    \coordinate (sr) at ([yshift=0.6ex]pic cs:#1-read);
    \coordinate (sa) at ([yshift=0.6ex]pic cs:#1-agent);
    \coordinate (ss) at ([yshift=0.6ex]pic cs:#1-soup);
    \coordinate (sg) at ([xshift=-5.5pt]sr);
    \draw[black!40, line width=0.45pt, rounded corners=1.2pt,
      -{Stealth[length=2.6pt, width=2.2pt]}]
      ([xshift=-1.2pt]sr) -- (sg) -- (sg |- ss) -- ([xshift=-1.2pt]ss);
    \draw[black!40, line width=0.45pt] ([xshift=-1.2pt]sa) -- (sg |- sa);
    \fill[black!40] (sg |- sa) circle (0.75pt);
  \end{tikzpicture}}
\AtBeginDocument{\tikzset{rid/.style={circle, draw=black!50, line width=0.35pt,
  inner sep=0pt, minimum size=7.8pt, font=\fontsize{5.6}{5.6}\selectfont\sffamily,
  text=black!80, fill=white}}}
\newcommand{\rid}[1]{\tikz[baseline=(rid.base)]\node[rid] (rid) {#1};}

\newcommand{\gemmaE}{Gemma-E4B}
\newcommand{\gemmaL}{Gemma-26B}
\newcommand{\qwen}{Qwen-35B}
\newcommand{\qwenS}{Qwen-4B}
\newcommand{\gemmaEfull}{Gemma-4-E4B}
\newcommand{\gemmaLfull}{Gemma-4-26B-A4B}
\newcommand{\qwenfull}{Qwen3.6-35B-A3B}
\newcommand{\qwenSfull}{Qwen3.5-4B}
\newcommand{\flash}{Gemini-3.8-Flash}
\newcommand{\carbon}{Gemini-4-Carbon}
\newcommand{\hydrogen}{Gemini-4-Hydrogen}
\newcommand{\wmt}{WOCR}
\newcommand{\wmtnl}{WOCR-NonLat}
\newcommand{\dev}{MDP-dev512}
\newcommand{\test}{MDP-test768}
\newcommand{\fphard}{FinePDFs-hard}
\newcommand{\lthard}{LongTail-Hard}
\newcommand{\tool}{\texttt{transform\_image}}

\newfontfamily\khmerfont[Script=Khmer]{NotoSansKhmer-Regular.ttf}
\newfontfamily\ethiopicfont[Script=Ethiopic]{NotoSansEthiopic-Regular.ttf}
\newfontfamily\myanmarfont[Script=Myanmar]{NotoSansMyanmar-Regular.ttf}
\newfontfamily\sinhalafont[Script=Sinhala]{NotoSansSinhala-Regular.ttf}
\newfontfamily\devanagarifont[Script=Devanagari]{NotoSansDevanagari-Regular.ttf}
\newcommand{\km}[1]{{\khmerfont #1}}
\newcommand{\am}[1]{{\ethiopicfont #1}}
\newcommand{\my}[1]{{\myanmarfont #1}}
\newcommand{\si}[1]{{\sinhalafont #1}}

\draftfalse
\graphicspath{{figures/}}
\usepackage{tikz}
\usetikzlibrary{arrows.meta,positioning,calc,tikzmark}

\newcommand{\excell}[4]{%
  \begin{minipage}[t]{0.192\textwidth}\centering
    \parbox[t][4.6cm][b]{\linewidth}{\centering
    \includegraphics[width=\linewidth,height=4.6cm,keepaspectratio]{#1}}\\[1pt]
    \scriptsize #2\\ #3\\ #4
\end{minipage}}
\newcommand{\ltcell}[4]{%
  \begin{minipage}[t]{0.243\textwidth}\centering
    \parbox[t][4.6cm][b]{\linewidth}{\centering
    \includegraphics[width=\linewidth,height=4.6cm,keepaspectratio]{#1}}\\[1pt]
    \scriptsize #2\\ #3\\ #4
\end{minipage}}

\makeatletter
\newcommand{\nonanon}[1]{\ifacl@anonymize\else#1\fi}
\makeatother
\newcommand{\repolink}{\href{https://github.com/google-research/wocr}{\texttt{github.com/google-research/wocr}}}

\title{PanGlyph: Expanding VLMs to the long tail of writing systems}

\author{
  Raphael Merx \qquad Richa Tiwari \qquad Trevor Cohn \qquad Raj Dabre \\
  Google Research
}

\begin{document}
\maketitle

\begin{abstract}
  Much of the world's writing lives in printed documents, which offer a breadth
  and quality of data that web pages sometimes lack. Yet most vision-language
  models (VLMs) read fewer than ten scripts well, and OCR evaluation rarely goes
  beyond Latin and Chinese. We introduce \wmt{}, a language-parallel OCR
  benchmark in 63 languages and 25 scripts, and a recipe that extends a VLM to
  25 scripts while improving how it reads hard pages with dense text,
  deformations or other artefacts. We fine-tune the vision encoder and language
  model on synthetic pages of the new scripts, separately train the model with
  reinforcement learning to use a tool that rotates, crops and enhances the
  image, and average the two models' weights to keep both skills. Applied to
  Gemma~4, the recipe raises character accuracy on the non-Latin subset of
  \wmt{} from 86.8\% to 95.9\%, on par with \flash{}, and improves
  tool-assisted reading of real document pages by 8 points. The gains carry over
  to real documents in low-resource scripts, to a smaller model and to another
  model family.
  \nonanon{\par\vspace{2pt}{\centering\small\repolink\par}}
\end{abstract}

\section{Introduction}
\label{sec:intro}

\begin{figure}[t]
  \centering
  \input{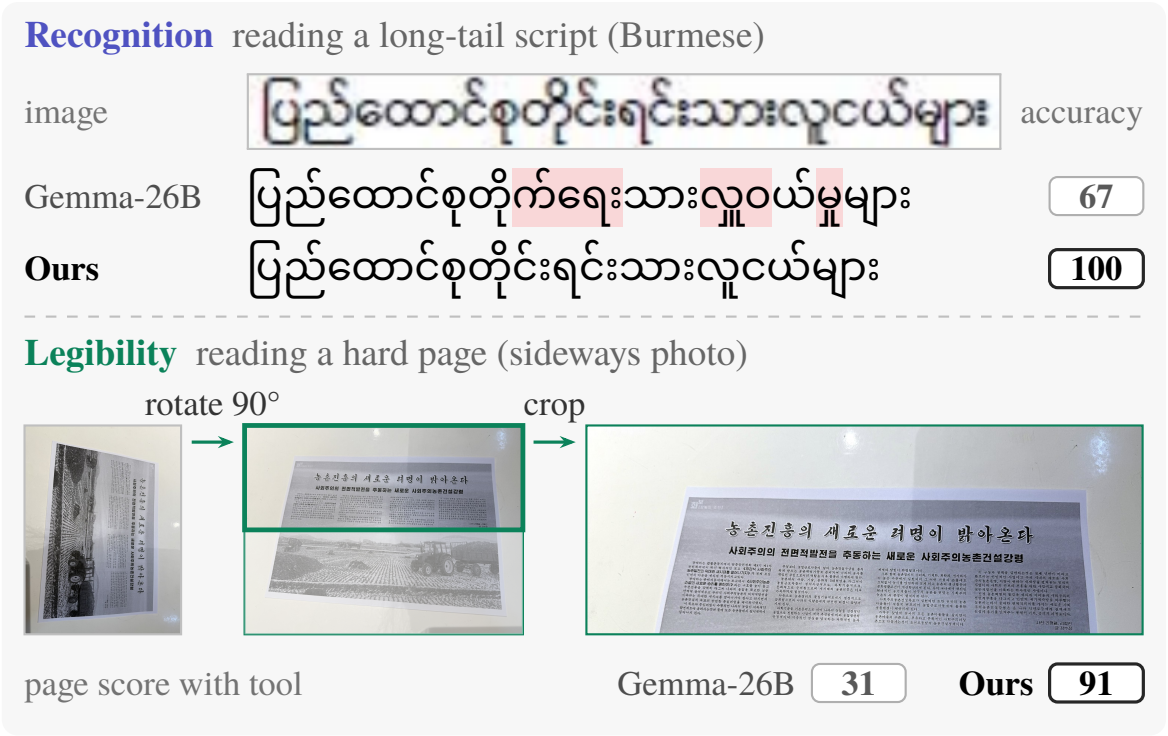}
  \caption{Two new skills. Top (recognition): on a line from
    a Burmese government document, the base \gemmaL{} misreads several
    syllables (red), while our model reads it exactly.
    Bottom (legibility):
    with the \tool{} tool, our model turns a sideways magazine photo
  upright and zooms into its text.}
  \label{fig:teaser}
\end{figure}

\begin{table*}[t]
  \centering
  {\scriptsize
    \setlength{\tabcolsep}{2.2pt}%
    \begin{tabular}{@{}lcccccl>{\raggedright\arraybackslash}p{4.75cm}@{}}
      \toprule
      Benchmark & Langs & Scripts & Parallel & Per lang & Unit & Source & Notes \\
      \midrule
      OCRBench v2 \citep{fu2025ocrbenchv2} & 2 & 2 & \xmark & -- & QA & real
      & en/zh; text localisation, tables, charts, handwriting \\
      OmniDocBench v1.7 \citep{ouyang2025omnidocbench} & 2 & 2 & \xmark & $\sim$760 & page
      & real, digital + scanned & en/zh PDF parsing: text, tables, formulas... \\
      MDPBench \citep{li2026mdpbench} & 17 & 8 & \xmark & 200 & page
      & real, digital + photo & zh/ar/hi/ja/ko/ru/th; text, tables, formulas \\
      MORE \citep{xu2026more} & 149 & 6$^\ast$ & \xmark & $\le$10 & element
      & real, digital & web PDFs; several langs have 0 text-recognition samples \\
      OmniParseBench \citep{datalab2026omniparsebench} & 92 & 33 & \xmark & $\sim$2
      & page & real, digital + scanned & 80/92 langs with $\le$5 docs; median 2 \\
      Churro \citep{semnani2025churro} & 29 & 14 & \xmark & 30--60
      & page & real, scanned & historical documents, print + handwriting \\
      MUDIDI \citep{setiawan-etal-2026-mudidi} & 30 & 20 & \xmark & 3
      & page & real, scanned & historical bilingual dictionaries \\
      GlotOCR \citep{kargaran2026glotocr} & -- & 158 & \xmark & $\le$100
      & line & synthetic & rendered sentences, per script (not per language) \\
      Nayana \citep{kolavi-etal-2025-nayana} & 10 & 9 & \checkmark & 500
      & page & synthetic & Indic; translated documents, re-rendered \\
      PM4Bench \citep{gao2026benchmarkingboostingmultilingualcapabilities} & 10 & 6
      & \checkmark & 100 & 20 lines & synthetic
      & synthetic lines of decreasing font size; part of VQA suite \\
      \midrule
      \wmt{} (ours) & 63 & 25 & \checkmark & 150 & page & synthetic
      & held-out fonts, controlled degradations \\
      \fphard{} (ours) & 31 & 24 & \xmark & 10 & page
      &
      \begin{tabular}[t]{@{}l@{}}real pages,\\ synthetic photographs
      \end{tabular}
      & folded, bent, rotated or tilted \\
      \bottomrule
  \end{tabular}}
  \caption{OCR benchmarks for VLMs. Parallel: same content in every
    language. Per lang: typical number of test samples per language (per
    script for GlotOCR); Unit: what one sample covers. $^\ast$Script groups
  (Latin, Cyrillic, Brahmic, Arabic, Chinese, other).}
  \label{tab:related}
\end{table*}

Books, newspapers, and document archives often exist
only on paper or as scans, requiring OCR to make them searchable and readable.
Libraries use OCR to index their digitised collections \citep{chiron2017impact},
companies to extract fields from invoices \citep{cui2021documentai}, and
assistive apps to read printed text aloud to blind and low-vision users
\citep{mowar2022accessibility}.
For many low-resource languages, a lot of written text is locked in
printed material \citep{van-esch-etal-2024-connecting}.
Documents are also valuable training data: PDFs hold long-form,
high-quality text from domains underrepresented on the web, such as education
and law, and adding them to web data improves pretraining
\citep{poznanski2025olmocr,kydlicek2025finepdfs}.

Vision-language models (VLMs) are increasingly used for OCR
\citep{wei2025deepseekocr,taghadouini2026lightonocr,zheng2026dotsmocr},
as they
offer flexibility over the output format: instead of a line-by-line transcription,
a VLM can return a structured document \citep{poznanski2025olmocr,li2026hunyuanocr15}.
VLMs have also become agentic:
they can call tools that crop, rotate or enhance an image, and read the
transformed image before answering \citep{wang2026agenticocr,hong2026deepeyesv2}.
Such tools help with hard pages: rotating straightens tilted text
\citep{li2025tirbench}, and cropping lets the model view a region at full
resolution, recovering detail that is lost when the page is
downscaled to fit the vision tower's token budget
\citep{gong2026pixeleyes}.

VLM reading, however, often performs poorly beyond a handful of scripts
\citep{kargaran2026glotocr,zhu2026beyondatomic}. The gap goes
largely unmeasured: most OCR benchmarks for VLMs cover only English and
Chinese
\citep{liu2024ocrbench,fu2025ocrbenchv2,ouyang2025omnidocbench,li2026puredocbench},
and multilingual ones cover few scripts or few pages per language
(\cref{tab:related}).

We decompose multilingual OCR into two skills (\cref{fig:teaser}): recognition (reading a wide variety
of glyphs across scripts) and legibility (reading hard pages, e.g.,~very dense
newspapers, or low-quality document photos).
From this, we ask two research questions:
\begin{itemize}
  \item[\textbf{RQ1}] How can we extend a VLM's reading ability to a large
    number of scripts and languages?
  \item[\textbf{RQ2}] How can we best leverage agentic capability on hard
    pages?
\end{itemize}

Our contributions are:
\begin{enumerate}
  \item \textbf{A multi-script benchmark.} \wmt{} is a language-parallel,
    page-level OCR benchmark covering 63 languages and 25 scripts
    (\cref{sec:eval}). We release it with its scoring and rendering
    code.\nonanon{\footnote{\repolink}}
  \item \textbf{A training recipe} combining improved glyph recognition via LoRA
    fine-tuning on synthetic pages, and improved legibility via reinforcement
    learning on hard pages, trained
    as two branches and merged via weight soup
    (\cref{sec:training}).
\end{enumerate}

\begin{figure}[t]
  \centering
  \includegraphics[width=\columnwidth]{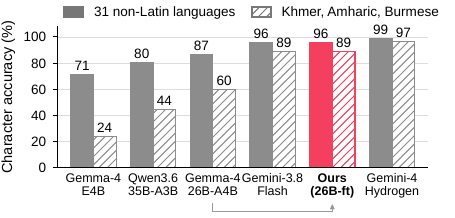}
  \caption{Mean character accuracy on the 31 non-Latin languages of \wmt{}, and on Khmer,
    Amharic and Burmese. Open
    models fall far behind on these three; our 26B fine-tune reads them as well
  as \flash{} on average.}
  \label{fig:wmt-models}
\end{figure}

Our final model lifts \gemmaLfull{} \citep{gemmateam2026gemma4} from 86.8 to
95.9 character accuracy (1\,$-$\,normalised edit distance over characters;
\cref{sec:eval}) on the 31 non-Latin languages of \wmt{},
matching \flash{} on this benchmark (\citealp{geminiteam2026flash38}; \cref{fig:wmt-models}).
The gains are largest on low-resource languages. In agentic reading,
helped by a \tool{} tool,
it also reads real digital and photographed document pages 8 points better
than the base model. It outperforms every open baseline we test
on the four main benchmarks we evaluate on.
Our gains carry over to real-document benchmarks in Khmer, Sinhala, Amharic
and Burmese (+11 to +29 points; \cref{sec:results}).
We show the recipe works for smaller models (\gemmaEfull{}) and other model
families (\qwenfull{}, \citealp{qwen2026qwen36} and \qwenSfull{};
\cref{app:qwen}).\footnote{We shorten these names to \gemmaL{}, \gemmaE{},
\qwen{} and \qwenS{} in the text; tables give the full names.}

\section{Related Work}
\label{sec:related}

\begin{figure*}[t]
  \centering
  \setlength{\tabcolsep}{1.5pt}
  \begin{tabular}{@{}cccccc@{}}
\multicolumn{3}{c}{\small \wmt{}: language-parallel, synthetic} &
\multicolumn{3}{c}{\small MDPBench: real documents} \\
\cmidrule(lr){1-3}\cmidrule(lr){4-6}
\includegraphics[height=2.95cm]{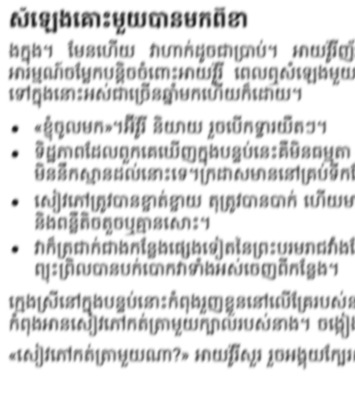} &
\includegraphics[height=2.95cm]{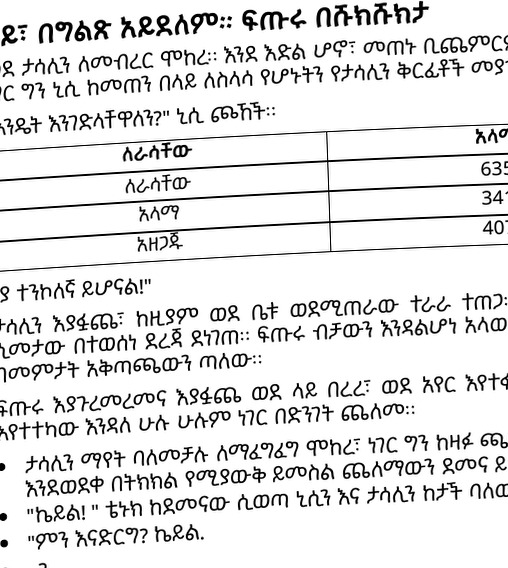} &
\includegraphics[height=2.95cm]{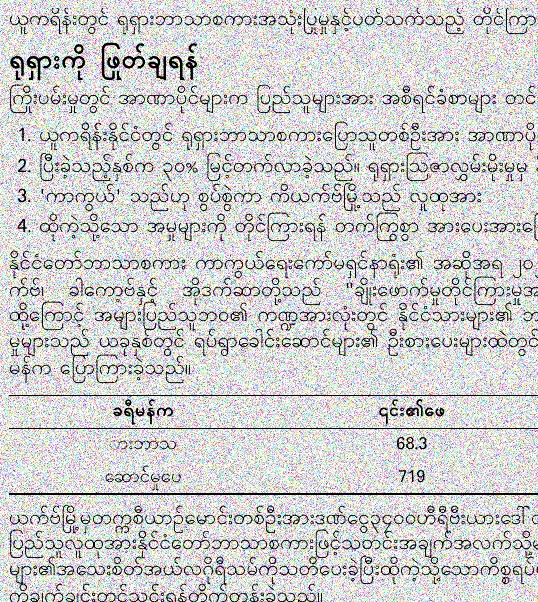} &
\includegraphics[height=2.95cm]{} &
\includegraphics[height=2.95cm]{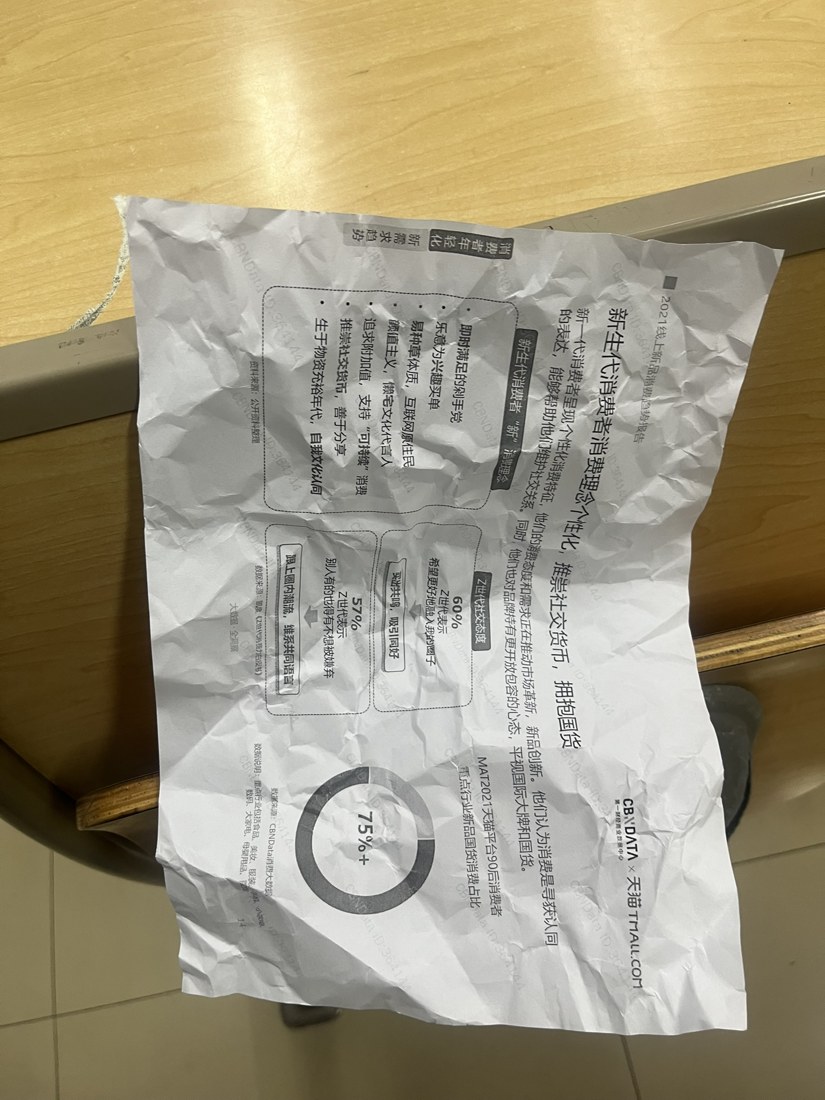} &
\includegraphics[height=2.95cm]{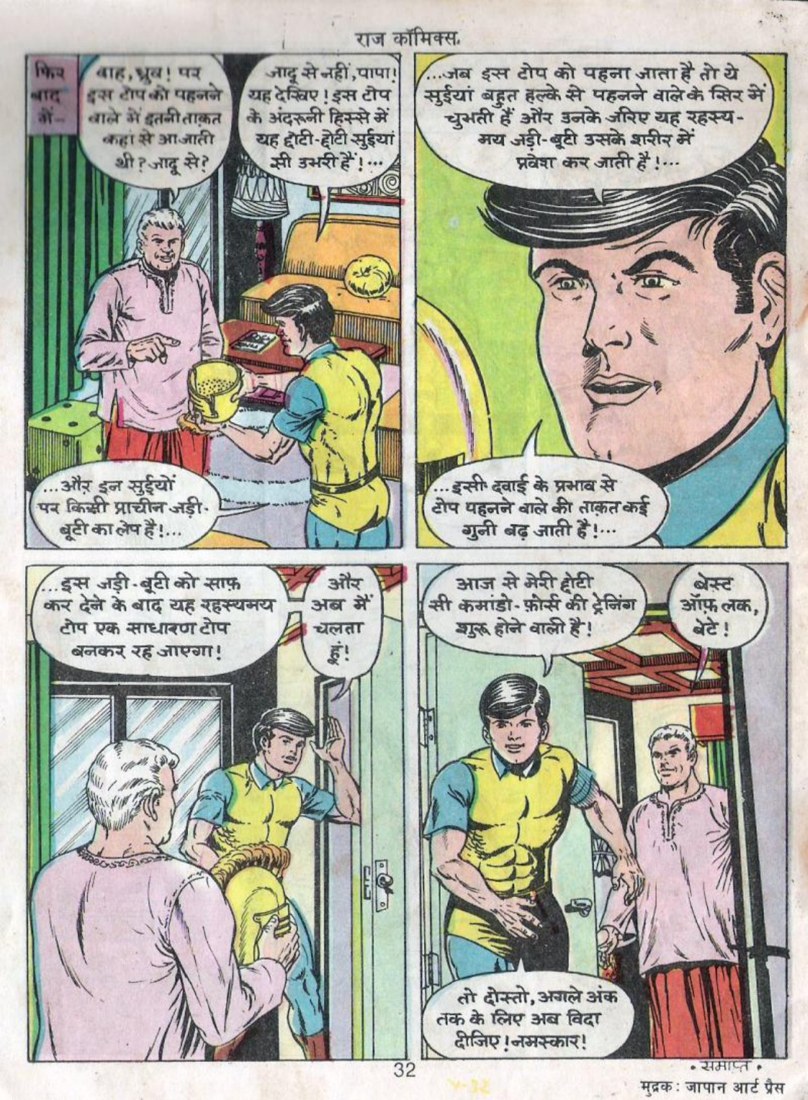} \\[-1pt]
\scriptsize\begin{tabular}[t]{@{}c@{}}Khmer\\ blur (severe)\end{tabular} &
\scriptsize\begin{tabular}[t]{@{}c@{}}Amharic\\ skew + curl (moderate)\end{tabular} &
\scriptsize\begin{tabular}[t]{@{}c@{}}Burmese\\ noise (severe)\end{tabular} &
\scriptsize\begin{tabular}[t]{@{}c@{}}Russian\\ newspaper, hand-held\end{tabular} &
\scriptsize\begin{tabular}[t]{@{}c@{}}Chinese\\ slide, crumpled\end{tabular} &
\scriptsize\begin{tabular}[t]{@{}c@{}}Hindi\\ comic, digital\end{tabular} \\
\end{tabular}

  \caption{The two main benchmarks. Left: \wmt{} (ours) crops in three of its
    25 scripts under different degradations; every language has the same 150
    pages of content, layout and degradation. Right: MDPBench pages
    \citep{li2026mdpbench}, real documents, digital or photographed, in three of
  its 8 non-Latin languages.}
  \label{fig:bench-examples}
\end{figure*}

\paragraph{Training VLMs for OCR.}
Prior work teaches OCR models new scripts with synthetic pages: Nayana
\citep{kolavi-etal-2025-nayana} adapts the vision encoder first, as we do,
and BASA \citep{zhu2026beyondatomic} adds a glyph-aware adapter.
OCR-specialised VLMs also combine synthetic or distilled pages, RL and weight
averaging \citep{taghadouini2026lightonocr,lu2026ovisocr2}. We apply the same
techniques to a general, agentic VLM, which we extend to 25 scripts without
changing its architecture. Adapting its vision encoder is what teaches new
scripts, but it hurts localisation
\citep{karamcheti2024prismatic} and hard-page reading, so we learn the
agentic skill in a separate branch and merge the two.

\paragraph{Agentic image tools.}
Recent models learn to manipulate the input image while reasoning
(`thinking with images'; \citealp{li2025tirbench}). AgenticOCR
\citep{wang2026agenticocr} gives an OCR model an
\texttt{Image\_zoom\_and\_ocr} tool that crops and rotates the image, trained
with a cold-start SFT on trajectories distilled from Gemini followed by GRPO
\citep{shao2024deepseekmath}.
DeepEyesV2 \citep{hong2026deepeyesv2} also
pairs a cold-start SFT with RL, showing gains across vision benchmarks, including
OCR. PixelEyes \citep{gong2026pixeleyes} trains in two stages: SFT on high-quality
trajectories distilled from Gemini, then GRPO, and targets
visual search in high-resolution images rather than reading. These works
evaluate in English, with some Chinese (FinRAGBench-V, OCRBench); we target
hard pages in a larger set of scripts and languages.

\paragraph{Measuring multilingual OCR for VLMs.}
Widely used OCR benchmarks for VLMs, such as OCRBench
\citep{liu2024ocrbench,fu2025ocrbenchv2} and OmniDocBench
\citep{ouyang2025omnidocbench}, cover only English and Chinese. Benchmarks
that add languages cover few scripts, a single domain or synthetic lines
(\cref{tab:related}): MDPBench \citep{li2026mdpbench} has real, often
photographed pages in 8 scripts, Churro \citep{semnani2025churro} and MUDIDI
\citep{setiawan-etal-2026-mudidi} historical documents and dictionaries, and
GlotOCR \citep{kargaran2026glotocr} synthetic text lines in 158
scripts. MORE \citep{xu2026more} claims 149 languages but has at most 10 pages
per language (Khmer and Lao have 5 and 3 text paragraphs, and Sinhala none).
Such gaps can hide failures: HunyuanOCR-1.5 \citep{li2026hunyuanocr15}
reports high scores on MORE, yet on our \wmt{} benchmark it scores 12.0 on
Khmer, 17.1 on Lao and 14.6 on Sinhala. PM4Bench
\citep{gao2026benchmarkingboostingmultilingualcapabilities} and Nayana's
test set are language-parallel, like \wmt{}, but have only 6 and 9 scripts respectively.
PM4Bench's authors improve OCR with GRPO alone, on
scripts their base model already reads; we use SFT to teach new ones.

\section{Method}
\label{sec:method}

\begin{figure*}[t]
  \centering
  \resizebox{\textwidth}{!}{\input{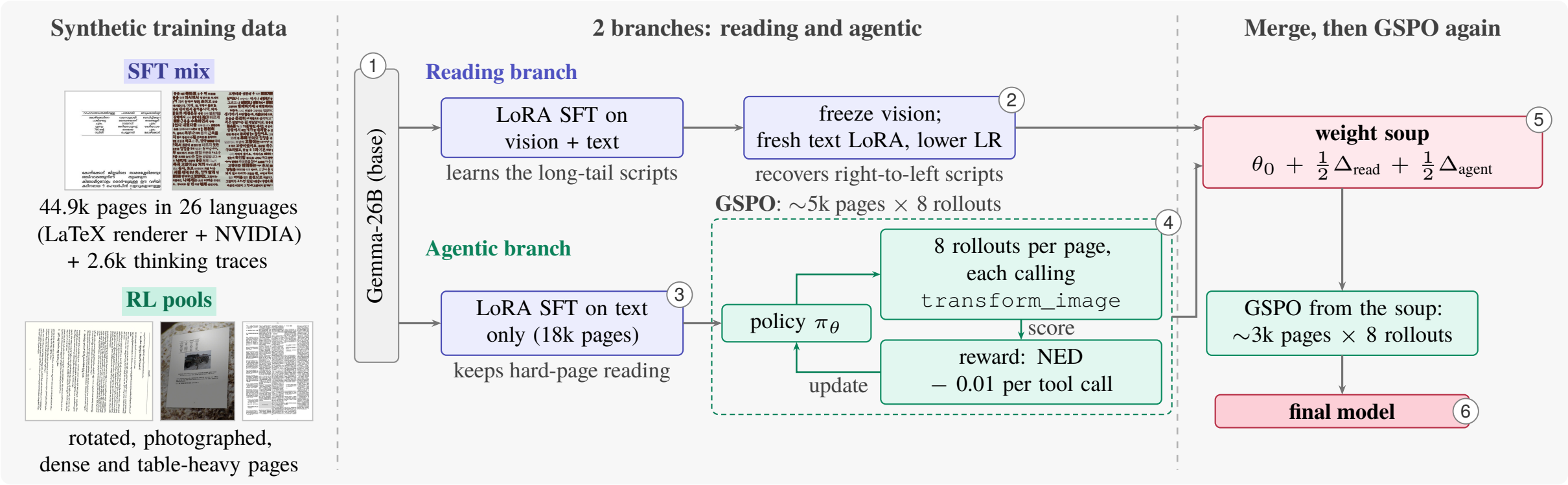}}
  \caption{Training recipe. Two LoRA branches start from the
    same base model. The reading branch learns the long-tail scripts from
    synthetic pages; the agentic branch learns to use \tool{} on
    hard pages with GSPO. A weight soup merges them, and GSPO from
  the soup gives the final model. Circled numbers: rows of \cref{tab:results}.}
  \label{fig:training}
\end{figure*}

\subsection{Evaluation}
\label{sec:eval}

\paragraph{Broad script recognition: \wmt{} (ours) and GlotOCR.}
\wmt{} is a synthetic, language-parallel benchmark (\cref{fig:bench-examples}):
we build it from WMT24++ \citep{deutsch2025wmt24pp}, which translates the
same English documents into 55 languages and dialects. We cut the English side into
150 chunks, and each chunk becomes a page. To cover scripts missing from WMT24++, we
rely on Google Translate for translations into Amharic, Burmese,
Sinhala, Khmer, Lao, Armenian and Georgian.
In total, \wmt{} covers 63 languages in 25 scripts; we call the 31 languages
written in non-Latin scripts \wmtnl{}.
Content is parallel across languages,
so score differences isolate OCR ability per language.
Page layouts are identical across languages, and each script uses up to three
held-out fonts, none of which is used in training (rendering details in
\cref{app:wocr-lang}).
A fifth of the pages are clean (no degradation); others get one degradation (blur, noise, low
resolution, JPEG, skew and page curl, or bleed-through) at different levels,
assigned per chunk so that all languages see the same degradation on the same
page. \wmt{} has 9,450 pages. We report grapheme NED
(see Metrics below). Latin-script languages are near ceiling (\cref{sec:results}), so
we focus on the 31 languages in non-Latin scripts. As an external benchmark, we report on
GlotOCR \citep{kargaran2026glotocr}, a synthetic line-level benchmark with 100 samples per script.
GlotOCR supports over 100 scripts, many of which are extremely low-resource, so
we focus on the 24 scripts that overlap with \wmt{}. In \cref{app:glot75}, we
show that extending to 75 GlotOCR scripts is possible, at the cost of lower
per-script performance and some script confusion.

\paragraph{Ability to read hard pages: MDPBench.}
MDPBench \citep{li2026mdpbench} has 3,400 real pages in 17 languages, digital
and photographed, with diverse layouts (books, newspapers, magazines, slides,
comics, tables) and capture conditions (printed and photographed by hand,
  under uneven or low light, creased, oblique, sideways or upside down;
\cref{fig:bench-examples}). Its 8 non-Latin languages (Arabic, Hindi,
Japanese, Korean, Russian, Thai, and Simplified and Traditional Chinese) have
1,280 public pages and no dev/test split, so we split them into \dev{} (512
pages, 64 per language) and \test{} (768 pages, 96 per language).  Training choices
(checkpoints, LoRA scales, soup weights) were made on \dev{};
we report on \test{}. Results on
\fphard{}, a small benchmark of scraped PDFs in 31 non-Latin languages,
and on historical documents (Churro; \citealp{semnani2025churro}) are
in \cref{app:fphard,app:churro}.

\paragraph{Real documents in long-tail scripts.}
We also evaluate on real documents with human transcriptions in scripts the
base model reads poorly: Khmer government documents (KHOB,
\citealp{khob2022}), scanned Sinhala legislation (LK-Acts,
\citealp{dilhara2026sinhala}), printed Amharic text lines (Fidel,
\citealp{chamisso2026fidel}) and Burmese text lines from government and NGO
documents \citep{beatson2024burmese}. Licences are MIT (KHOB), CC BY 4.0
(LK-Acts), CC BY 4.0 for images and CC BY-NC-SA 4.0 for text (Fidel), and public
domain (Burmese). To test both skills at once, we print
the KHOB and LK-Acts pages, fold them and photograph them by hand with a
phone, turned by $\pm90^\circ$ or tilted (\cref{app:lthard}). We call this set
\lthard{} (140 photographs). \wmt{} thus measures recognition, MDPBench legibility, and
\lthard{} both.

\paragraph{Baselines.}
We compare with \qwen{}, the OCR-specialised VLMs HunyuanOCR-1.5
\citep{li2026hunyuanocr15} and LightOnOCR-3-4B \citep{lighton2026lightonocr3},
Tesseract~5 \citep{smith2007tesseract} with oracle language IDs and its
orientation and script detection (OSD), and, as frontier references,
\flash{} and \hydrogen{}.

\paragraph{Metrics.} Our primary metric is grapheme-level normalised edit distance (NED),
reported as a similarity (\%): $1 - d_{\mathrm{edit}}(\hat{y}, y)/\max(|\hat{y}|,
|y|)$, with edits counted over grapheme clusters
as per \citet{setiawan-etal-2026-mudidi}, after NFC
normalisation and markup stripping. A grapheme cluster is what a reader sees as one character,
so we call this score \emph{character accuracy}.
Many scripts use several Unicode code points per grapheme,
so counting code points risks weighing visual characters unevenly across scripts.
For MDPBench we report its official overall score: each page scores the mean
of its text score, table structure similarity (TEDS;
\citealp{zhong2020pubtabnet}) and formula
score over the element types it contains, and pages are then averaged.
Our findings hold on other OCR metrics,
such as code-point CER and code-point NED (\cref{app:metrics}).
Significance is a 95\% paired bootstrap over pages.

\begin{figure*}[t]
  \centering
  \begin{subfigure}[t]{0.53\textwidth}
    \centering
    \includegraphics[width=\linewidth]{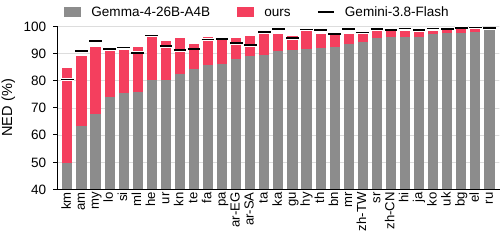}
    \caption{Recognition on \wmtnl{}, per language.}
    \label{fig:per-lang}
  \end{subfigure}\hfill
  \begin{subfigure}[t]{0.45\textwidth}
    \centering
    \includegraphics[width=\linewidth]{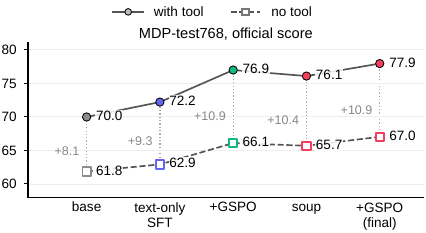}
    \caption{Legibility on \test{}, per training step.}
    \label{fig:progression}
  \end{subfigure}
  \caption{Fine-tuning gains on \gemmaL{}. (a) Base model (grey), the gain of our
    final model (red) and \flash{} (black ticks).
    Gains are largest where the base model scores lowest (e.g.,~Khmer 49.5
    to 84.8), and significant (95\% paired bootstrap)
    on all 31 languages. (b) \test{} with (circles) and
  without (squares) the \tool{} tool after each step of \cref{fig:training}.}
  \label{fig:gains}
\end{figure*}

\subsection{Training}
\label{sec:training}

\paragraph{Training data.}
For training, we combine two sources of synthetic pages (\cref{fig:training}):
(i) LaTeX rendering of Wikipedia text in every target script with randomised
layouts (\cref{app:training}) and 161 open-licence font families,
and (ii) nvidia/OCR-Synthetic-Multilingual-v1
\citep{nvidia2026ocrsynth}, which adds synthetic pages in English, Russian,
Japanese, Korean and Chinese. Images are
augmented online with clean, scanned and photographed profiles. The training mix has
44.9k page transcriptions (41.9k LaTeX and 3k NVIDIA pages) covering every
\wmt{} script except Greek. To limit the loss of hard-page reading during SFT
(\cref{sec:results}), we also add 2.6k examples
with the base model's own thinking, with or without calls to the \tool{}
tool (described below); all other examples are plain transcriptions without
thinking.
Training prompts differ from every evaluation prompt (\cref{app:prompts}).

\paragraph{Reading branch: LoRA SFT on synthetic pages.}
We fine-tune \gemmaL{} with LoRA \citep{hu2021lora} on the SFT mix in two
steps (details in \cref{app:training}): vision and text adapters together,
then a fresh text adapter at a lower learning rate on the frozen, adapted
vision tower.
Adapting the vision tower is needed for long-tail scripts but costs hard-page
reading (\cref{sec:results}). This is in line with
\citet{gao2026benchmarkingboostingmultilingualcapabilities}, who find that
SFT on OCR data degrades reasoning.

\paragraph{The \tool{} tool.}
Dense, photographed, or rotated pages can be hard to read
in a single pass by the model. We give the model the option to call \tool{}, which returns a new image:

\vspace{3pt}
\noindent\colorbox{black!4}{%
  \begin{minipage}{\dimexpr\columnwidth-2\fboxsep\relax}
    \scriptsize\renewcommand{\arraystretch}{1.1}%
    \begin{tabular}{@{\hspace{2pt}}l@{\hspace{6pt}}>{\color{black!65}}l@{}}
      \multicolumn{2}{@{\hspace{2pt}}l}{\ttfamily\bfseries transform\_image(} \\
        \hspace{0.6em}\texttt{source\_image\_id} & 'original' or an output, e.g.\ 'img\_1' \\
        \hspace{0.6em}\texttt{rotate\_deg} & int \\
        \hspace{0.6em}\texttt{ymin, xmin,} & crop box, in $[0, 1000]$ \\
        \hspace{0.6em}\texttt{ymax, xmax} & \\
        \hspace{0.6em}\texttt{autocontrast} & bool \\
        \hspace{0.6em}\texttt{contrast\_factor} & float, contrast multiplier \\
        \hspace{0.6em}\texttt{sharpen} & bool, unsharp mask \\
      \multicolumn{2}{@{\hspace{2pt}}l}{\ttfamily\bfseries)}
    \end{tabular}
\end{minipage}}
\vspace{3pt}

\noindent \tool{} relies on Pillow. Every argument is optional, and so is calling the tool itself.
Models can use crops to overcome their maximum resolution: \gemmaL{} sees every image
at 2.6 megapixels max (1,120 visual tokens), while 30\% of MDPBench pages exceed
10\,MP. With \tool{}, the model can segment the image into crops,
recovering details that the downscaled page loses.
The model can call the tool several times per turn and over several turns,
within a 128k-token budget (\cref{fig:teaser}, bottom).

\paragraph{Agentic branch: GSPO on hard pages.}
Because adapting the vision tower costs hard-page reading, we teach the
agentic skill in a separate branch, and merge the two branches afterwards.
We train with GSPO (Group Sequence Policy Optimization;
\citealp{zheng2025gspo}), a GRPO-style algorithm whose sequence-level
clipping stabilises training of mixture-of-experts (MoE) models.
Every rollout has access to \tool{}. Pages come from
a synthetic pool rendered by the training pipeline in four
strata: easy (upright), rotated, photographed and dense (multi-column A3
pages or two-page spreads). Each GSPO iteration draws 64 pages, samples a
group of 8 trajectories for each, and updates the policy. The reward
is grapheme NED minus 0.01 per tool call, to discourage
tool overuse \citep{wang2026illusionvisual}. We set the reward to 0 if the
trajectory hits the length cap or gives no answer. The branch starts from a
text-only SFT model, which keeps the base model's reading of hard
pages. It trains for 30 iterations on this pool (1,206 distinct pages), then
for 48 on 3,072 pages of a fresh, harder pool with table-heavy pages
(\cref{app:training}).

\paragraph{Weight soup + further GSPO.}
Both branches start from the same base model, so we average their weight
updates \citep{wortsman2022soups}, similar to
\citet{taghadouini2026lightonocr}. The soup is
$\theta_{\text{soup}} = \theta_0 + \tfrac{1}{2}\Delta_{\text{read}}
+ \tfrac{1}{2}\Delta_{\text{agent}}$,
where $\theta_0$ is the base model and $\Delta$ a branch's weight update
($\Delta_{\text{agent}}=0$ on the vision tower, which the agentic branch
does not train). The text adapters are averaged exactly, by concatenating
the two rank-16 adapters into one of rank 32, each at half its serving scale. We use equal weights:
in a coarse sweep, shifting weight to either branch trades recognition
against legibility roughly linearly.
Averaging costs some legibility, so we run GSPO once more, from the soup: the
same recipe as the agentic branch, on 3,072 pages (156 optimiser steps) of a
third pool in which half
of the pages are phone photographs of rotated or tilted pages on real
backgrounds. This is our final model. We made all recipe choices on \dev{} and
\wmt{}; yet the recipe improves eight other benchmarks and transfers to a
smaller model and another model family (\cref{app:qwen}).

\paragraph{Smaller (E4B) model: agentic cold-start through distillation.}
For \gemmaE{}, we train three stages in sequence. \textbf{(1) SFT} with a single
LoRA on vision+text. Out of the box, \gemmaE{} cannot use \tool{}: on
held-out pages its best-of-8 score with tools equals its best-of-8
without (47.0). With no tool use to protect, we need no separate agentic
branch for \gemmaE{}: we train tool use directly on top of stage 1.
\textbf{(2) Distillation}: To bootstrap tool-calling capability, following DeepEyesV2 \citep{hong2026deepeyesv2},
we distil 2,155 trajectories sampled from a fine-tuned \gemmaL{} on hard pages.
We train on the teacher's thoughts and
tool calls, with its final answer replaced by the ground truth, to avoid the
risk of the student learning the teacher's misreadings. We serve this
adapter at half its training scale, which keeps the tool use while
preserving most of stage 1 on scripts the distilled pages do not cover.
\textbf{(3) GSPO}: on the same 3,072 harder-pool pages used for \gemmaL{}.

\section{Results}
\label{sec:results}

\begin{table*}[t]
  \centering
  {\small
    \renewcommand{\arraystretch}{0.96}
    \setlength{\tabcolsep}{4pt}
    \begin{tabular}{@{}lccccc}
      \toprule
      & \multicolumn{3}{c}{Synthetic}
      & \multicolumn{2}{c}{Real, with tool\tg{tool gain}} \\
      \cmidrule(lr){2-4}\cmidrule(lr){5-6}
      Model & \wmt{} & NonLat & Glot & \test{} & \lthard{} \\
      \midrule
      \hydrogen{}                  & -- & 99.0 & 93.6 & \rs{91.3}{+6.8} & \rs{97.3}{+55.0} \\
      \flash{}                     & -- & 95.7 & 91.0 & \rs{88.5}{+4.5} & \rs{97.1}{+30.7} \\
      \qwenfull{}                      & 90.1 & 80.5 & 75.5 & \rs{77.4}{+5.8} & \rs{15.6}{+2.0} \\
      HunyuanOCR-1.5               & 86.8 & 74.0 & 58.3 & \makebox[2.9em][r]{73.1}\makebox[3.3em][l]{$^\dagger$} & \makebox[2.9em][r]{0.4}\makebox[3.3em][l]{$^\dagger$} \\
      LightOnOCR-3-4B              & 86.7 & 73.4 & 59.4 & \makebox[2.9em][r]{75.6}\makebox[3.3em][l]{$^\dagger$} & \makebox[2.9em][r]{1.1}\makebox[3.3em][l]{$^\dagger$} \\
      Tesseract 5$^\ddagger$       & 77.8 & 71.9 & 76.9 & \makebox[2.9em][r]{31.2}\makebox[3.3em][l]{$^\dagger$} & \makebox[2.9em][r]{44.6}\makebox[3.3em][l]{$^\dagger$} \\
      \midrule
      \gemmaEfull{}                    & 84.5 & 71.3 & 61.3 & \rs{52.9}{+0.2} & \rs{9.8}{+0.3} \\
      \quad SFT                    & \gainmid 92.5 & \gainhi 86.5 & \gainhi 76.1 & \rs{54.5}{+0.4} & \gainlo \rs{12.2}{+1.6} \\
      \quad\quad + distill         & \gainmid 92.9 & \gainhi 86.8 & \gainhi 74.9 & \gainlo \rs{57.1}{+4.4} & \gainmid \rs{18.4}{+10.2} \\
      \quad\quad + GSPO            & \gainmid 93.4 & \gainhi 87.6 & \gainhi 75.1 & \gainmid \rs{62.3}{+7.4} & \gainhi \rs{27.1}{+17.5} \\
      \midrule
      \gemmaLfull{}~\rid{1}            & 92.7 & 86.8 & 82.7 & \rs{70.0}{+8.1} & \rs{36.2}{+19.1} \\
      \quad\smark{res-read}SFT, text + vision~\rid{2} & \gainmid 98.1 & \gainmid 96.5 & \gainmid 88.1 & \loss \rs{66.5}{+7.9} & \gainmid \rs{41.7}{+25.5} \\
      \quad SFT, text only~\rid{3}  & 94.3 & \gainlo 89.2 & 83.6 & \gainlo \rs{72.2}{+9.3} & \rs{37.4}{+21.3} \\
      \quad\quad\smark{res-agent}+ GSPO~\rid{4}     & 94.7 & \gainlo 90.0 & 83.7 & \gainmid \rs{76.9}{+10.9} & \gainhi \rs{57.8}{+35.1} \\
      \quad\smark{res-soup}soup of both~\rid{5}    & \gainlo 97.7 & \gainmid 95.8 & \gainmid 88.6 & \gainmid \rs{76.1}{+10.4} & \gainhi \rs{65.2}{+42.1} \\
      \quad\quad + GSPO (final)~\rid{6} & \gainmid \textbf{97.8} & \gainmid \textbf{95.9} & \gainmid \textbf{88.6} & \gainmid \rs{\textbf{77.9}}{+10.9} & \gainhi \rs{\textbf{69.5}}{+43.6} \\
      \bottomrule
  \end{tabular}\souplinks{res}}
  \caption{Main results. Synthetic benchmarks: \wmt{}, its 31 non-Latin
    languages (NonLat) and Glot (GlotOCR-24), grapheme NED (\%), greedy
    decoding without thinking (Gemini models: their default thinking).
    Real pages, read with the \tool{} tool: \test{} (768 held-out MDPBench pages in its 8
    non-Latin languages; official overall score) and \lthard{} (phone
      photographs of printed, folded Khmer and Sinhala pages; grapheme NED,
    mean of two evaluation seeds for open models).
    Indented rows are ours, shaded by the gain over their base model;
    circled numbers cross-reference each step in \cref{fig:training,fig:quadrant}:
    \gainkey{gaingreen!15}{+2--5}, \gainkey{gaingreen!32}{+5--10},
    \gainkey{gaingreen!52}{$\geq$+10} points, \gainkey{lossred!22}{$\leq-2$}.
    $^\dagger$HunyuanOCR-1.5, LightOnOCR-3-4B (OCR VLMs, own prompts/decoding),
    and Tesseract~5 have no tool or thinking.
    $^\ddagger$Tesseract~5.3.4 (\texttt{tessdata\_best}),
    oracle language IDs. Gemini not run
  on \wmt{} Latin (--).}
  \label{tab:results}
\end{table*}

\begin{figure}[t]
  \centering
  \includegraphics[width=\columnwidth]{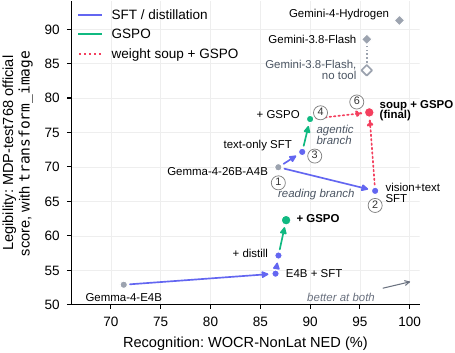}
  \caption{Recognition (\wmtnl{}) against legibility (\test{} official score
    with the \tool{} tool) for the \gemmaL{} and \gemmaE{} models of
    \cref{tab:results}.
    SFT improves recognition ($\rightarrow$), GSPO improves legibility
    ($\uparrow$), and the weight soup + further
  GSPO keeps the best of both. Circled numbers: rows of \cref{tab:results}.}
  \label{fig:quadrant}
\end{figure}

Our final model scores above every open baseline on every benchmark of
\cref{tab:results}.
The one tie is with \qwen{} on \test{} (77.9 vs.\ 77.4, not
significant).
\Cref{fig:quadrant} summarises our results: SFT improves recognition ($\rightarrow$ right),
GSPO improves legibility ($\uparrow$ up), and combining the two branches via weight
soup keeps the best of both ($\nearrow$ top-right corner).

\paragraph{Base models excel at Latin languages, but a long tail of scripts
remains hard.}
Latin-script printed OCR appears close to solved: on the 32 Latin-script languages of
\wmt{}, the untuned \gemmaL{} reaches 98.5 NED (lowest:
Icelandic, 96.2), our model 99.7.
Non-Latin scripts remain harder: \gemmaL{} reaches 86.8 on the 31 non-Latin
languages, with a long tail of scripts on which it scores poorly, e.g.,~Khmer 49.5, Amharic
63.2, Burmese 67.8. This is despite the model
handling these languages reasonably well as text, in our qualitative checks.
\qwen{} and \gemmaE{} also read these scripts poorly: on Khmer, Amharic and
Burmese, they reach 44.4 and 24.2 NED respectively, while \hydrogen{}
\citep{geminiteam2026hydrogen} reads
them with high accuracy (96.8).

\paragraph{Training models to read across a wide array of scripts.}
Our model raises \gemmaL{} from 86.8 to 95.9 on \wmtnl{}
(\cref{tab:results}), on par with \flash{} (95.7).
The gain comes from \textbf{adapting the vision tower}: a text-only LoRA trained
on the same pages for as many steps reaches only 93.0 (\cref{tab:controls}).
The gain is largest on languages where the base model scores lowest (\cref{fig:per-lang}):
Khmer rises from 49.5 to 84.8, Amharic from 63.2 to 89.2 and Burmese from
67.8 to 92.4; averaged over these three, it matches \flash{} (88.8 vs.\ 88.7).
GlotOCR-24 rises from 82.7 to 88.6, closing 71\% of the gap to \flash{} (91.0).
Similarly, SFT lifts
\gemmaE{} from 71.3 to 86.5 on \wmtnl{}, level with the untuned 26B model
(86.8).
The gains carry over to real documents in these languages (\cref{tab:realdoc}),
with +11.4--28.9 point gains for \gemmaL{}, and +29.1--55.8 for \gemmaE{}.

\begin{table}[t]
  \centering
  {\small
    \setlength{\tabcolsep}{4pt}
    \begin{tabular}{@{}lcccc@{}}
      \toprule
      & \multicolumn{2}{c}{26B} & \multicolumn{2}{c}{E4B} \\
      \cmidrule(lr){2-3}\cmidrule(lr){4-5}
      & base & ours\tg{gain} & base & ours\tg{gain} \\
      \midrule
      Khmer (KHOB)      & 59.1 & \gainhi 88.1\tg{+28.9} & 16.7 & \gainhi 72.5\tg{+55.8} \\
      Sinhala (LK-Acts) & 81.3 & \gainhi 92.6\tg{+11.4} & 53.0 & \gainhi 82.1\tg{+29.1} \\
      Amharic (Fidel)   & 66.3 & \gainhi 85.0\tg{+18.7} & 16.0 & \gainhi 59.8\tg{+43.9} \\
      Burmese           & 75.1 & \gainhi 89.9\tg{+14.8} & 26.7 & \gainhi 57.3\tg{+30.6} \\
      \bottomrule
  \end{tabular}}
  \caption{Real-document benchmarks in four long-tail scripts: grapheme NED (\%;
    greedy decoding) of the base and of our final model of each size.
    KHOB (60) and LK-Acts (202) are pages; Fidel (500 printed lines) and Burmese
  (1,000) are text lines.}
  \label{tab:realdoc}
\end{table}

\paragraph{Legibility.}
Agentic reading through the \tool{} tool helps the base model on hard pages:
\gemmaL{} gets 61.8 on \test{} without the tool, and 70.0 (+8.1) with it.
Fine-tuning the vision tower, while
necessary to learn new scripts, costs some of this reading: the text + vision
SFT model (\rid{2} in \cref{tab:results}) loses 3.4 points with the tool.
Without the tool, the loss is concentrated on the
136 sideways or upside-down photographs of \test{} ($-10.6$, against $-1.3$
on upright pages; \cref{app:mdp}); with the tool, the model turns these pages
upright as often as the base model (71\% vs.\ 72\%).

\paragraph{RL teaches hard pages.}
GSPO on hard pages (RQ2) lifts the text-only SFT model~\rid{3} from 72.2 to
76.9~\rid{4} on \test{} with the tool (\cref{fig:progression}). Adding the
same 4,278 hard pages to its SFT mix as plain transcriptions gains nothing
(71.9), so the gain comes from RL, not from seeing hard pages. Much of it is
on rotated pages: the final model turns 90\% of them upright, against 72\%
for the base model, and gains 16.1 points on them, against 5.0 on upright
pages.

\paragraph{The soup keeps both skills.}
Averaging the two branches~\rid{5} costs 0.9 points (ns) on \test{}.
A final GSPO round~\rid{6} brings the model to 77.9, 8.0 above the base model
and level with \qwen{} (77.4), though \flash{} still scores 6.1 points higher
without the tool. On \fphard{}, which has larger script coverage,
the effects are even larger (+16.3 over the base model; \cref{app:fphard}).

\paragraph{Both skills combine on hard long-tail pages.}
On \lthard{}, which needs both recognition and agentic legibility skills, the
soup beats both branches: 65.2 with the tool, against 41.7 for the reading
branch~\rid{2} and 57.8 for the agentic branch~\rid{4} (\cref{tab:results}). Further GSPO adds
4.3 points, to 69.5 (base 36.2), still far below \hydrogen{}
(97.3) and \flash{} (97.1). With oracle language IDs, Tesseract~5
reaches 44.6, above all open VLM baselines, but below our final model.

\paragraph{With the tool, a smaller model reads hard pages like a larger one
without it.}
After distillation and GSPO, \gemmaE{} with the tool scores as well on \test{}
as the base \gemmaL{} without it ($+0.4$, not significant). \gemmaE{} goes from no tool benefit
(+0.2 for the base model) to +7.4 after distillation and GSPO; \gemmaL{} goes
from +8.1 for the base model to +10.9 for our final model.

\paragraph{Controls.}
Two ablations check that each branch is needed (\cref{tab:controls}).
\emph{Frozen vision tower:} retraining the reading branch with the vision
tower frozen keeps hard-page reading (69.7 vs.\ 70.0) but plateaus at 79.8
on the five hardest scripts (vs.\ 93.2). Adapting the vision tower is what
teaches new scripts, but also what costs hard-page reading and localisation
(\cref{app:bbox-capability}). \emph{No agentic branch:} running the final
GSPO round directly on the reading branch keeps recognition (96.6) but ends
9.4 points below our final model on \test{}, and still 6.6 below with as
many GSPO rounds (\cref{app:controls}). Hard-page reading comes from the
agentic branch.

Overall, our final models improve both cross-script recognition and agentic
reading (\cref{fig:quadrant}) with minimal loss on general LLM capabilities
(\cref{app:general}).

\paragraph{Validity of \wmt{}.} We check two properties of \wmt{} that could
inflate our gains. First, seven languages, including the five hardest
scripts, use text from Google Translate. We render human FLORES-200
translations \citep{nllb2022} in these languages with the same fonts, layouts
and degradations. On the five hardest scripts, our final model gains 25.2
points over the base model, against 23.7 on \wmt{}, so machine translation does
not inflate the gains. Second, WMT24++ is public, so models may have seen its
text in pre-training. Given the first half of a page's text, neither \gemmaL{}
(pre-trained and instruction-tuned) nor \qwen{} continues any WMT24++ page
verbatim (50 characters or more), and none reproduces the WMT24++ canary row.
We find no evidence of contamination.

\section{Conclusion}
\label{sec:conclusion}

We extended open VLMs to read 25 widely used scripts and measured
this on \wmt{}, a parallel, page-level benchmark. Vision SFT on synthetic pages
teaches new scripts and transfers to real documents (RQ1);
reinforcement learning on hard pages improves tool-assisted
reading, and lets our smaller model with the tool match the larger base
model without it (RQ2). Trained as separate branches, the two skills combine
through a weight soup (\cref{tab:results}).

\paragraph{Recommendations.}
(1) Evaluate on various scripts, not just Latin. Printed Latin-script OCR appears close to solved,
so claiming dozens of Latin languages during OCR evaluation can mask lower performance
on diverse scripts; we release
\wmt{} to broaden script evaluation.
(2) Teach new scripts with synthetic pages, adapting the vision encoder:
gains transfer to real documents.
(3) Evaluate on hard pages, such as rotated and creased phone photos, where open
models can score much lower than on clean pages (\cref{app:mdp}).

\label{body:end}

\section*{Limitations}
\paragraph{Synthetic data.} \wmt{} pages are synthetic, so scores on this benchmark should be interpreted as an upper bound
(a high score
does not guarantee we can read real diverse pages).
Still, on the real-document sets in Khmer, Sinhala, Amharic and Burmese
(\cref{tab:realdoc}), our model scores 85.0--92.6, within 4.2 points of its
\wmt{} scores in the same languages (84.8--92.4). The base model scores
higher on these sets than on \wmt{}, so we see \textbf{no sign that \wmt{} is
easier than real documents}.

\paragraph{Printed text only.} We scope this work to printed text: we train
only on rendered pages and evaluate on printed documents. On the handwritten
historical pages of Churro, our final model gains 5.2 points over the
base model with the tool (56.5), but stays well below the specialised
CHURRO-3B model (69.3). Applying our recipe to Churro's training data gives
a model that matches CHURRO-3B (\cref{app:churro}). We leave proper exploration
of handwritten text to future work.

\paragraph{Language coverage in evaluation.} MDPBench, our main hard-page benchmark, covers only 8 non-Latin languages; \fphard{}
(\cref{app:fphard}) covers all 31 but is small, and its photographs are
synthetic. We made every
training choice on \dev{} and \wmt{}, so \test{} is held out but not out of distribution.

\paragraph{Compute cost.} We extend general-purpose VLMs because they are
already widely used to read documents, but they are an expensive choice for
large-scale transcription. \gemmaL{} has 26B parameters (4B active), while many
specialised OCR models have 1B or fewer.
For a large collection in a single script, such as an Amharic archive,
a small model specialised for that script is likely to offer a better trade-off
between accuracy and compute.

\makeatletter
\ifacl@anonymize\else
\section*{Acknowledgements}
We thank Yuhui Xu and Daan van Esch for their advice and insights on problem
framing and model training, and Dalis Chan, Gia Datuashvili, Cibu Johny and
Aung Ko Ko for their generous help with data annotation in Khmer, Georgian,
Malayalam and Burmese.
\fi
\makeatother

\bibliography{refs}

\begin{thebibliography}{55}
\providecommand{\natexlab}[1]{#1}

\bibitem[{Beatson(2024)}]{beatson2024burmese}
Alexander Beatson. 2024.
\newblock \href {https://doi.org/10.57967/hf/3361} {{Burmese OCR data}}.
\newblock Hugging Face dataset,
  \url{https://huggingface.co/datasets/alexbeatson/burmese_ocr_data}.
\newblock Public domain.

\bibitem[{Chamisso et~al.(2026)Chamisso, Guda, Retta, Sagbo, Ashungafac, and
  Gueye}]{chamisso2026fidel}
Tunga~Tessema Chamisso, Blessed Guda, Bereket Retta, Carmel~Prosper Sagbo,
  Gabrial~Zencha Ashungafac, and Assane Gueye. 2026.
\newblock \href {https://doi.org/10.1007/s10032-026-00593-7} {{Fidel: A
  Large-Scale Sentence Level Amharic OCR Dataset}}.
\newblock \emph{International Journal on Document Analysis and Recognition
  (IJDAR)}, 29(3):815--833.
\newblock Typed subset: CC BY 4.0 (images) / CC BY-NC-SA 4.0 (text).

\bibitem[{Chiron et~al.(2017)Chiron, Doucet, Coustaty, Visani, and
  Moreux}]{chiron2017impact}
Guillaume Chiron, Antoine Doucet, Mickael Coustaty, Muriel Visani, and
  Jean-Philippe Moreux. 2017.
\newblock \href {https://doi.org/10.1109/JCDL.2017.7991582} {{Impact of OCR
  Errors on the Use of Digital Libraries: Towards a Better Access to
  Information}}.
\newblock In \emph{2017 ACM/IEEE Joint Conference on Digital Libraries (JCDL)},
  pages 1--4.

\bibitem[{Cui et~al.(2021)Cui, Xu, Lv, and Wei}]{cui2021documentai}
Lei Cui, Yiheng Xu, Tengchao Lv, and Furu Wei. 2021.
\newblock \href {https://arxiv.org/abs/2111.08609} {{Document AI: Benchmarks,
  Models and Applications}}.
\newblock \emph{arXiv preprint arXiv:2111.08609}.

\bibitem[{{Datalab}(2026)}]{datalab2026omniparsebench}
{Datalab}. 2026.
\newblock {Omni Parse Bench: A Document-Parsing Benchmark}.
\newblock \url{https://github.com/datalab-to/omni_parse_bench}.

\bibitem[{Deutsch et~al.(2025)Deutsch, Briakou, Caswell, Finkelstein, Galor,
  Juraska, Kovacs, Lui, Rei, Riesa, Rijhwani, Riley, Salesky, Trabelsi,
  Winkler, Zhang, and Freitag}]{deutsch2025wmt24pp}
Daniel Deutsch, Eleftheria Briakou, Isaac Caswell, Mara Finkelstein, Rebecca
  Galor, Juraj Juraska, Geza Kovacs, Alison Lui, Ricardo Rei, Jason Riesa,
  Shruti Rijhwani, Parker Riley, Elizabeth Salesky, Firas Trabelsi, Stephanie
  Winkler, Biao Zhang, and Markus Freitag. 2025.
\newblock \href {https://arxiv.org/abs/2502.12404} {{WMT24++: Expanding the
  Language Coverage of WMT24 to 55 Languages \& Dialects}}.
\newblock \emph{arXiv preprint arXiv:2502.12404}.

\bibitem[{Dilhara and Jayatilleke(2026)}]{dilhara2026sinhala}
Avisha Dilhara and Nevidu Jayatilleke. 2026.
\newblock \href {https://arxiv.org/abs/2606.29378} {{Cross-Temporal Sinhala
  OCR: Page-Level Adaptation and Diachronic Analysis}}.
\newblock \emph{arXiv preprint arXiv:2606.29378}.
\newblock Dataset (\texttt{sinhala-ocr-lk-acts-1010}) licensed under CC BY 4.0.

\bibitem[{{EKYC Solutions}(2022)}]{khob2022}
{EKYC Solutions}. 2022.
\newblock {Khmer OCR Benchmark Dataset (KHOB)}.
\newblock \url{https://github.com/EKYCSolutions/khmer-ocr-benchmark-dataset}.
\newblock MIT License.

\bibitem[{Fu et~al.(2025)Fu, Kuang, Song, Huang, Yang, Li, Zhu, Luo, Wang, Lu,
  Li, Tang, Shan, Lin, Liu, Wu, Feng, Liu, Huang, Tang, Chen, Jin, Liu, and
  Bai}]{fu2025ocrbenchv2}
Ling Fu, Zhebin Kuang, Jiajun Song, Mingxin Huang, Biao Yang, Yuzhe Li, Linghao
  Zhu, Qidi Luo, Xinyu Wang, Hao Lu, Zhang Li, Guozhi Tang, Bin Shan, Chunhui
  Lin, Qi~Liu, Binghong Wu, Hao Feng, Hao Liu, Can Huang, and 5 others. 2025.
\newblock \href {https://arxiv.org/abs/2501.00321} {{OCRBench v2: An Improved
  Benchmark for Evaluating Large Multimodal Models on Visual Text Localization
  and Reasoning}}.
\newblock \emph{arXiv preprint arXiv:2501.00321}.

\bibitem[{Gao et~al.(2026)Gao, Song, Wu, Zhu, Shen, Wang, Wei, Yang, Li, Wang,
  Wu, and He}]{gao2026benchmarkingboostingmultilingualcapabilities}
Junyuan Gao, Jiahe Song, Jiang Wu, Runchuan Zhu, Guanlin Shen, Shasha Wang,
  Xingjian Wei, Haote Yang, Weijia Li, Bin Wang, Lijun Wu, and Conghui He.
  2026.
\newblock \href {https://aclanthology.org/2026.emnlp-main.666/} {{Benchmarking
  and Boosting Multilingual Capabilities of LVLMs via OCR-Centric Reinforcement
  Learning}}.
\newblock In \emph{Proceedings of the 2026 Conference on Empirical Methods in
  Natural Language Processing (EMNLP)}, pages 15335--15365. Association for
  Computational Linguistics.

\bibitem[{{Gemini Team, Google
  DeepMind}(2026{\natexlab{a}})}]{geminiteam2026flash38}
{Gemini Team, Google DeepMind}. 2026{\natexlab{a}}.
\newblock {Gemini 3.8 Flash Model Card}.
\newblock \url{https://deepmind.google/models/model-cards/gemini-3-8-flash/}.

\bibitem[{{Gemini Team, Google
  DeepMind}(2026{\natexlab{b}})}]{geminiteam2026carbon}
{Gemini Team, Google DeepMind}. 2026{\natexlab{b}}.
\newblock {Gemini 4 Carbon Model Card}.
\newblock \url{https://deepmind.google/models/model-cards/gemini-4-carbon/}.

\bibitem[{{Gemini Team, Google
  DeepMind}(2026{\natexlab{c}})}]{geminiteam2026hydrogen}
{Gemini Team, Google DeepMind}. 2026{\natexlab{c}}.
\newblock {Gemini 4 Hydrogen Model Card}.
\newblock \url{https://deepmind.google/models/model-cards/gemini-4-hydrogen/}.

\bibitem[{{Gemma Team}(2026)}]{gemmateam2026gemma4}
{Gemma Team}. 2026.
\newblock \href {https://arxiv.org/abs/2607.02770} {{Gemma 4 Technical
  Report}}.
\newblock \emph{arXiv preprint arXiv:2607.02770}.

\bibitem[{Gong et~al.(2026)Gong, Wu, Yuan, Hu, Zhang, Zhou, Chen, Niu, Wang,
  Li, Wang, Qi, Ji, and Yang}]{gong2026pixeleyes}
Dengxian Gong, Yuanzheng Wu, Haobo Yuan, Zhengdong Hu, Tao Zhang, Yikang Zhou,
  Shihao Chen, Quanzhu Niu, Kai Wang, Jason Li, Haochen Wang, Lu~Qi, Shunping
  Ji, and Ming-Hsuan Yang. 2026.
\newblock \href {https://arxiv.org/abs/2607.00115} {{PixelEyes: Decoupling
  Perception and Reasoning for Pinpoint Visual Evidence Seeking}}.
\newblock \emph{arXiv preprint arXiv:2607.00115}.

\bibitem[{Hong et~al.(2026)Hong, Zhao, Zhu, Lu, Xu, and
  Yu}]{hong2026deepeyesv2}
Jack Hong, Chenxiao Zhao, ChengLin Zhu, Weiheng Lu, Guohai Xu, and Xing Yu.
  2026.
\newblock \href {https://arxiv.org/abs/2511.05271} {{DeepEyesV2: Toward Agentic
  Multimodal Model}}.
\newblock \emph{arXiv preprint arXiv:2511.05271}.

\bibitem[{Hu et~al.(2022)Hu, Shen, Wallis, Allen-Zhu, Li, Wang, Wang, and
  Chen}]{hu2021lora}
Edward~J. Hu, Yelong Shen, Phillip Wallis, Zeyuan Allen-Zhu, Yuanzhi Li, Shean
  Wang, Lu~Wang, and Weizhu Chen. 2022.
\newblock \href {https://arxiv.org/abs/2106.09685} {{LoRA: Low-Rank Adaptation
  of Large Language Models}}.
\newblock In \emph{International Conference on Learning Representations
  (ICLR)}.

\bibitem[{Karamcheti et~al.(2024)Karamcheti, Nair, Balakrishna, Liang, Kollar,
  and Sadigh}]{karamcheti2024prismatic}
Siddharth Karamcheti, Suraj Nair, Ashwin Balakrishna, Percy Liang, Thomas
  Kollar, and Dorsa Sadigh. 2024.
\newblock \href {https://proceedings.mlr.press/v235/karamcheti24a.html}
  {Prismatic {VLM}s: Investigating the design space of visually-conditioned
  language models}.
\newblock In \emph{Proceedings of the 41st International Conference on Machine
  Learning}, volume 235 of \emph{Proceedings of Machine Learning Research},
  pages 23123--23144. PMLR.

\bibitem[{Kargaran et~al.(2026)Kargaran, Nikeghbal, Diesner, Yvon, and
  Schütze}]{kargaran2026glotocr}
Amir~Hossein Kargaran, Nafiseh Nikeghbal, Jana Diesner, François Yvon, and
  Hinrich Schütze. 2026.
\newblock \href {https://arxiv.org/abs/2604.12978} {{GlotOCR Bench: OCR Models
  Still Struggle Beyond a Handful of Unicode Scripts}}.
\newblock \emph{arXiv preprint arXiv:2604.12978}.

\bibitem[{Kolavi et~al.(2025)Kolavi, P, and Jain}]{kolavi-etal-2025-nayana}
Adithya Kolavi, Samarth P, and Vyoman Jain. 2025.
\newblock \href {https://doi.org/10.18653/v1/2025.lm4uc-1.11} {Nayana {OCR}: A
  scalable framework for document {OCR} in low-resource languages}.
\newblock In \emph{Proceedings of the 1st Workshop on Language Models for
  Underserved Communities ({LM}4{UC} 2025)}, pages 86--103, Albuquerque, New
  Mexico. Association for Computational Linguistics.

\bibitem[{Kydl{\'\i}{\v{c}}ek et~al.(2025)Kydl{\'\i}{\v{c}}ek, Penedo, and von
  Werra}]{kydlicek2025finepdfs}
Hynek Kydl{\'\i}{\v{c}}ek, Guilherme Penedo, and Leandro von Werra. 2025.
\newblock {FinePDFs}.
\newblock \url{https://huggingface.co/datasets/HuggingFaceFW/finepdfs}.

\bibitem[{Li et~al.(2026{\natexlab{a}})Li, Wan, Peng, Wang, Feng, Du, Wu, Ruan,
  Lu, Wu, Lyu, Shen, Lin, Hu, Yang, Wen, Yu, Liu, Wang, Ma, Hu, Zhang, and
  Zhou}]{li2026hunyuanocr15}
Gengluo Li, Xingyu Wan, Shangpin Peng, Weinong Wang, Hao Feng, Yongkun Du,
  Binghong Wu, Zheng Ruan, Zhiqiong Lu, Liang Wu, Pengyuan Lyu, Huawen Shen,
  Zibin Lin, Shijing Hu, Jieneng Yang, Hongbing Wen, Guanghua Yu, Hong Liu,
  Bochao Wang, and 4 others. 2026{\natexlab{a}}.
\newblock \href {https://arxiv.org/abs/2607.04884} {{HunyuanOCR-1.5: Making
  Lightweight OCR VLMs Faster and Better}}.
\newblock \emph{arXiv preprint arXiv:2607.04884}.

\bibitem[{Li et~al.(2025)Li, Zhong, Zhao, Zhang, Lin, Lai, Wei, Psounis, and
  Zhang}]{li2025tirbench}
Ming Li, Jike Zhong, Shitian Zhao, Haoquan Zhang, Shaoheng Lin, Yuxiang Lai,
  Chen Wei, Konstantinos Psounis, and Kaipeng Zhang. 2025.
\newblock \href {https://arxiv.org/abs/2511.01833} {{TIR-Bench: A Comprehensive
  Benchmark for Agentic Thinking-with-Images Reasoning}}.
\newblock \emph{arXiv preprint arXiv:2511.01833}.

\bibitem[{Li et~al.(2026{\natexlab{b}})Li, Lin, Liu, Zhang, Zhang, Guo, Song,
  Zhang, Bai, and Liu}]{li2026mdpbench}
Zhang Li, Zhibo Lin, Qiang Liu, Ziyang Zhang, Shuo Zhang, Zidun Guo, Jiajun
  Song, Jiarui Zhang, Xiang Bai, and Yuliang Liu. 2026{\natexlab{b}}.
\newblock \href {https://arxiv.org/abs/2603.28130} {{MDPBench: A Benchmark for
  Multilingual Document Parsing in Real-World Scenarios}}.
\newblock \emph{arXiv preprint arXiv:2603.28130}.

\bibitem[{Li et~al.(2026{\natexlab{c}})Li, Ma, Chen, Zhang, Su, Zhang, Yu, Liu,
  Lv, Li, Gao, Zhang, Yuan, Li, and Hu}]{li2026puredocbench}
Zhiheng Li, Zongyang Ma, Jiaxian Chen, Jianing Zhang, Zhaolong Su, Yutong
  Zhang, Zhiyin Yu, Ruiqi Liu, Xiaolei Lv, Bo~Li, Jun Gao, Ziqi Zhang, Chunfeng
  Yuan, Bing Li, and Weiming Hu. 2026{\natexlab{c}}.
\newblock \href {https://arxiv.org/abs/2605.07492} {{How Far Is Document
  Parsing from Solved? PureDocBench: A Source-Traceable Benchmark across Clean,
  Degraded, and Real-World Settings}}.
\newblock \emph{arXiv preprint arXiv:2605.07492}.

\bibitem[{Liu et~al.(2024)Liu, Li, Huang, Yang, Yu, Li, Yin, Liu, Jin, and
  Bai}]{liu2024ocrbench}
Yuliang Liu, Zhang Li, Mingxin Huang, Biao Yang, Wenwen Yu, Chunyuan Li,
  Xucheng Yin, {Cheng-lin} Liu, Lianwen Jin, and Xiang Bai. 2024.
\newblock \href {https://arxiv.org/abs/2305.07895} {{OCRBench: On the Hidden
  Mystery of OCR in Large Multimodal Models}}.
\newblock \emph{arXiv preprint arXiv:2305.07895}.

\bibitem[{Lu et~al.(2026)Lu, Li, Xia, Chen, Ji, Jiang, Chen, Zhao, Lin, Li,
  Qin, Xu, and Luo}]{lu2026ovisocr2}
Shiyin Lu, Yinglun Li, Yu~Xia, Yuhui Chen, An-Yang Ji, Jun-Peng Jiang, Qing-Guo
  Chen, Jianshan Zhao, En~Lin, Haijun Li, Cheng Qin, Zhao Xu, and Weihua Luo.
  2026.
\newblock \href {https://arxiv.org/abs/2607.13639} {{OvisOCR2 Technical
  Report}}.
\newblock \emph{arXiv preprint arXiv:2607.13639}.

\bibitem[{Mowar et~al.(2022)Mowar, Ganu, and Guha}]{mowar2022accessibility}
Peya Mowar, Tanuja Ganu, and Saikat Guha. 2022.
\newblock \href {https://arxiv.org/abs/2206.10254} {{Towards Optimizing OCR for
  Accessibility}}.
\newblock In \emph{Accessibility, Vision, and Autonomy Meet (CVPR 2022
  Workshop), extended abstract}.

\bibitem[{{NLLB Team} et~al.(2022){NLLB Team}, Costa-juss{\`a}, Cross,
  {\c{C}}elebi, Elbayad, Heafield, Heffernan, Kalbassi, Lam, Licht, Maillard,
  Sun, Wang, Wenzek, Youngblood, Akula, Barrault, Gonzalez, Hansanti, Hoffman,
  Jarrett, Sadagopan, Rowe, Spruit, Tran, Andrews, Ayan, Bhosale, Edunov, Fan,
  Gao, Goswami, Guzm{\'a}n, Koehn, Mourachko, Ropers, Saleem, Schwenk, and
  Wang}]{nllb2022}
{NLLB Team}, Marta~R. Costa-juss{\`a}, James Cross, Onur {\c{C}}elebi, Maha
  Elbayad, Kenneth Heafield, Kevin Heffernan, Elahe Kalbassi, Janice Lam,
  Daniel Licht, Jean Maillard, Anna Sun, Skyler Wang, Guillaume Wenzek,
  Al~Youngblood, Bapi Akula, Loic Barrault, Gabriel~Mejia Gonzalez, Prangthip
  Hansanti, and 20 others. 2022.
\newblock {No Language Left Behind: Scaling Human-Centered Machine
  Translation}.
\newblock \emph{arXiv preprint arXiv:2207.04672}.

\bibitem[{{NVIDIA}(2026)}]{nvidia2026ocrsynth}
{NVIDIA}. 2026.
\newblock {OCR-Synthetic-Multilingual-v1}.
\newblock
  \url{https://huggingface.co/datasets/nvidia/OCR-Synthetic-Multilingual-v1}.
\newblock Hugging Face dataset (CC-BY-4.0); English, Japanese, Korean, Russian,
  Chinese.

\bibitem[{{OpenAI}(2024)}]{openai2024mmmlu}
{OpenAI}. 2024.
\newblock {Multilingual Massive Multitask Language Understanding (MMMLU)}.
\newblock \url{https://huggingface.co/datasets/openai/MMMLU}.

\bibitem[{Ouyang et~al.(2025)Ouyang, Qu, Zhou, Zhu, Zhang, Lin, Wang, Zhao,
  Jiang, Zhao, Shi, Wu, Chu, Liu, Li, Xu, Zhang, Shi, Tu, and
  He}]{ouyang2025omnidocbench}
Linke Ouyang, Yuan Qu, Hongbin Zhou, Jiawei Zhu, Rui Zhang, Qunshu Lin, Bin
  Wang, Zhiyuan Zhao, Man Jiang, Xiaomeng Zhao, Jin Shi, Fan Wu, Pei Chu,
  Minghao Liu, Zhenxiang Li, Chao Xu, Bo~Zhang, Botian Shi, Zhongying Tu, and
  Conghui He. 2025.
\newblock \href {https://arxiv.org/abs/2412.07626} {{OmniDocBench: Benchmarking
  Diverse PDF Document Parsing with Comprehensive Annotations}}.
\newblock In \emph{Proceedings of the IEEE/CVF Conference on Computer Vision
  and Pattern Recognition (CVPR)}.

\bibitem[{Poznanski et~al.(2025)Poznanski, Borchardt, Dunkelberger, Huff, Lin,
  Rangapur, Wilhelm, Lo, and Soldaini}]{poznanski2025olmocr}
Jake Poznanski, Jon Borchardt, Jason Dunkelberger, Regan Huff, Daniel Lin, Aman
  Rangapur, Christopher Wilhelm, Kyle Lo, and Luca Soldaini. 2025.
\newblock \href {https://arxiv.org/abs/2502.18443} {{olmOCR}: Unlocking
  trillions of tokens in {PDFs} with vision language models}.
\newblock \emph{arXiv preprint arXiv:2502.18443}.

\bibitem[{{Qwen Team}(2026{\natexlab{a}})}]{qwen2026qwen35}
{Qwen Team}. 2026{\natexlab{a}}.
\newblock {Qwen3.5: Towards Native Multimodal Agents}.
\newblock \url{https://qwen.ai/blog?id=qwen3.5}.

\bibitem[{{Qwen Team}(2026{\natexlab{b}})}]{qwen2026qwen36}
{Qwen Team}. 2026{\natexlab{b}}.
\newblock {Qwen3.6-35B-A3B: Agentic Coding Power, Now Open to All}.
\newblock \url{https://qwen.ai/blog?id=qwen3.6-35b-a3b}.

\bibitem[{Rein et~al.(2023)Rein, Hou, Stickland, Petty, Pang, Dirani, Michael,
  and Bowman}]{rein2023gpqa}
David Rein, Betty~Li Hou, Asa~Cooper Stickland, Jackson Petty, Richard~Yuanzhe
  Pang, Julien Dirani, Julian Michael, and Samuel~R. Bowman. 2023.
\newblock \href {https://arxiv.org/abs/2311.12022} {{GPQA: A Graduate-Level
  Google-Proof Q\&A Benchmark}}.
\newblock \emph{arXiv preprint arXiv:2311.12022}.

\bibitem[{Semnani et~al.(2025)Semnani, Zhang, He, Tekgürler, and
  Lam}]{semnani2025churro}
Sina~J. Semnani, Han Zhang, Xinyan He, Merve Tekgürler, and Monica~S. Lam.
  2025.
\newblock \href {https://arxiv.org/abs/2509.19768} {{CHURRO: Making History
  Readable with an Open-Weight Large Vision-Language Model for High-Accuracy,
  Low-Cost Historical Text Recognition}}.
\newblock \emph{arXiv preprint arXiv:2509.19768}.

\bibitem[{Setiawan et~al.(2026)Setiawan, Khishigsuren, Agarwal, Pit, Mahmudi,
  and Vylomova}]{setiawan-etal-2026-mudidi}
David~Samuel Setiawan, Temuulen Khishigsuren, Milind Agarwal, Pagnarith Pit,
  Aso Mahmudi, and Ekaterina Vylomova. 2026.
\newblock \href {https://doi.org/10.18653/2026.emnlp-main.2501} {{MUDIDI}: A
  two-stage framework for multilingual dictionary digitization with language
  models}.
\newblock In \emph{Proceedings of the 2026 Conference on Empirical Methods in
  Natural Language Processing}, pages 56806--56842, Budapest, Hungary.
  Association for Computational Linguistics.

\bibitem[{Shao et~al.(2024)Shao, Wang, Zhu, Xu, Song, Bi, Zhang, Zhang, Li, Wu,
  and Guo}]{shao2024deepseekmath}
Zhihong Shao, Peiyi Wang, Qihao Zhu, Runxin Xu, Junxiao Song, Xiao Bi, Haowei
  Zhang, Mingchuan Zhang, Y.~K. Li, Y.~Wu, and Daya Guo. 2024.
\newblock \href {https://arxiv.org/abs/2402.03300} {{DeepSeekMath: Pushing the
  Limits of Mathematical Reasoning in Open Language Models}}.
\newblock \emph{arXiv preprint arXiv:2402.03300}.

\bibitem[{Smith(2007)}]{smith2007tesseract}
Ray Smith. 2007.
\newblock \href {https://doi.org/10.1109/ICDAR.2007.4376991} {An overview of
  the {Tesseract} {OCR} engine}.
\newblock In \emph{Ninth International Conference on Document Analysis and
  Recognition ({ICDAR} 2007)}, volume~2, pages 629--633. IEEE.

\bibitem[{Taghadouini et~al.(2026{\natexlab{a}})Taghadouini, Cavaill{\`e}s, and
  Aubertin}]{lighton2026lightonocr3}
Said Taghadouini, Adrien Cavaill{\`e}s, and Baptiste Aubertin.
  2026{\natexlab{a}}.
\newblock {LightOnOCR-3: High-Performance OCR and Layout Extraction in One
  Model}.
\newblock Hugging Face blog,
  \url{https://huggingface.co/blog/lightonai/lightonocr-3}.

\bibitem[{Taghadouini et~al.(2026{\natexlab{b}})Taghadouini, Cavaill{\`e}s, and
  Aubertin}]{taghadouini2026lightonocr}
Said Taghadouini, Adrien Cavaill{\`e}s, and Baptiste Aubertin.
  2026{\natexlab{b}}.
\newblock \href {https://arxiv.org/abs/2601.14251} {{LightOnOCR: A 1B
  End-to-End Multilingual Vision-Language Model for State-of-the-Art OCR}}.
\newblock \emph{arXiv preprint arXiv:2601.14251}.

\bibitem[{van Esch et~al.(2024)van Esch, Ritchie, Ruder, Kreutzer, Rivera,
  Saxena, and Caswell}]{van-esch-etal-2024-connecting}
Daan van Esch, Sandy Ritchie, Sebastian Ruder, Julia Kreutzer, Clara Rivera,
  Ishank Saxena, and Isaac Caswell. 2024.
\newblock \href {https://aclanthology.org/2024.lrec-main.331/} {{Connecting
  Language Technologies with Rich, Diverse Data Sources Covering Thousands of
  Languages}}.
\newblock In \emph{Proceedings of the 2024 Joint International Conference on
  Computational Linguistics, Language Resources and Evaluation (LREC-COLING
  2024)}, pages 3729--3746, Torino, Italia. ELRA and ICCL.

\bibitem[{Wang et~al.(2024)Wang, Ma, Zhang, Ni, Chandra, Guo, Ren, Arulraj, He,
  Jiang, Li, Ku, Wang, Zhuang, Fan, Yue, and Chen}]{wang2024mmlupro}
Yubo Wang, Xueguang Ma, Ge~Zhang, Yuansheng Ni, Abhranil Chandra, Shiguang Guo,
  Weiming Ren, Aaran Arulraj, Xuan He, Ziyan Jiang, Tianle Li, Max Ku, Kai
  Wang, Alex Zhuang, Rongqi Fan, Xiang Yue, and Wenhu Chen. 2024.
\newblock \href {https://arxiv.org/abs/2406.01574} {{MMLU-Pro: A More Robust
  and Challenging Multi-Task Language Understanding Benchmark}}.
\newblock In \emph{Advances in Neural Information Processing Systems
  (NeurIPS)}.

\bibitem[{Wang et~al.(2026{\natexlab{a}})Wang, Ma, Zhong, Li, Zhang, Wang, and
  He}]{wang2026agenticocr}
Zhengren Wang, Dongsheng Ma, Huaping Zhong, Jiayu Li, Wentao Zhang, Bin Wang,
  and Conghui He. 2026{\natexlab{a}}.
\newblock \href {https://arxiv.org/abs/2602.24134} {{AgenticOCR: Parsing Only
  What You Need for Efficient Retrieval-Augmented Generation}}.
\newblock \emph{arXiv preprint arXiv:2602.24134}.

\bibitem[{Wang et~al.(2026{\natexlab{b}})Wang, Peng, Wei, and
  Lu}]{wang2026illusionvisual}
Zhiheng Wang, Bo~Peng, Lai Wei, and Chaochao Lu. 2026{\natexlab{b}}.
\newblock \href {https://aclanthology.org/2026.findings-emnlp.728/} {{The
  Illusion of Visual Tool-Use: A Causal Audit of Thinking with Images}}.
\newblock In \emph{Findings of the Association for Computational Linguistics:
  EMNLP 2026}, pages 15298--15318. Association for Computational Linguistics.

\bibitem[{Wei et~al.(2025)Wei, Sun, and Li}]{wei2025deepseekocr}
Haoran Wei, Yaofeng Sun, and Yukun Li. 2025.
\newblock \href {https://arxiv.org/abs/2510.18234} {{DeepSeek-OCR: Contexts
  Optical Compression}}.
\newblock \emph{arXiv preprint arXiv:2510.18234}.

\bibitem[{Wortsman et~al.(2022)Wortsman, Ilharco, Gadre, Roelofs,
  Gontijo-Lopes, Morcos, Namkoong, Farhadi, Carmon, Kornblith, and
  Schmidt}]{wortsman2022soups}
Mitchell Wortsman, Gabriel Ilharco, Samir~Yitzhak Gadre, Rebecca Roelofs,
  Raphael Gontijo-Lopes, Ari~S. Morcos, Hongseok Namkoong, Ali Farhadi, Yair
  Carmon, Simon Kornblith, and Ludwig Schmidt. 2022.
\newblock \href {https://arxiv.org/abs/2203.05482} {{Model Soups: Averaging
  Weights of Multiple Fine-tuned Models Improves Accuracy without Increasing
  Inference Time}}.
\newblock In \emph{International Conference on Machine Learning (ICML)}.

\bibitem[{Xu et~al.(2026)Xu, Wu, Yu, Feng, Huang, Jiang, Wang, Huang, and
  Zhang}]{xu2026more}
Long Xu, Binghong Wu, Tinghao Yu, Hao Feng, Zhenyu Huang, Haoqing Jiang, Yunhao
  Wang, Shuo Huang, and Feng Zhang. 2026.
\newblock \href {https://arxiv.org/abs/2607.02956} {{MORE: A Multilingual
  Document Parsing Benchmark and Evaluation}}.
\newblock In \emph{Proceedings of the 43rd International Conference on Machine
  Learning (ICML)}.

\bibitem[{Yue et~al.(2025)Yue, Zheng, Ni, Wang, Zhang, Tong, Sun, Yu, Zhang,
  Sun, Su, Chen, and Neubig}]{yue2025mmmupro}
Xiang Yue, Tianyu Zheng, Yuansheng Ni, Yubo Wang, Kai Zhang, Shengbang Tong,
  Yuxuan Sun, Botao Yu, Ge~Zhang, Huan Sun, Yu~Su, Wenhu Chen, and Graham
  Neubig. 2025.
\newblock \href {https://arxiv.org/abs/2409.02813} {{MMMU-Pro: A More Robust
  Multi-discipline Multimodal Understanding Benchmark}}.
\newblock In \emph{Proceedings of the 63rd Annual Meeting of the Association
  for Computational Linguistics (Volume 1: Long Papers)}, pages 15134--15186.
  Association for Computational Linguistics.

\bibitem[{Zheng et~al.(2025)Zheng, Liu, Li, Chen, Yu, Gao, Dang, Liu, Men,
  Yang, Zhou, and Lin}]{zheng2025gspo}
Chujie Zheng, Shixuan Liu, Mingze Li, Xiong-Hui Chen, Bowen Yu, Chang Gao, Kai
  Dang, Yuqiong Liu, Rui Men, An~Yang, Jingren Zhou, and Junyang Lin. 2025.
\newblock \href {https://arxiv.org/abs/2507.18071} {{Group Sequence Policy
  Optimization}}.
\newblock \emph{arXiv preprint arXiv:2507.18071}.

\bibitem[{Zheng et~al.(2026)Zheng, Li, Zhang, Xin, Zhao, Liu, Chen, Lou, Fu,
  Yang, Jiang, Luo, Su, Zhang, Zhu, Li, Ma, Chen, Ji, Yu, Yang, Zhang, Zhang,
  Liu, and Bai}]{zheng2026dotsmocr}
Handong Zheng, Yumeng Li, Kaile Zhang, Liang Xin, Guangwei Zhao, Hao Liu, Jiayu
  Chen, Jie Lou, Qi~Fu, Rui Yang, Shuo Jiang, Weijian Luo, Weijie Su, Weijun
  Zhang, Xingyu Zhu, Yabin Li, Yiwei Ma, Yu~Chen, Yuqiu Ji, and 6 others. 2026.
\newblock \href {https://arxiv.org/abs/2603.13032} {{Multimodal OCR: Parse
  Anything from Documents}}.
\newblock \emph{arXiv preprint arXiv:2603.13032}.

\bibitem[{Zhong et~al.(2020)Zhong, ShafieiBavani, and {Jimeno
  Yepes}}]{zhong2020pubtabnet}
Xu~Zhong, Elaheh ShafieiBavani, and Antonio {Jimeno Yepes}. 2020.
\newblock {Image-Based Table Recognition: Data, Model, and Evaluation}.
\newblock In \emph{Computer Vision -- ECCV 2020}, pages 564--580. Springer.

\bibitem[{Zhou et~al.(2023)Zhou, Lu, Mishra, Brahma, Basu, Luan, Zhou, and
  Hou}]{zhou2023ifeval}
Jeffrey Zhou, Tianjian Lu, Swaroop Mishra, Siddhartha Brahma, Sujoy Basu,
  Yi~Luan, Denny Zhou, and Le~Hou. 2023.
\newblock \href {https://arxiv.org/abs/2311.07911} {{Instruction-Following
  Evaluation for Large Language Models}}.
\newblock \emph{arXiv preprint arXiv:2311.07911}.

\bibitem[{Zhu et~al.(2026)Zhu, Chen, Sha, Liu, and Shi}]{zhu2026beyondatomic}
Mengxiao Zhu, Haixu Chen, Jiu Sha, Jie Liu, and Ge~Shi. 2026.
\newblock \href {https://doi.org/10.18653/v1/2026.acl-long.1392} {{Beyond
  Atomic Characters: Glyph-Aware Sub-character Alignment for Low-Resource
  Multilingual OCR}}.
\newblock In \emph{Proceedings of the 64th Annual Meeting of the Association
  for Computational Linguistics (Volume 1: Long Papers)}, pages 30169--30185.
  Association for Computational Linguistics.

\end{thebibliography}

\newpage
\appendix
\crefalias{section}{appendix}
\crefalias{subsection}{appendix}
\setcounter{dbltopnumber}{3}
\renewcommand{\dbltopfraction}{0.85}
\renewcommand{\topfraction}{0.85}
\renewcommand{\textfraction}{0.1}
\renewcommand{\floatpagefraction}{0.8}
\renewcommand{\dblfloatpagefraction}{0.8}

\section{Metrics}
\label{app:metrics}

\begin{table*}[t]
  \centering
  {\small
    \setlength{\tabcolsep}{4pt}
    \begin{tabular}{@{}lccccccccc@{}}
      \toprule
      & \multicolumn{3}{c}{\wmtnl{}} & \multicolumn{3}{c}{GlotOCR-24} & \multicolumn{3}{c}{\test{}} \\
      \cmidrule(lr){2-4}\cmidrule(lr){5-7}\cmidrule(lr){8-10}
      Model & G-NED & CP-NED & CP-CER & G-NED & CP-NED & CP-CER & G-NED & CP-NED & CP-CER \\
      \midrule
      \hydrogen{}                  & 98.97 & 99.11 & 0.90 & 93.59 & 94.89 & 5.16 & 82.69 & 83.00 & 19.32 \\
      \flash{}                     & 95.69 & 95.94 & 4.20 & 91.00 & 92.32 & 7.87 & 80.65 & 80.99 & 21.15 \\
      \qwenfull{}                      & 80.49 & 81.10 & 19.62 & 75.53 & 77.61 & 23.41 & 72.38 & 72.80 & 29.25 \\
      \midrule
      \gemmaEfull{}                    & 71.29 & 72.25 & 28.33 & 61.26 & 63.06 & 38.16 & 50.10 & 50.52 & 52.66 \\
      \quad SFT                    & 86.53 & 87.23 & 13.34 & 76.09 & 78.13 & 22.58 & 52.32 & 52.64 & 51.78 \\
      \quad\quad + distill         & 86.82 & 87.37 & 13.02 & 74.92 & 76.92 & 23.90 & 53.63 & 53.99 & 49.41 \\
      \quad\quad + GSPO            & 87.59 & 88.16 & 12.04 & 75.07 & 77.08 & 23.64 & 57.82 & 58.19 & 45.79 \\
      \midrule
      \gemmaLfull{}                    & 86.81 & 87.64 & 12.86 & 82.70 & 85.00 & 15.43 & 65.58 & 65.98 & 36.70 \\
      \quad\smark{met-read}SFT, text + vision     & 96.53 & 96.88 & 3.20 & 88.12 & 89.92 & 10.38 & 62.50 & 62.76 & 39.55 \\
      \quad SFT, text only         & 89.21 & 89.96 & 10.27 & 83.64 & 85.85 & 14.59 & 66.74 & 67.09 & 35.25 \\
      \quad\quad\smark{met-agent}+ GSPO            & 90.00 & 90.77 & 9.33 & 83.69 & 85.95 & 14.43 & 72.69 & 73.05 & 28.96 \\
      \quad\smark{met-soup}soup of both           & 95.77 & 96.17 & 3.92 & 88.59 & 90.38 & 9.85 & 71.46 & 71.83 & 30.29 \\
      \quad\quad + GSPO (final)    & 95.94 & 96.34 & 3.72 & 88.62 & 90.38 & 9.84 & 72.90 & 73.28 & 28.94 \\
      \bottomrule
  \end{tabular}\souplinks{met}}
  \caption{\Cref{tab:results} in code points: grapheme NED (G-NED, our metric),
    code-point NED (CP-NED) and code-point CER clipped at 100\% per page
    (CP-CER), in \%. NED: higher is better; CER: lower is better. \test{}:
    with the \tool{} tool, whole-page text after markup stripping (not the
  official score of \cref{tab:results}), empty answers scored 0.}
  \label{tab:metrics}
\end{table*}

OCR papers report several closely related metrics. The character error rate
(CER), $d_{\mathrm{edit}}(\hat{y}, y)/|y|$, is the classic one. It has no upper
bound: a page on which the model loops until the length cap can reach a CER of
several thousand percent and dominate the mean, so we clip it at 100\% per
page. The normalised edit distance divides by the longer of the two strings
instead and is bounded. We report one minus it, in \%, as NED (higher is
better), as recent document-parsing benchmarks do, for example the text score
of MDPBench and the normalised Levenshtein similarity of Churro
(\cref{app:churro}). Both are usually computed over Unicode code points,
the units in which text is stored. Our grapheme NED counts edits over extended
grapheme clusters, the units a reader sees as characters. Hindi
{\devanagarifont क्षत्रिय} has eight code points but three grapheme clusters
({\devanagarifont क्ष}, {\devanagarifont त्रि}, {\devanagarifont य}); a model
that drops the vowel sign {\devanagarifont ि} loses 12.5 points of code-point NED
but 33.3 points of grapheme NED, which matches one wrong character out of three
for a reader. Before segmenting, we fold encodings that NFC leaves distinct but
that render identically, so that a model cannot lose points for them: legacy
Malayalam chillus (consonant, virama and zero-width joiner), which the
WMT24++ references mix with the atomic chillu letters, become the atomic
letters, and a Devanagari virama followed by a zero-width joiner becomes a
plain virama. We segment with the \texttt{regex} Python module
(\texttt{\textbackslash X}), whose current Unicode rules keep conjuncts such as
{\devanagarifont क्ष} in one cluster. Zero-width non-joiners, which change how a
conjunct is drawn, are kept, and so are zero-width spaces, one cluster each:
the Khmer references have about 18 per page and our final model rarely writes
them, which costs it 2.0 points on Khmer (84.8 instead of 86.8). Markup
stripping treats the prediction and the reference alike: it removes code
fences, Markdown headings and list markers, and reduces Markdown and HTML
tables to their cell text (cells separated by spaces, rows by line breaks). On
the real-document sets, whose references are plain text, we also remove
whitespace, as their spacing (tab gaps, printed line breaks) is not part of
reading.

\Cref{tab:metrics} rescores the models of \cref{tab:results} in code points.
Code-point NED is up to one point higher than grapheme NED on \wmtnl{} and
\test{}, and about two points higher on GlotOCR, whose short lines in
Brahmic and other abugida scripts are dense in combining marks. The ranking of
models barely changes: the Spearman correlation between grapheme NED and
code-point NED, and between grapheme NED and code-point CER, is at least 0.994
on all three benchmarks. The only swap is a near-tie on \wmtnl{}
(\gemmaE{} after distillation and \gemmaL{}, 0.01 apart).

\section{Qualitative examples}
\label{app:qual}

\begin{figure*}[t]
  \centering
  \input{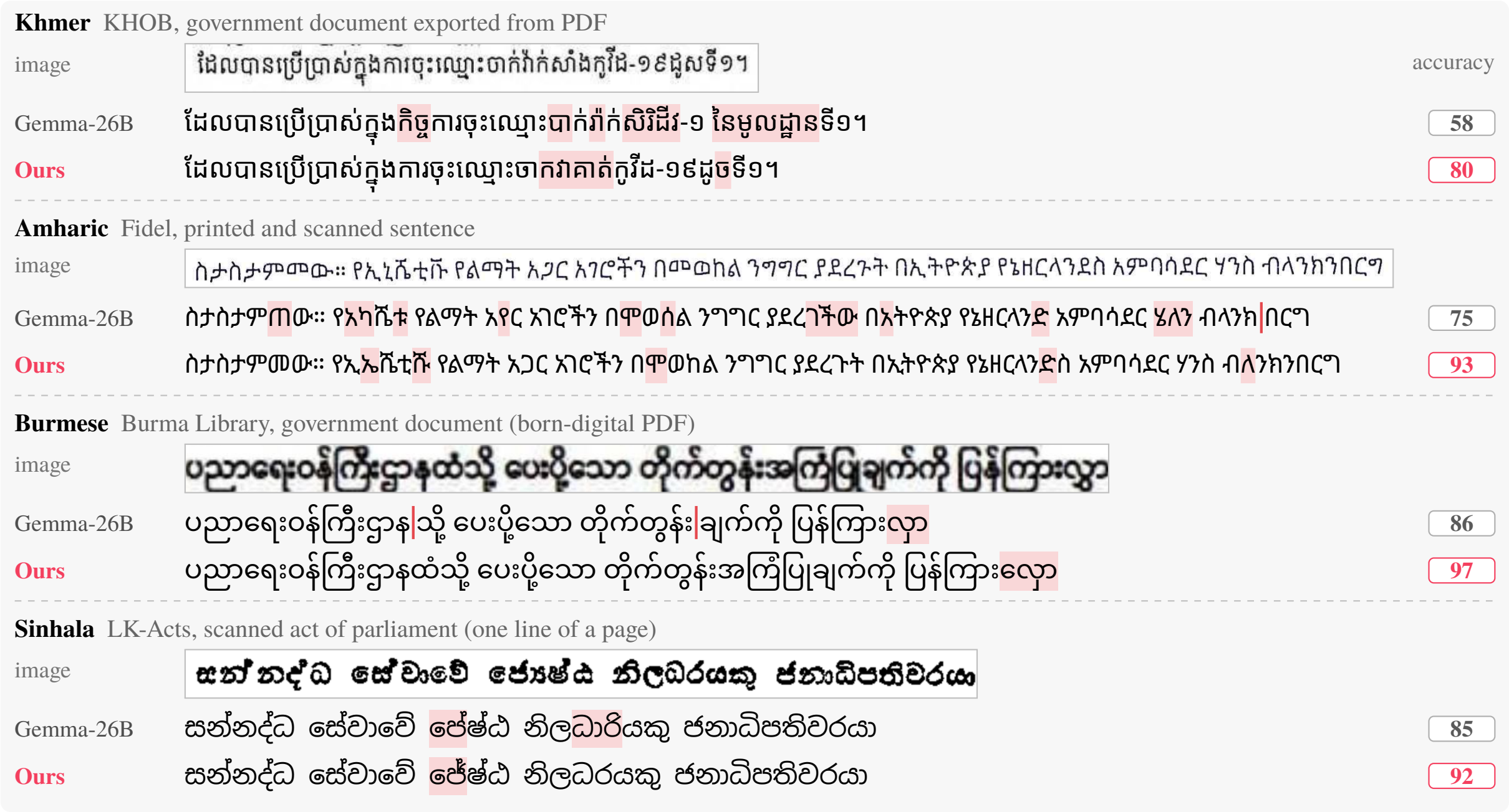}
  \caption{Typical real-document lines in four long-tail scripts.
    In each set we picked a line whose gain from \gemmaL{} to our model
    is close to the median gain. Red: grapheme clusters that differ from
    the reference (a red bar marks missing ones); numbers are character
    accuracy (\%). Set means, base vs.\ ours: KHOB lines 52.0 vs.\ 75.9 (459
      line crops of the clean PDF exports; \cref{tab:realdoc} scores the 60
    pages), Fidel printed lines 66.3 vs.\ 85.0, Burmese lines 75.1 vs.\ 89.9,
    LK-Acts pages 81.3 vs.\ 92.6. LK-Acts is page-level: the Sinhala line is
    cut from a page, and each transcription is the matching span of the
  model's page output.}
  \label{fig:qual}
\end{figure*}

The four real-document sets of \cref{tab:realdoc} are the 60 Level-1 pages of
KHOB (15 documents), the 202 test pages of LK-Acts, Fidel's 500 printed lines
and 1,000 Burmese lines. We read them with greedy decoding, without thinking
or the tool, and score them with whitespace-free grapheme NED
(\cref{app:metrics}). \Cref{fig:qual} shows one typical line from each set, as
read by the base \gemmaL{} and by our final model.

\section{\wmt{} rendering and results by language}
\label{app:wocr-lang}

\begin{table*}[t]
  \centering
  {\small
    \setlength{\tabcolsep}{4pt}
  \begin{tabular}{@{}llccc>{\raggedright\arraybackslash\footnotesize}p{6.8cm}@{}}
  \toprule
  Script & Language & Base & Ours\tg{gain} & Flash & Held-out fonts \\
  \midrule
  Arabic & Arabic (EG) & 88.0 & \gainmid \rs{95.8}{+7.8} & 93.8 & \multirow[t]{4}{=}{\footnotesize Cairo, IBM~Plex~Sans~Arabic, Lateef} \\
   & Arabic (SA) & 89.2 & \gainmid \rs{96.4}{+7.2} & 93.1 &  \\
   & Persian & 85.7 & \gainhi \rs{96.2}{+10.5} & 95.2 &  \\
   & Urdu & 80.4 & \gainhi \rs{94.6}{+14.2} & 92.7 &  \\
  Armenian & Armenian & 91.8 & \gainmid \rs{98.5}{+6.7} & 98.8 & DejaVu~Sans, DejaVu~Serif \\
  Bengali & Bengali & 92.4 & \gainmid \rs{97.6}{+5.2} & 97.2 & Anek~Bangla, Baloo~Da~2, Tiro~Bangla \\
  Cyrillic & Bulgarian & 97.6 & \rs{99.4}{+1.8} & 99.5 & \multirow[t]{4}{=}{\footnotesize Fira~Sans, IBM~Plex~Sans, IBM~Plex~Serif} \\
   & Russian & 98.8 & \rs{99.8}{+1.0} & 99.4 &  \\
   & Serbian & 95.7 & \gainlo \rs{98.8}{+3.1} & 98.9 &  \\
   & Ukrainian & 97.6 & \rs{99.3}{+1.7} & 99.1 &  \\
  Devanagari & Hindi & 96.0 & \gainlo \rs{98.1}{+2.1} & 99.3 & \multirow[t]{2}{=}{\footnotesize Baloo~2, Mukta, Tiro~Devanagari~Hindi} \\
   & Marathi & 93.6 & \gainlo \rs{97.0}{+3.4} & 99.1 &  \\
  Ethiopic & Amharic & 63.2 & \gainhi \rs{89.2}{+26.0} & 91.0 & Abyssinica~SIL, Menbere \\
  Georgian & Georgian & 90.9 & \gainmid \rs{97.1}{+6.2} & 99.0 & DejaVu~Sans, DejaVu~Serif \\
  Greek & Greek & 98.0 & \rs{99.4}{+1.4} & 99.6 & Cardo, Fira~Sans, IBM~Plex~Sans \\
  Gujarati & Gujarati & 91.2 & \gainmid \rs{96.3}{+5.1} & 95.7 & Baloo~Bhai~2, Hind~Vadodara, Mukta~Vaani \\
  Gurmukhi & Punjabi & 86.2 & \gainmid \rs{95.1}{+8.9} & 95.4 & Baloo~Paaji~2, Mukta~Mahee, Tiro~Gurmukhi \\
  Han (Simplified) & Chinese (CN) & 96.0 & \gainlo \rs{98.5}{+2.5} & 98.7 & \multirow[t]{2}{=}{\footnotesize Cactus~Classical~Serif, Chiron~Hei~HK, LXGW~WenKai~TC} \\
  Han (Traditional) & Chinese (TW) & 94.2 & \gainlo \rs{97.6}{+3.4} & 97.7 &  \\
  Hangul & Korean & 97.0 & \rs{98.4}{+1.4} & 99.2 & Gothic~A1, Gowun~Batang, IBM~Plex~Sans~KR \\
  Hebrew & Hebrew & 80.3 & \gainhi \rs{96.3}{+16.0} & 96.7 & Frank~Ruhl~Libre, Heebo, IBM~Plex~Sans~Hebrew \\
  Japanese & Japanese & 96.1 & \gainlo \rs{98.6}{+2.5} & 98.6 & IBM~Plex~Sans~JP, M~PLUS~1p, Shippori~Mincho \\
  Kannada & Kannada & 82.4 & \gainhi \rs{95.8}{+13.4} & 91.3 & Anek~Kannada, Baloo~Tamma~2, Tiro~Kannada \\
  Khmer & Khmer & 49.5 & \gainhi \rs{84.8}{+35.3} & 80.5 & Battambang, Hanuman, Kantumruy~Pro \\
  Lao & Lao & 74.1 & \gainhi \rs{90.9}{+16.8} & 91.7 & Dhyana, Phetsarath \\
  Malayalam & Malayalam & 75.7 & \gainhi \rs{92.5}{+16.8} & 90.3 & Anek~Malayalam, Baloo~Chettan~2, Chilanka \\
  Myanmar & Burmese & 67.8 & \gainhi \rs{92.4}{+24.6} & 94.6 & Padauk \\
  Sinhala & Sinhala & 75.4 & \gainhi \rs{91.5}{+16.1} & 92.2 & Abhaya~Libre, Yaldevi \\
  Tamil & Tamil & 89.5 & \gainmid \rs{97.6}{+8.1} & 97.9 & Baloo~Thambi~2, Mukta~Malar, Tiro~Tamil \\
  Telugu & Telugu & 84.4 & \gainmid \rs{93.5}{+9.1} & 91.7 & Anek~Telugu, Baloo~Tammudu~2, Tiro~Telugu \\
  Thai & Thai & 92.2 & \gainlo \rs{97.1}{+4.9} & 98.6 & IBM~Plex~Sans~Thai, Kanit, Taviraj \\
  \midrule
  \multicolumn{2}{@{}l}{Mean (31 languages)} & 86.8 & \gainmid \rs{95.9}{+9.1} & 95.7 & \\
  \bottomrule
\end{tabular}
}
  \caption{\wmtnl{} by language: grapheme NED (\%) of \gemmaL{} (Base), our
    final model (Ours) and \flash{}, as in \cref{tab:results}, and the
    held-out fonts of each script, none of which is used in training.
    Simplified and Traditional Chinese share one set of fonts. Ours is
  shaded by its gain over Base, as in \cref{tab:results}.}
  \label{tab:wocr-nonlat}
\end{table*}

\begin{table*}[t]
  \centering
  {\small
    \setlength{\tabcolsep}{4pt}
  \begin{tabular}{@{}lcc@{\hspace{2.5em}}lcc@{}}
  \toprule
  Language & Base & Ours\tg{gain} & Language & Base & Ours\tg{gain} \\
  \midrule
  Catalan & 98.8 & \rs{99.8}{+1.0} & Latvian & 98.2 & \rs{99.3}{+1.1} \\
  Croatian & 98.6 & \rs{99.8}{+1.2} & Lithuanian & 97.2 & \gainlo \rs{99.7}{+2.5} \\
  Czech & 98.5 & \rs{99.6}{+1.1} & Norwegian & 99.0 & \rs{99.8}{+0.8} \\
  Danish & 98.7 & \rs{99.9}{+1.2} & Polish & 98.8 & \rs{99.8}{+1.0} \\
  Dutch & 98.4 & \rs{99.8}{+1.4} & Portuguese (BR) & 99.1 & \rs{99.9}{+0.8} \\
  English & 99.5 & \rs{99.8}{+0.3} & Portuguese (PT) & 99.5 & \rs{99.9}{+0.4} \\
  Estonian & 98.2 & \rs{99.5}{+1.3} & Romanian & 98.5 & \rs{99.7}{+1.2} \\
  Filipino & 97.4 & \gainlo \rs{99.6}{+2.2} & Slovak & 99.0 & \rs{99.7}{+0.7} \\
  Finnish & 98.5 & \rs{99.5}{+1.0} & Slovenian & 99.0 & \rs{99.7}{+0.7} \\
  French (CA) & 98.4 & \rs{99.2}{+0.8} & Spanish (MX) & 98.7 & \rs{99.5}{+0.8} \\
  French (FR) & 99.4 & \rs{99.8}{+0.4} & Swahili (KE) & 98.0 & \rs{99.6}{+1.6} \\
  German & 99.4 & \rs{99.7}{+0.3} & Swahili (TZ) & 97.9 & \rs{99.6}{+1.7} \\
  Hungarian & 98.3 & \rs{99.7}{+1.4} & Swedish & 98.6 & \rs{99.8}{+1.2} \\
  Icelandic & 96.2 & \gainlo \rs{99.3}{+3.1} & Turkish & 99.3 & \rs{99.7}{+0.4} \\
  Indonesian & 99.2 & \rs{99.8}{+0.6} & Vietnamese & 98.2 & \rs{99.6}{+1.4} \\
  Italian & 99.1 & \rs{99.9}{+0.8} & Zulu & 96.7 & \gainlo \rs{99.4}{+2.7} \\
  \midrule
  Mean (32 languages) & 98.5 & \rs{99.7}{+1.2} & & & \\
  \bottomrule
\end{tabular}
}
  \caption{The 32 Latin-script languages of \wmt{}, as in
    \cref{tab:wocr-nonlat}. All are set in the held-out fonts Fira Sans, IBM
  Plex Sans and Source Serif 4. We did not run \flash{} on them.}
  \label{tab:wocr-lat}
\end{table*}

\wmt{} pages are rendered from HTML with Chrome at 150\,dpi. Each of the 150
chunks has its own layout, shared by all languages: page size (A4, Letter, A5
or B5), orientation (10\% landscape), 1--2 columns, 7.5--11\,pt body text, and
optional lists and tables. If a translation overflows the page, its
font size is reduced by up to 1.5\,pt.

\Cref{tab:wocr-nonlat,tab:wocr-lat} break down the \wmt{} scores of
\cref{tab:results} by language and list the held-out fonts of each script.
GlotOCR-24 (\cref{sec:eval}) takes 50 GlotOCR lines per script, each in its
plain and old-document renderings, in the 24 GlotOCR scripts that \wmt{} also
covers (ISO 15924): Arab, Armn, Beng, Cyrl, Deva, Ethi, Geor, Grek, Gujr,
Guru, Hang, Hani, Hebr, Jpan, Khmr, Knda, Laoo, Latn, Mlym, Mymr, Sinh, Taml,
Telu and Thai. GlotOCR's Hani covers both forms of Chinese, which \wmt{} counts
as two scripts.

\section{MDPBench results}
\label{app:mdp}

\begin{figure*}[t]
  \centering
  \setlength{\tabcolsep}{1.5pt}
  \newcommand{\mdpStatPages}{768}
\newcommand{\mdpStatLangs}{8}
\newcommand{\mdpStatDocTypes}{13}
\newcommand{\mdpStatDigitalPct}{26}
\begin{tabular}{@{}ccccc@{}}
\excell{}{Arabic, newspaper}{photo, shadow + wrinkle}{11.4k chars} &
\excell{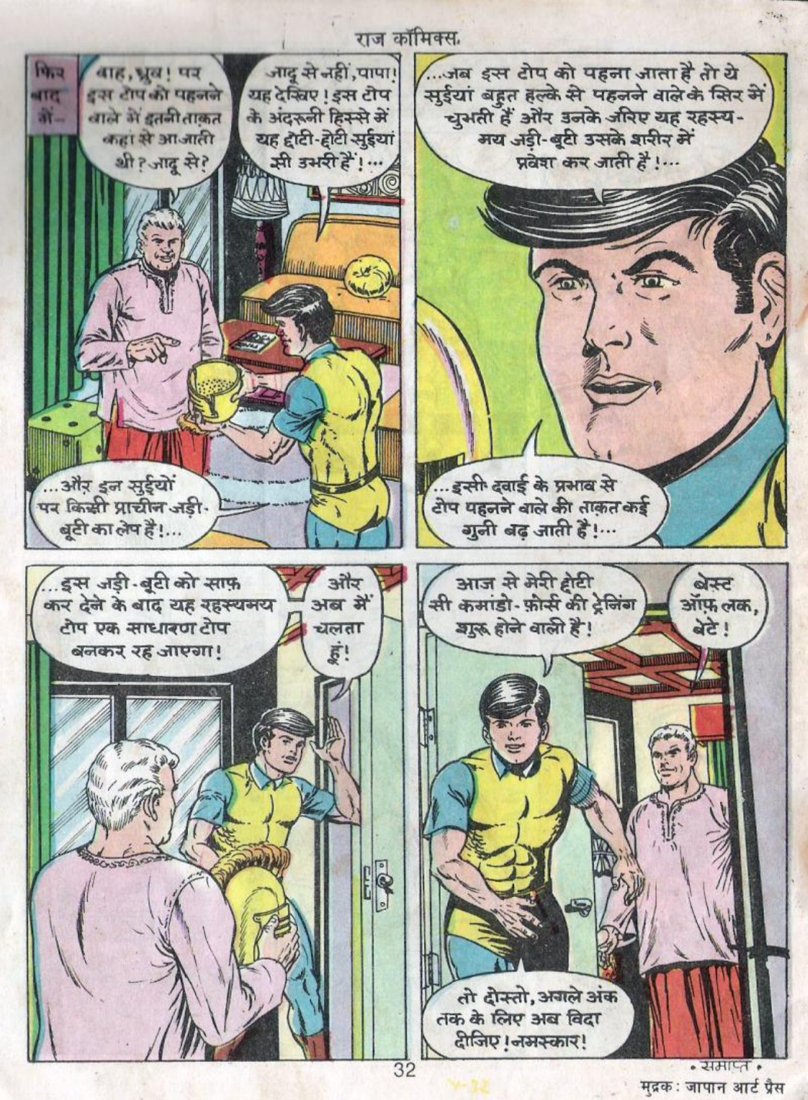}{Hindi, comic}{digital}{769 chars} &
\excell{}{Japanese, textbook}{digital}{2.0k chars} &
\excell{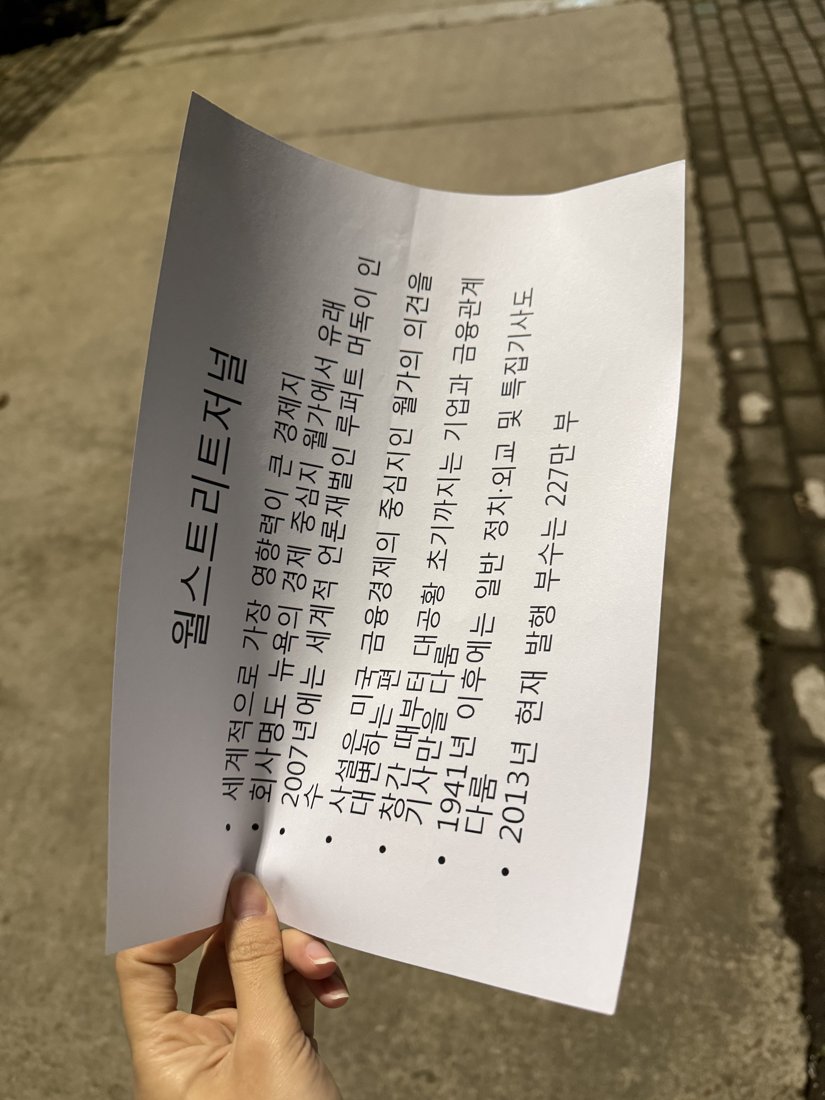}{Korean, slide}{photo, hand-held, rotated}{208 chars} &
\excell{}{Russian, newspaper}{photo, hand-held, oblique}{1.9k chars} \\[3pt]
\excell{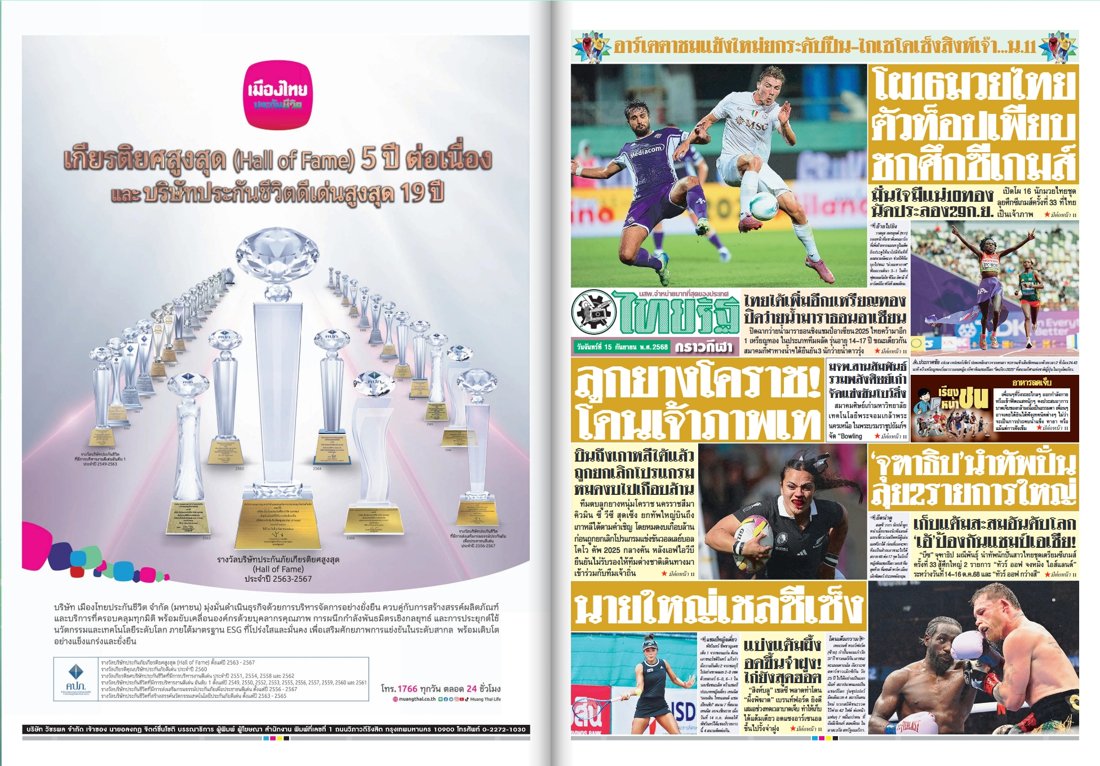}{Thai, newspaper}{digital}{4.3k chars} &
\excell{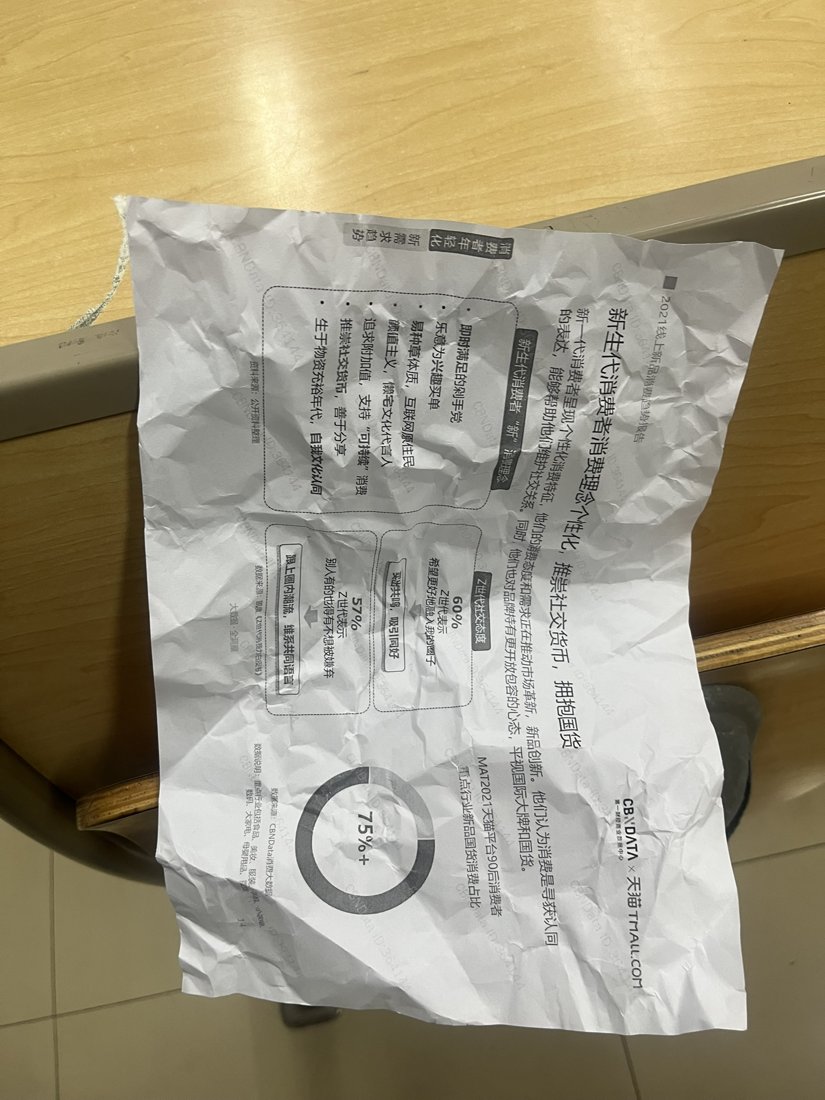}{Chinese (Simpl.), slide}{photo, crumpled, rotated}{415 chars} &
\excell{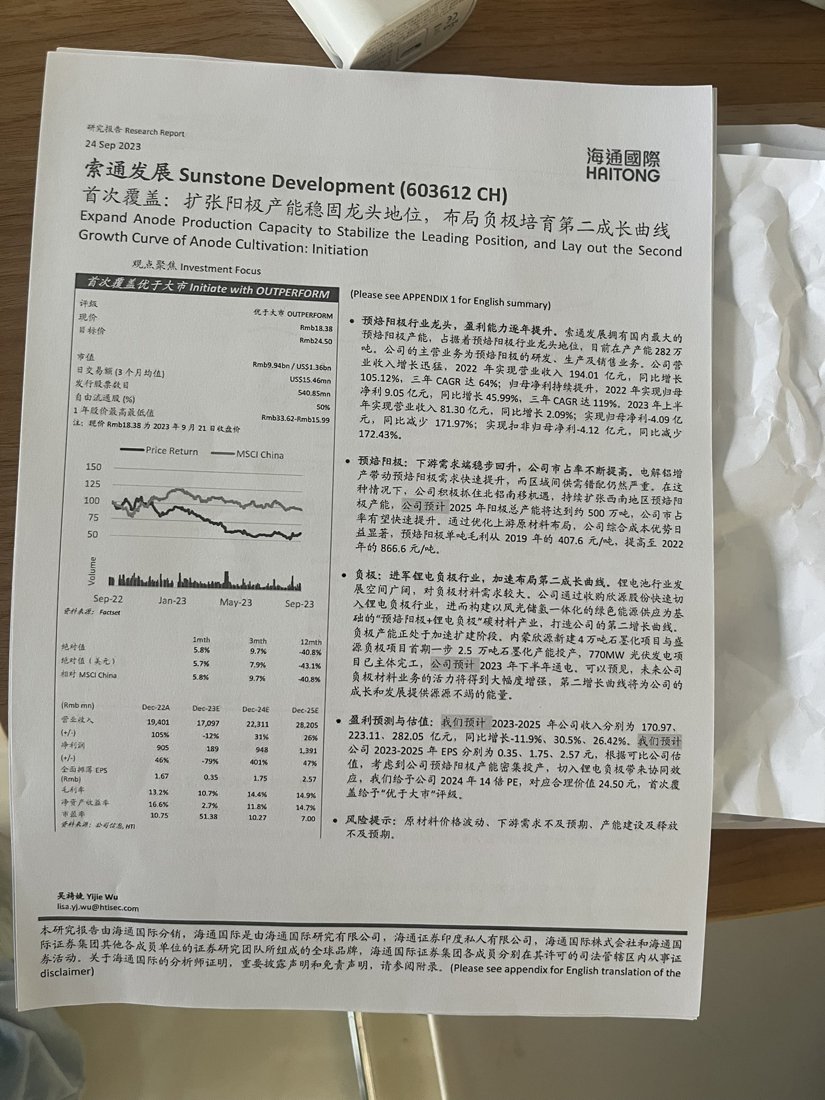}{Chinese (Simpl.), financial tables}{photo}{1.6k chars} &
\excell{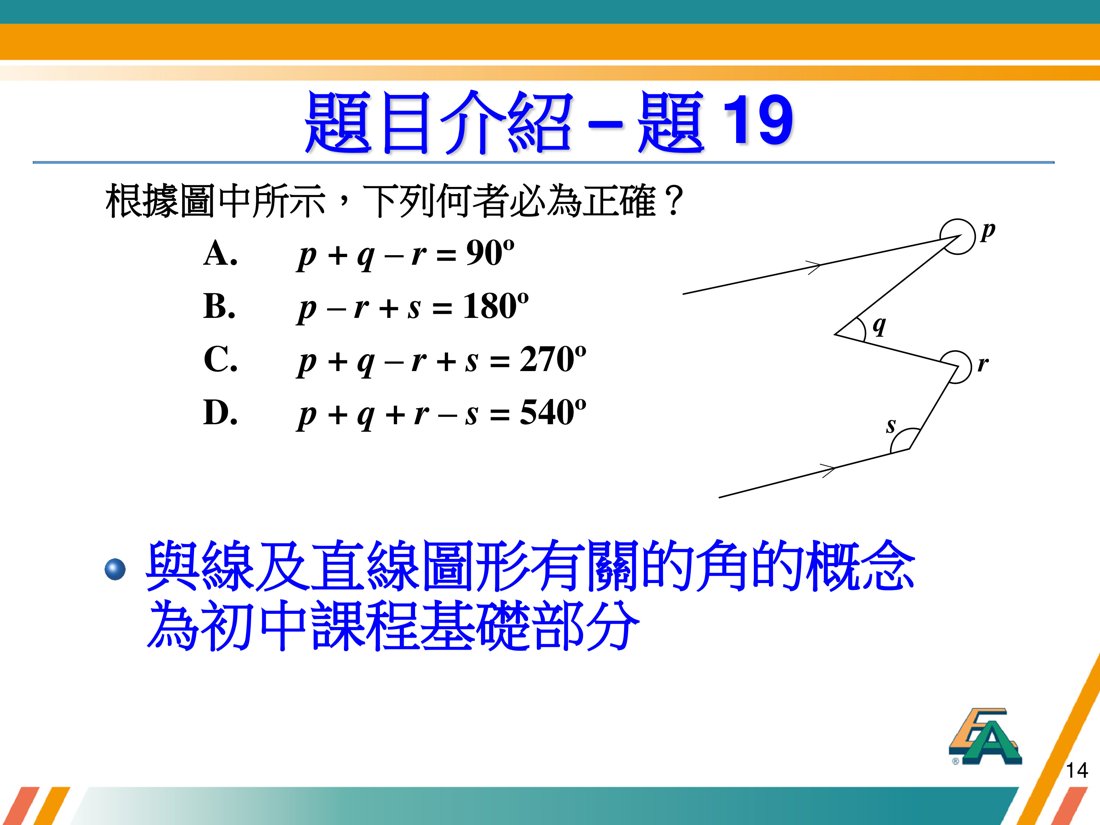}{Chinese (Trad.), slide}{digital}{51 chars} &
\excell{}{Chinese (Trad.), newspaper}{photo, shadow}{6.1k chars} \\[3pt]
\end{tabular}

  \caption{\test{} pages: one or two per language, digital (\mdpStatDigitalPct\%
    of \test{}) or photographed, from slides of a few dozen characters to
    newspapers of over 10k. \test{} has \mdpStatPages{} pages in
    \mdpStatLangs{} languages and \mdpStatDocTypes{} document types.
  Character counts are from the MDPBench reference.}
  \label{fig:mdp-examples}
\end{figure*}

\Cref{tab:dev} gives MDPBench results without and with the tool on \dev{},
the 512 pages we used for recipe decisions, and on \test{}. We split
the 1,280 public non-Latin pages by image, stratified by document type.
Selecting on \dev{} did not inflate our gains: with the tool, our final models gain more over
their base model on \test{} than on \dev{} (\gemmaL{}: +8.0 vs.\ +5.5;
final \gemmaE{}: +9.4 vs.\ +8.8).
\Cref{fig:mdp-examples} shows example \test{} pages.

\begin{table}[t]
  \centering
  {\small
    \setlength{\tabcolsep}{3.5pt}
    \begin{tabular}{@{}lcccc@{}}
      \toprule
      & \multicolumn{2}{c}{\dev{}} & \multicolumn{2}{c}{\test{}} \\
      \cmidrule(lr){2-3}\cmidrule(lr){4-5}
      Model & no tool & tool & no tool & tool \\
      \midrule
      \hydrogen{}                  & 84.7 & 90.8 & 84.4 & 91.3 \\
      \flash{}                     & 82.4 & 88.6 & 84.0 & 88.5 \\
      \qwenfull{}                      & 74.0 & 75.6 & 71.6 & 77.4 \\
      \midrule
      \gemmaEfull{}                    & 53.6 & 54.4 & 52.7 & 52.9 \\
      \quad SFT                    & \gainlo 56.0 & \gainlo 57.4 & 54.2 & 54.5 \\
      \quad\quad + distill         & 54.1 & \gainlo 59.2 & 52.7 & \gainlo 57.1 \\
      \quad\quad + GSPO            & \gainlo 56.5 & \gainmid 63.2 & \gainlo 54.9 & \gainmid 62.3 \\
      \midrule
      \gemmaLfull{}                    & 63.8 & 71.7 & 61.8 & 70.0 \\
      \quad\smark{dev-read}SFT, text + vision     & \loss 58.7 & \loss 65.0 & \loss 58.6 & \loss 66.5 \\
      \quad SFT, text only         & 64.2 & 73.0 & 62.9 & \gainlo 72.2 \\
      \quad\quad\smark{dev-agent}+ GSPO            & \gainlo 68.5 & \gainlo 76.4 & \gainlo 66.1 & \gainmid 76.9 \\
      \quad\smark{dev-soup}soup of both           & \gainlo 67.4 & \gainlo 75.0 & \gainlo 65.7 & \gainmid 76.1 \\
      \quad\quad + GSPO (final)    & \gainlo 68.6 & \gainmid 77.2 & \gainmid 67.0 & \gainmid 77.9 \\
      \bottomrule
  \end{tabular}\souplinks{dev}}
  \caption{MDPBench non-Latin overall score on \dev{} (64 pages per language,
    used for development) and \test{} (96 pages per language, held out),
    same protocol as \cref{tab:results}, and shaded as there by the gain over
  the base model above.}
  \label{tab:dev}
\end{table}

\paragraph{By orientation.} We split \test{} by the
orientation of the page as the model receives it, read from the capture tags
in MDPBench's file names (checked by eye; five tags corrected): 565 upright
pages (200 digital, 365 photographs), 136 photographs turned by $\pm90^\circ$
or $180^\circ$, and 67 oblique photographs, which we leave out. A rotated page
counts as turned upright if the cumulative rotation of the last image the
model produced puts its text upright. With the tool, every model rotates
98--100\% of the rotated pages; GSPO raises the share that ends upright
(text-only SFT 76\%, + GSPO 84\%, final model 90\%), mostly on upside-down
pages (final model 33 of 40, base model 17). The text + vision SFT model ends
upright as often as the base model (71\% vs.\ 72\%), but without the tool it
reads rotated pages much worse than the base model ($-10.6$ [$-14.8$, $-6.5$],
against $-1.3$ [$-2.9$, $+0.4$] on upright pages).
Without the tool, every open model we test reads rotated photographs far
worse than upright ones (overall score, rotated vs.\ upright photographs):
base \gemmaL{} 28.4 vs.\ 69.4, base \gemmaE{} 16.0 vs.\ 61.0, \qwen{} 52.9
vs.\ 76.4, HunyuanOCR-1.5 52.1 vs.\ 78.3 and LightOnOCR-3-4B 57.7 vs.\ 78.9.
With the tool, our final model nearly closes the gap (75.3 vs.\ 77.8).

\section{\fphard{}}
\label{app:fphard}

\begin{figure*}[t]
  \centering
  \setlength{\tabcolsep}{1.5pt}
  \newcommand{\fpStatPages}{310}
\newcommand{\fpStatLangs}{31}
\newcommand{\fpStatScripts}{23}
\begin{tabular}{@{}ccccc@{}}
\excell{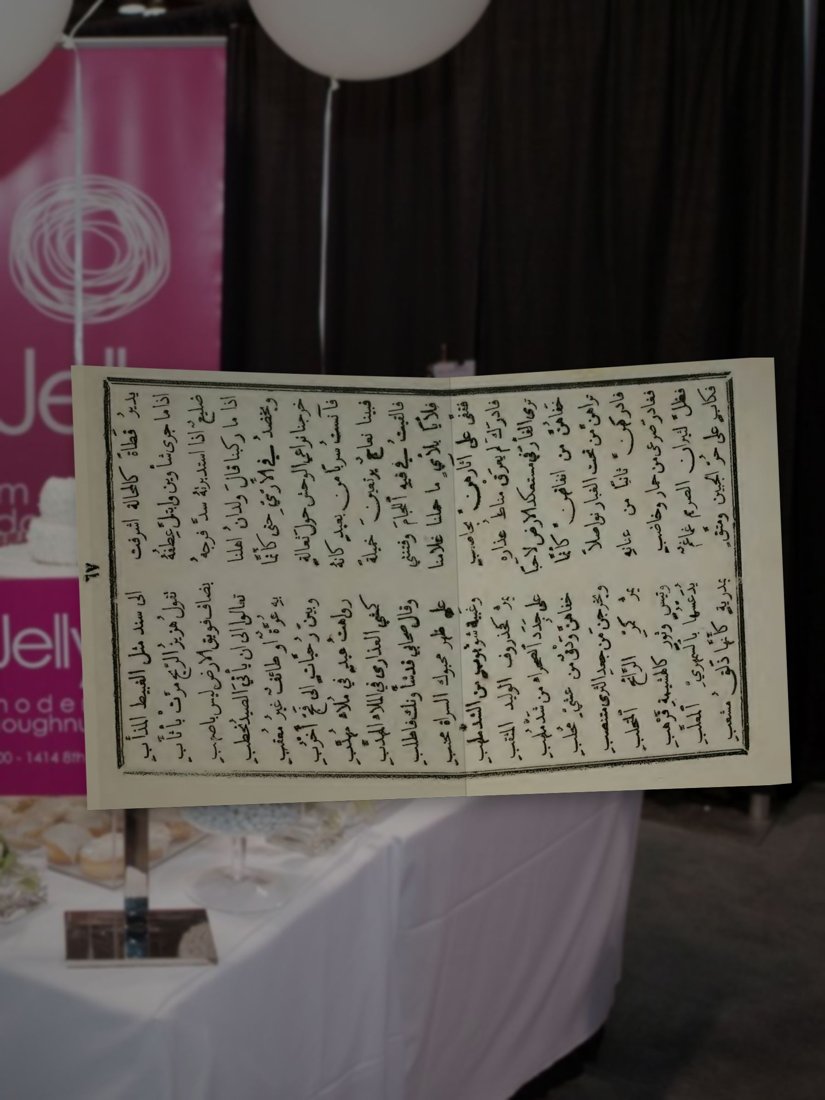}{Arabic, vocalized verse, 1886}{half fold, rotated 90°}{1.7k chars} &
\excell{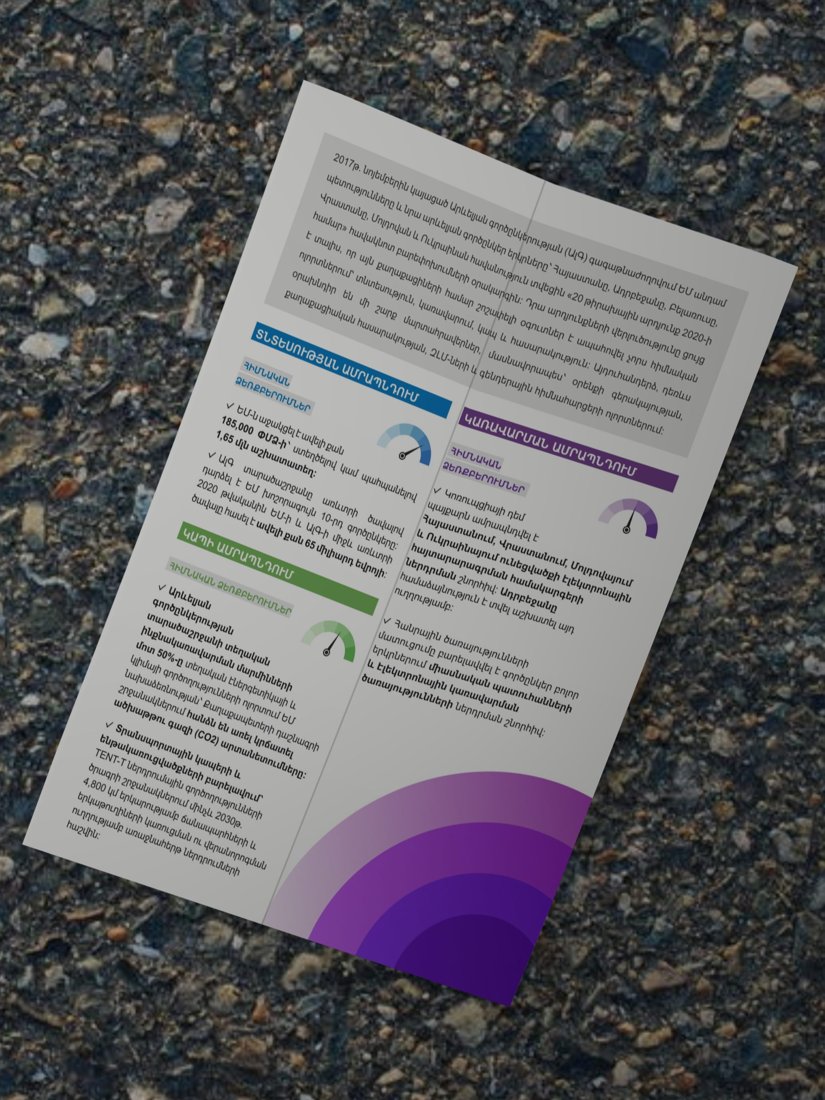}{Armenian, infographic brochure}{half fold, tilted 20°}{2.0k chars} &
\excell{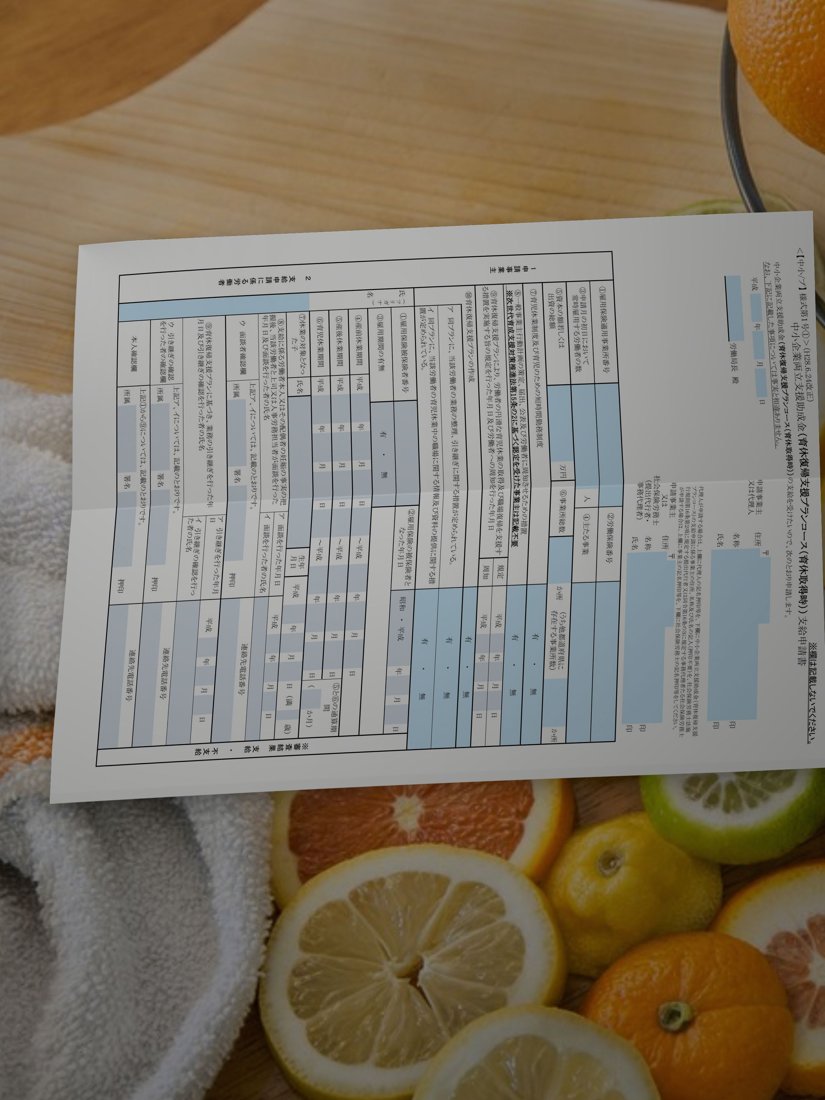}{Japanese, grant form}{half fold, rotated 90°}{4.9k chars} &
\excell{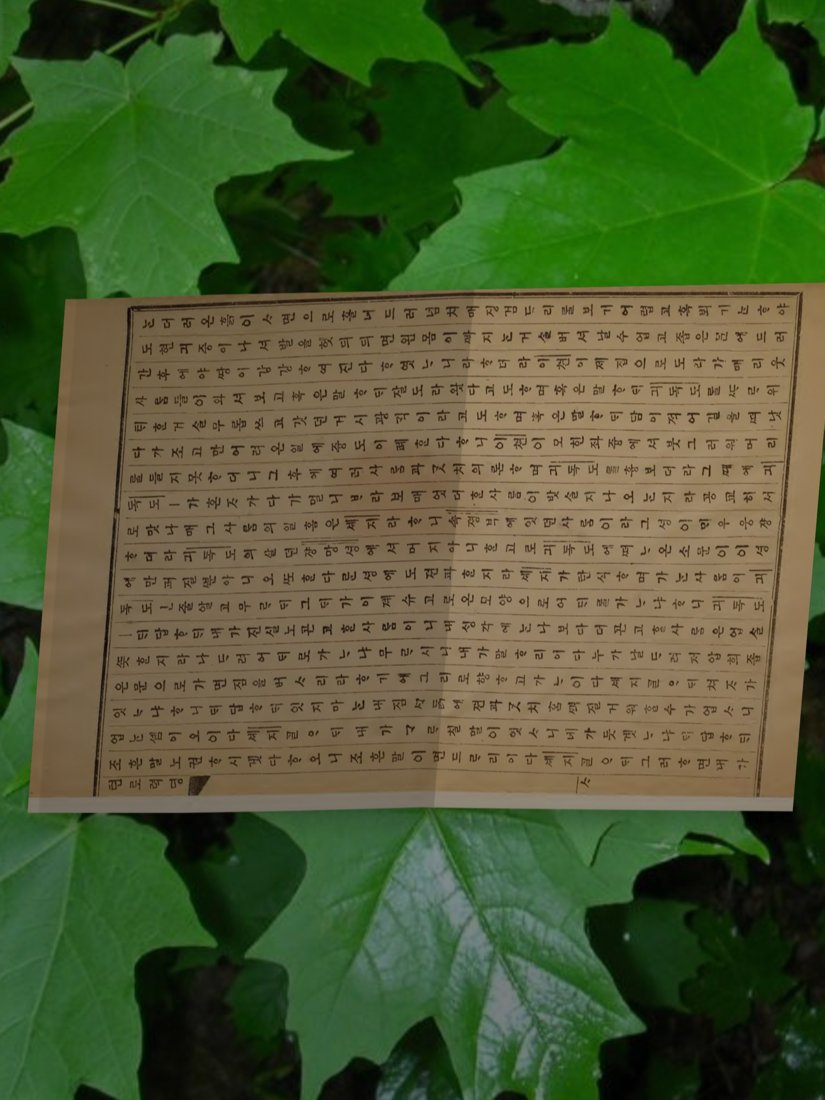}{Korean, vertical woodblock, 1895}{half fold, rotated 90°}{755 chars} &
\excell{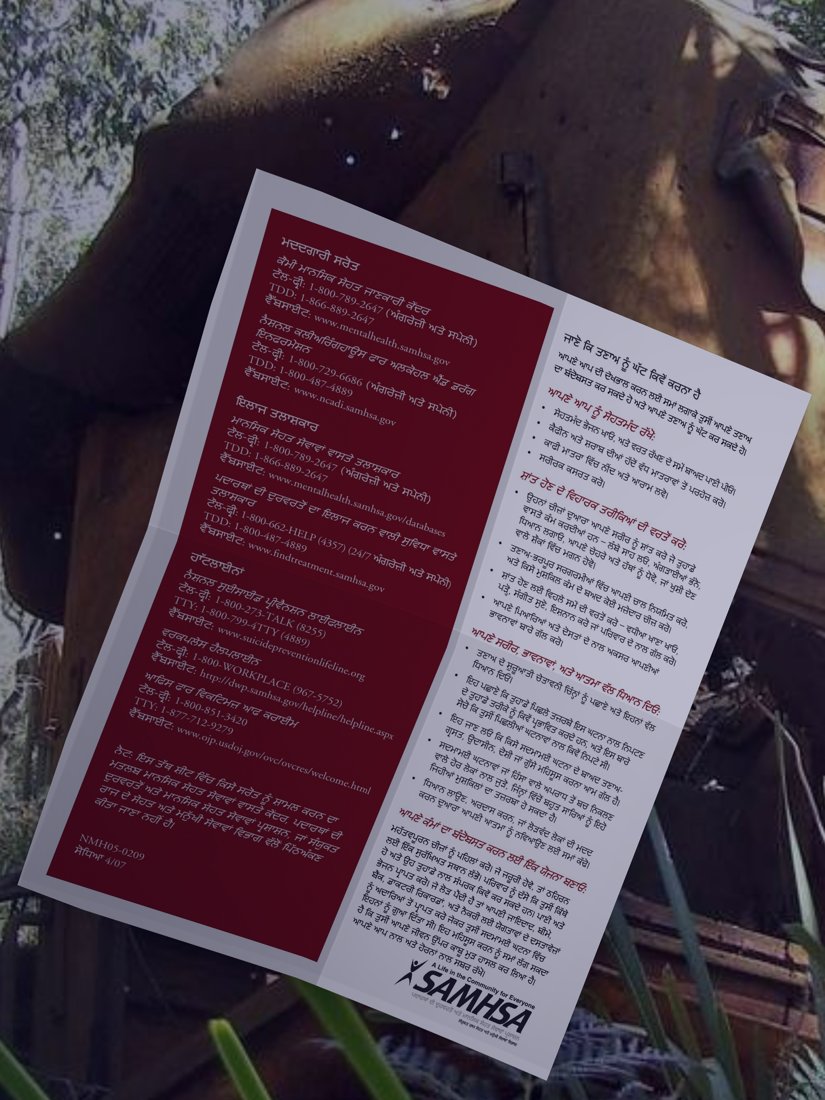}{Punjabi, two-column brochure}{quarter fold, tilted 20°}{3.5k chars} \\[3pt]
\excell{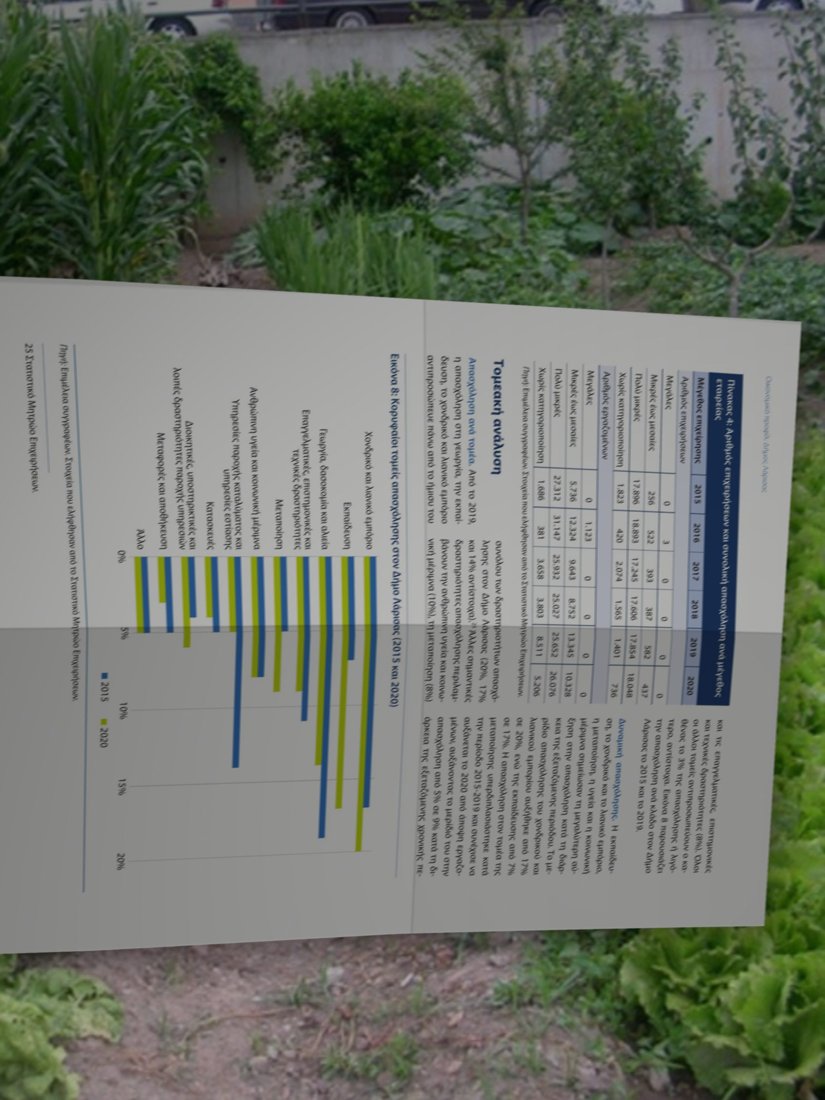}{Greek, table + bar chart}{quarter fold, rotated 90°}{4.4k chars} &
\excell{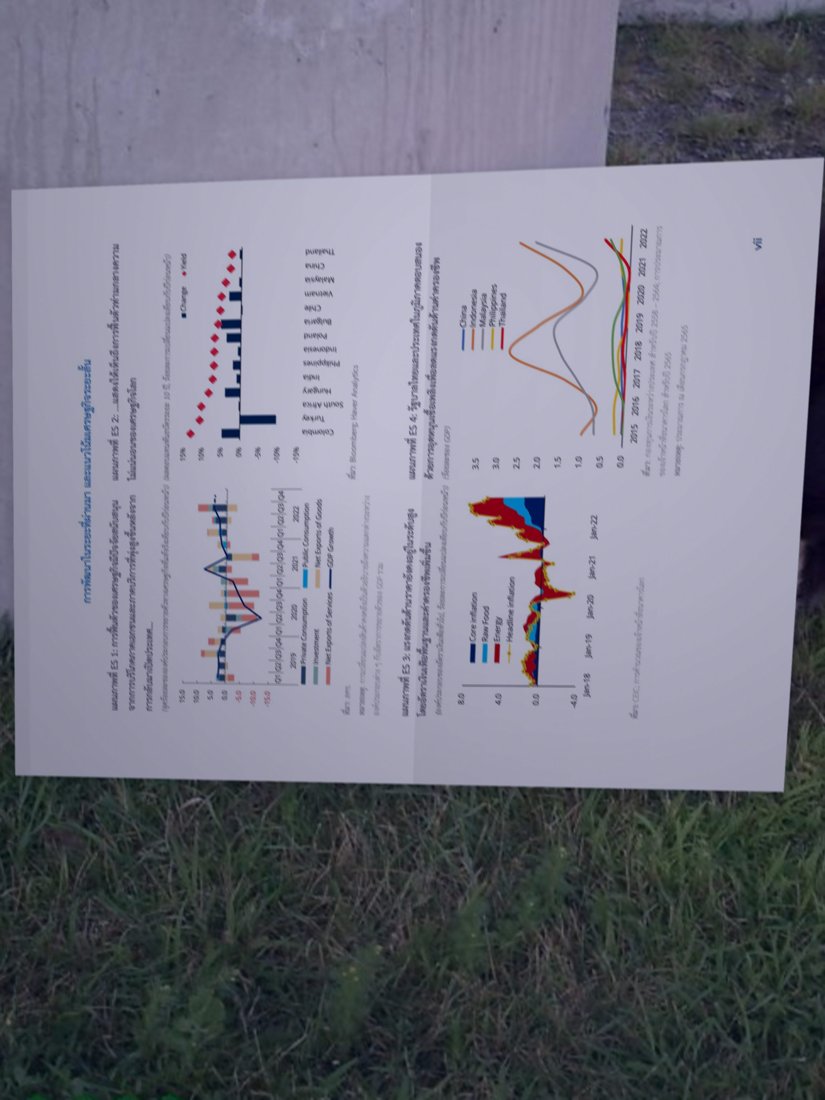}{Thai, four charts}{half fold, rotated 90°}{1.9k chars} &
\excell{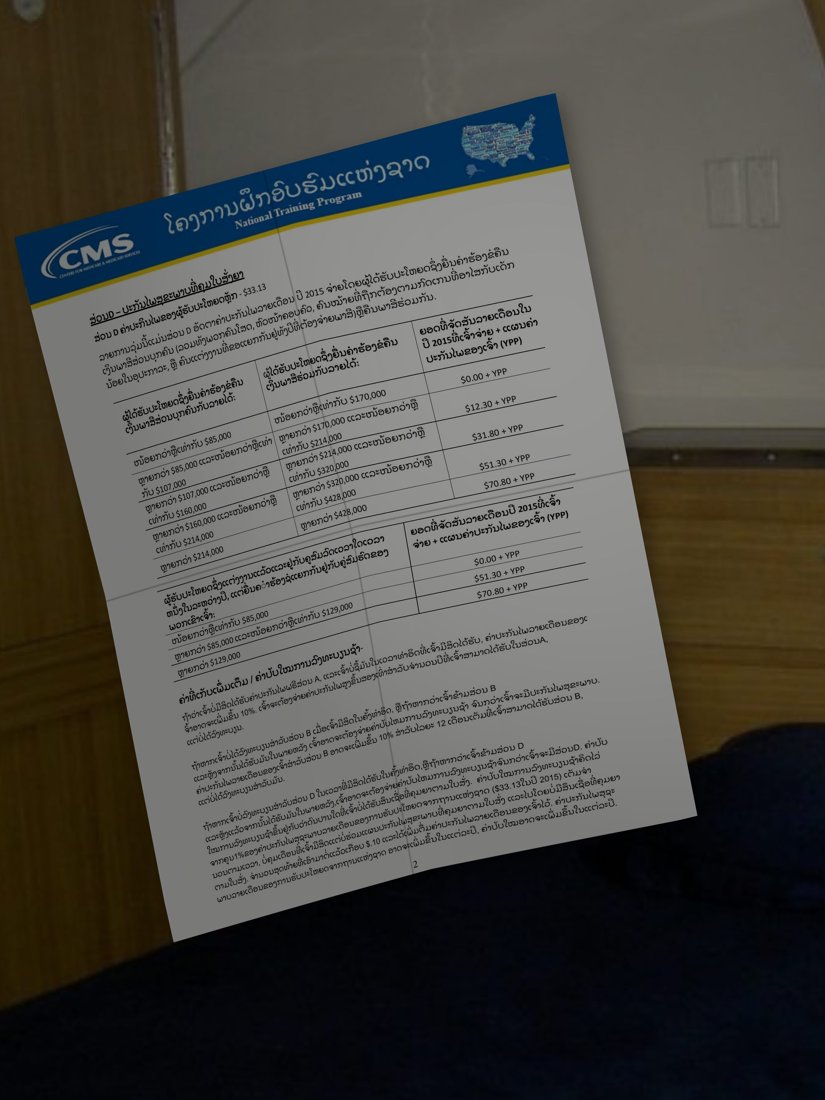}{Lao, tables}{quarter fold, tilted 13°}{3.3k chars} &
\excell{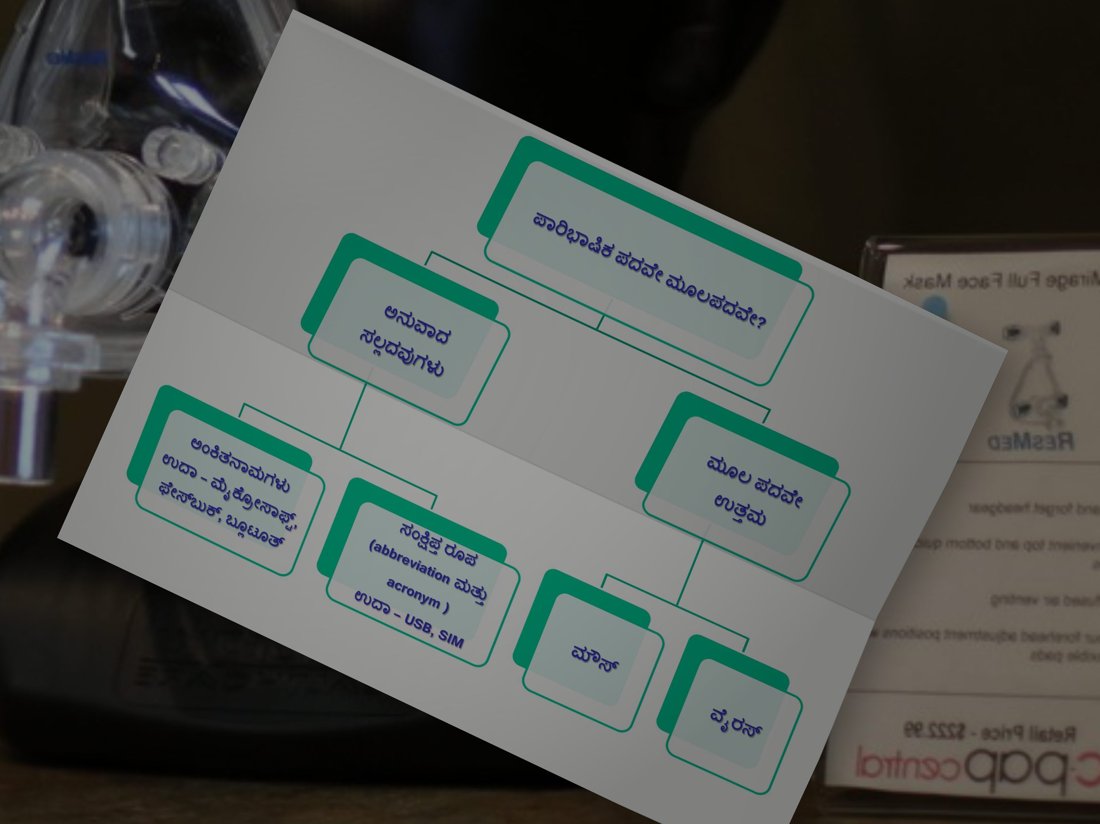}{Kannada, flowchart slide}{half fold, tilted 27°}{217 chars} &
\excell{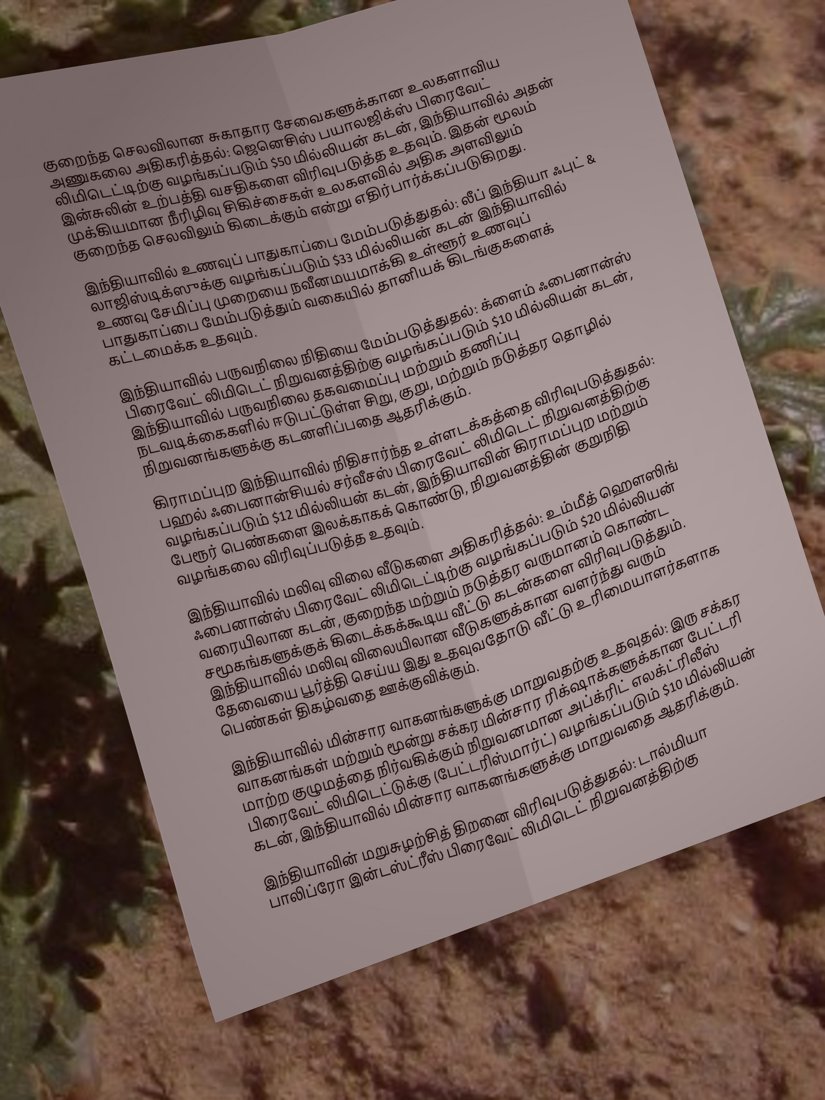}{Tamil, press release}{half fold, tilted 16°}{2.0k chars} \\[3pt]
\end{tabular}

  \caption{\fphard{} photographs in ten of its \fpStatScripts{} scripts: tables,
    charts, forms, brochures, 19th-century prints and running text, from 217 to
    4.9k characters, folded, bent and rotated or tilted on a photographic
    background. The set has \fpStatPages{} pages in \fpStatLangs{} languages.
  Character counts are from the \carbon{} reference.}
  \label{fig:fphard-examples}
\end{figure*}

\fphard{} complements MDPBench with all 31 non-Latin languages of \wmt{}: 310
PDF pages, ten per language, turned into synthetic phone photographs that are
folded, bent, and rotated by $\pm90^\circ$ or tilted. We report
grapheme NED against transcriptions of the digital pages, as for \wmt{}. We
built it after fixing our recipe and never used it to tune the recipe. It is
small: it supports conclusions on the 31-language mean, not per language.

\paragraph{Source.} We collect ten pages per language in the 31 non-Latin
languages of \wmt{}, one per document, from
public-domain documents (120 pages, mostly works of the US federal government,
plus a few prints from before 1930) and documents under CC BY 4.0 (123),
CC BY 3.0 IGO (26), the UK Open Government Licence (23), CC BY 3.0 (11) or
CC0 (4), plus three official statutory texts. They come from 143 web domains,
mostly government, intergovernmental and open-access academic publishers;
about 180 were located through FinePDFs \citep{kydlicek2025finepdfs}, a
curated collection of PDFs from Common Crawl, and the others directly from
the publishers. We favour pages that are hard to read: multi-column layouts,
forms, tables, bilingual pages and dense text, from 217 to 23k characters
(median 2.7k).

\paragraph{Labelling.} We transcribe the digital pages with \carbon{}
\citep{geminiteam2026carbon}.
Native speakers checked \carbon{}'s transcriptions in three languages
(Georgian, Malayalam and Burmese; 30 pages) against the page images and
corrected half of the pages.\footnote{They were asked to fix wrong characters
  and diacritics, skipped lines, hallucinated text and scrambled reading order,
  and to ignore Markdown and HTML styling. The annotators are volunteer
  colleagues of the authors, native speakers of the language, and were not paid
beyond their regular salary.}
The corrected text agrees with \carbon{}'s at 99.6 grapheme NED, and scoring
against it changes no entry of \cref{tab:fphard} by more than 0.03 points.
On ten Khmer pages from an earlier version of the set, labelled the same way,
a Khmer speaker's corrections agree with \carbon{}'s transcription at 99.8.
The text that
comes with the PDFs is not usable as a reference for most of these scripts:
the PDF's own character map drops every Thai tone mark, Khmer comes out with
its subscript consonants and vowels reordered, Kannada, Malayalam and Telugu
are often set in legacy non-Unicode fonts, Burmese in Zawgyi and Arabic in
presentation forms with bidirectional control characters, tables are flattened
into disconnected columns, and most of the Hindi and Japanese text in FinePDFs
is itself the output of an OCR model.

\paragraph{Photographs.} We render each digital page into a synthetic phone
photograph: the page is folded and bent, rotated by $\pm90^\circ$ (80\%) or
tilted by up to $30^\circ$ (20\%), placed on a photographic background, and
degraded with uneven lighting, blur, noise and JPEG compression.
\Cref{fig:fphard-examples} shows ten examples.

\begin{figure}[t]
  \centering
  \includegraphics[width=\linewidth]{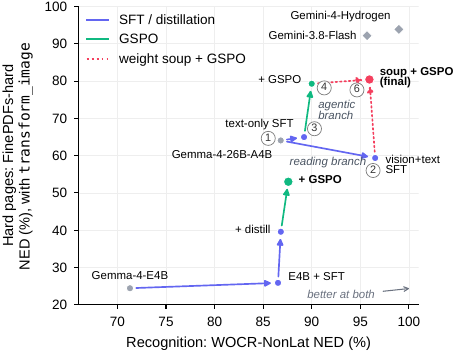}
  \caption{Recognition (\wmtnl{}) against \fphard{} with the \tool{}
  tool, as in \cref{fig:quadrant}.}
  \label{fig:quadrant-fphard}
\end{figure}

\paragraph{Results.} \Cref{tab:fphard} gives every model without and with the
tool, and \cref{fig:quadrant-fphard} plots it against recognition.
\begin{itemize}
  \item \textbf{Without the tool, open models read these pages poorly:} 40.0
    for \gemmaL{}, 52.8 for \qwen{} and 24.7 for \gemmaE{}.
  \item \textbf{The tool helps them, but not enough:} $+24.1$ for \gemmaL{}
    and $+12.4$ for \qwen{}, which both stay near 65.
  \item \textbf{Our recipe closes much of the gap:} with the tool, our final
    model reaches 80.4, $+16.3$ over \gemmaL{}, and matches \flash{} reading the
    same pages without the tool (81.5), though it stays
    below \flash{} with the tool (92.2). \gemmaE{} goes from 24.4 to 53.0 with
    the tool, level with \qwen{} without it.
  \item \textbf{The steps behave as on MDPBench} (\cref{fig:quadrant-fphard}
    vs.\ \cref{fig:quadrant}): adapting the vision tower improves recognition
    but costs hard-page reading (59.4 with the tool, against 64.1 for the base
    model), GSPO raises hard-page reading (65.0 to 79.3 for the text-only SFT
    model), and the weight soup followed by GSPO keeps both (80.4).
\end{itemize}

\begin{table}[t]
  \centering
  {\small
    \begin{tabular}{@{}lcc@{}}
      \toprule
      Model & no tool & tool \\
      \midrule
      \hydrogen{}                  & 76.9 & 93.8 \\
      \flash{}                     & 81.5 & 92.2 \\
      \qwenfull{}                      & 52.8 & 65.1 \\
      \midrule
      \gemmaEfull{}                    & 24.7 & 24.4 \\
      \quad SFT                    & 24.5 & 25.9 \\
      \quad\quad + distill         & \loss 20.6 & \gainhi 39.6 \\
      \quad\quad + GSPO            & 23.6 & \gainhi 53.0 \\
      \midrule
      \gemmaLfull{}                    & 40.0 & 64.1 \\
      \quad\smark{fph-read}SFT, text + vision     & \loss 27.4 & \loss 59.4 \\
      \quad SFT, text only         & 39.3 & 65.0 \\
      \quad\quad\smark{fph-agent}+ GSPO            & \gainmid 48.4 & \gainhi 79.3 \\
      \quad\smark{fph-soup}soup of both           & \gainlo 43.3 & \gainhi 76.3 \\
      \quad\quad + GSPO (final)    & \gainmid 48.8 & \gainhi 80.4 \\
      \bottomrule
  \end{tabular}\souplinks{fph}}
  \caption{\fphard{} (310 pages), grapheme NED, without and with the
  \tool{} tool. Shading as in \cref{tab:results}.}
  \label{tab:fphard}
\end{table}

\section{\lthard{}}
\label{app:lthard}

\begin{figure*}[t]
  \centering
  \setlength{\tabcolsep}{1.5pt}
  \begin{tabular}{@{}cccc@{}}
\ltcell{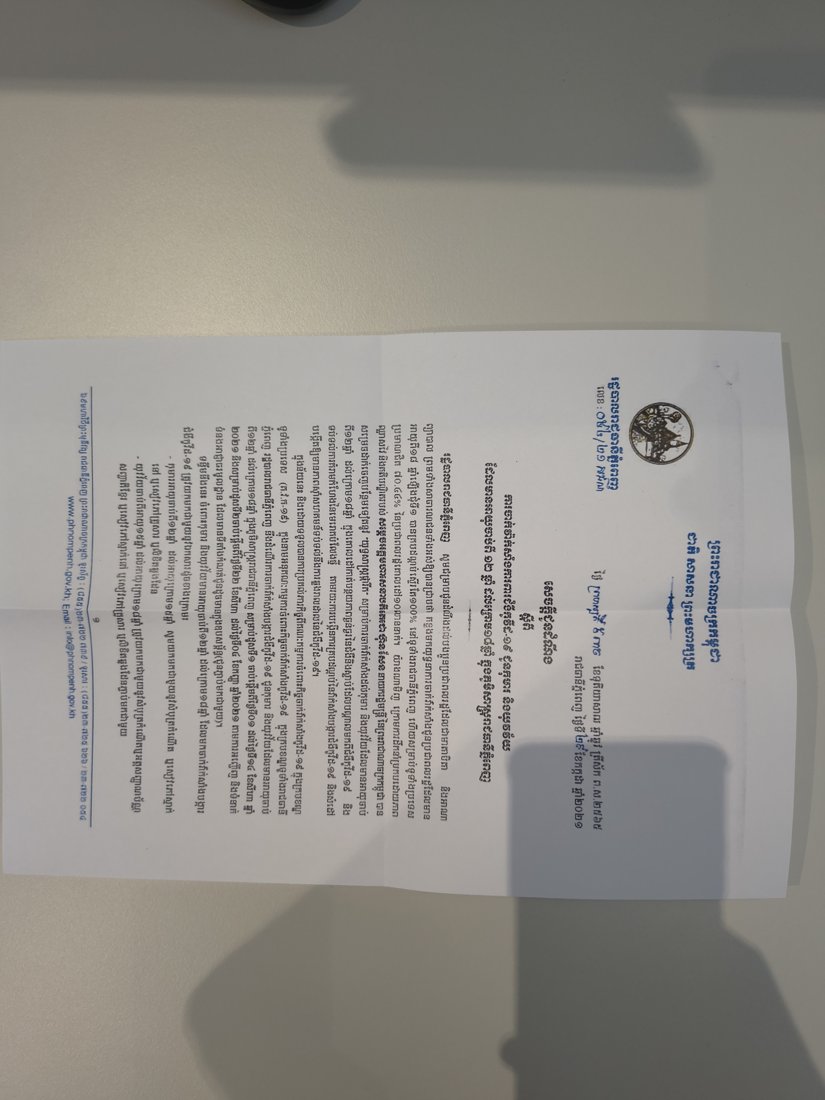}{Khmer, government document}{quarter fold, rotated +90°}{2.2k chars} &
\ltcell{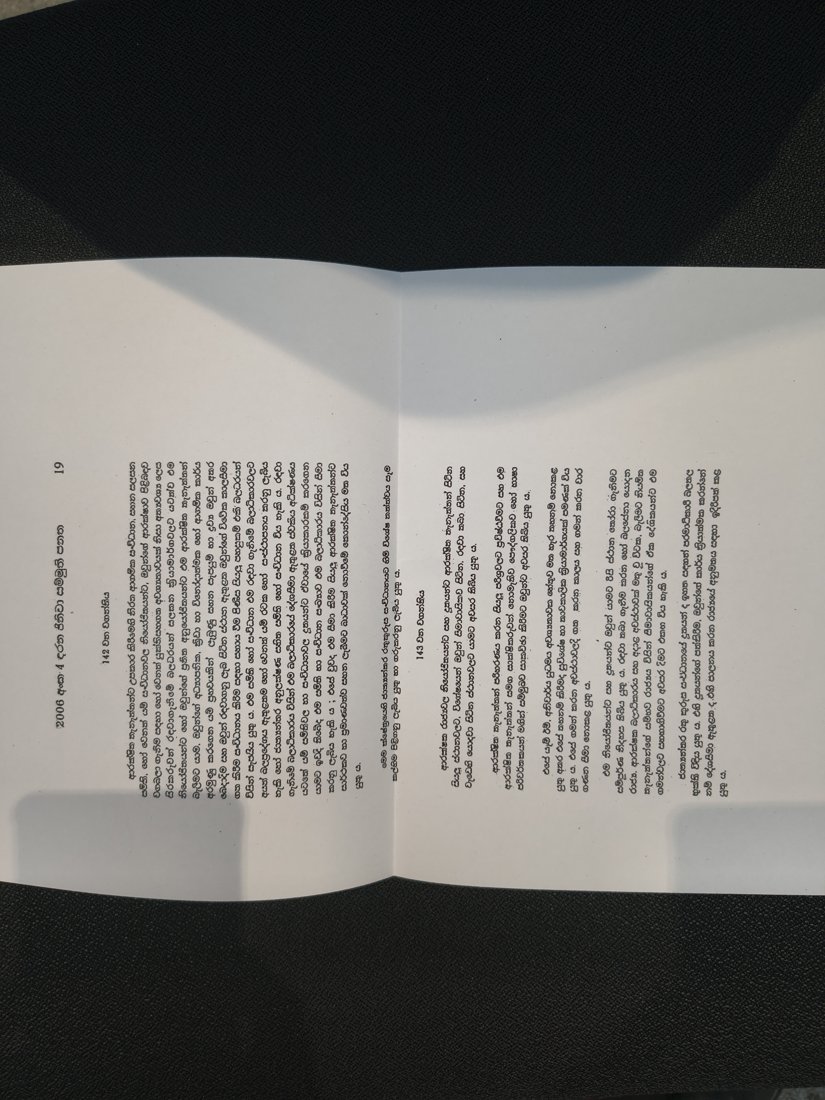}{Sinhala, Act of 2006}{half fold, rotated −90°}{2.5k chars} &
\ltcell{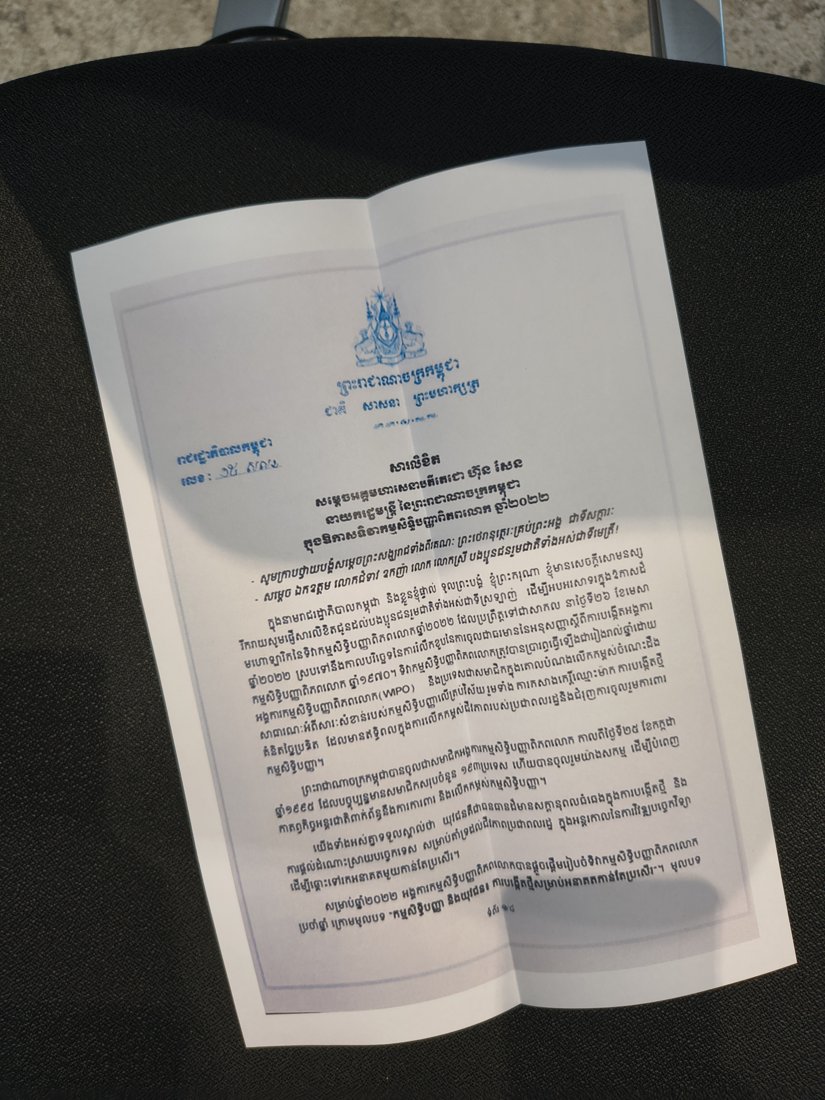}{Khmer, government document}{half fold, tilted −11°}{1.8k chars} &
\ltcell{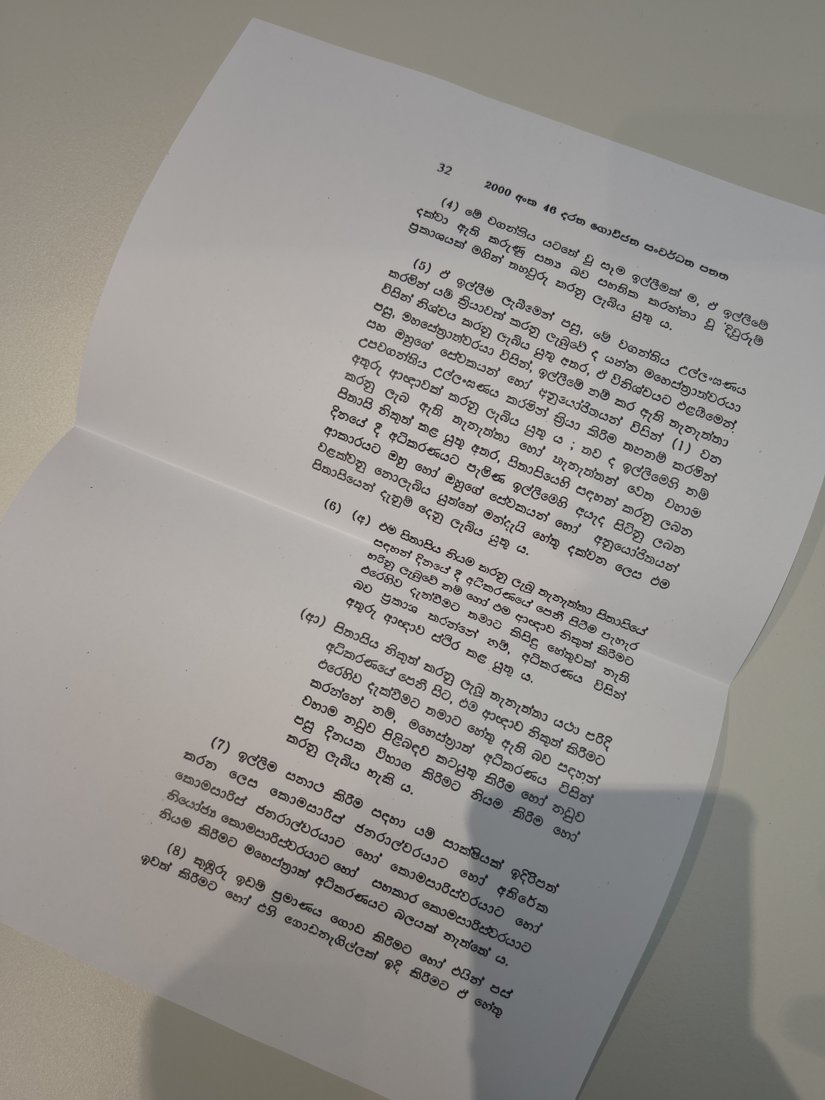}{Sinhala, Act of 2000}{half fold, tilted +21°}{1.7k chars} \\[3pt]
\end{tabular}

  \caption{\lthard{} photographs: printed Khmer and Sinhala pages, folded,
  turned by $\pm90^\circ$ or tilted, and photographed by hand.}
  \label{fig:lthard-examples}
\end{figure*}

\lthard{} has 140 pages with human transcriptions: the 60 Level-1 pages of
KHOB (Khmer government documents) and 80 test pages
of LK-Acts (Sinhala legislation). We printed each page on A4, folded it in half
or in quarters, and photographed it by hand with a phone (plain camera app),
turned by $\pm90^\circ$ (110 pages) or tilted by up to $34^\circ$ (30), in two
indoor settings, often with the photographer's shadow on the page
(\cref{fig:lthard-examples}). We check each photograph against its page by
feature matching and measure its rotation. We report the mean of the Khmer and
Sinhala scores and, for open models, the mean of two evaluation seeds.

\section{Historical pages (Churro)}
\label{app:churro}

Churro \citep{semnani2025churro} has 1,170 historical test pages, 540 printed
and 630 handwritten, which we score with its official metric (normalised
  Levenshtein similarity, macro-averaged over language clusters, after markup stripping,
lower-casing and NFKC-normalisation).
Our final model from \cref{tab:results} beats the base \gemmaL{} on both print
(69.4 $\rightarrow$ 76.9 with the tool) and handwriting (51.3 $\rightarrow$
56.5) despite seeing no handwritten or historical documents during training,
though handwriting remains well below the specialised CHURRO-3B model (69.3).

To test whether our recipe extends to historical handwriting, we
apply it to Churro: from \gemmaL{}, we train on 42.2k pages from the Churro
training split (43.5\% of the 97.2k pages used by CHURRO-3B).
We fine-tune text (rank 16, LR $1.3\cdot10^{-4}$)
and vision (rank 64, LR $2\cdot10^{-4}$) LoRAs for 2 epochs on
39.0k Churro pages (28.9k handwritten and 10.1k printed, upsampled on
low-resource languages to 45.0k rows) mixed with 1.8k tool-use replay
trajectories, average this checkpoint $0.6 / 0.4$ with the agentic-branch GSPO
model of \cref{tab:results} (the better of $0.5$ and $0.6$ on Churro's dev
split), and run 48 rounds of GSPO (LR $1.5\cdot10^{-5}$) on 3,200
additional Churro pages (2,400 printed, 800 handwritten) plus 800 synthetic hard
pages. Plain-transcription SFT damages thinking-mode stopping without the tool
(25.4 and 15.6) and still leaves 114 printed and 117 handwritten failures with
it (71.0 and 54.1); souping with the agentic branch restores most of the format
and raises the with-tool score to 78.0 and 66.5 ($+7.1$ and $+12.5$), and
post-soup GSPO reaches 80.2 on printed pages and 69.4 on handwritten pages
with the tool ($+18.6$ and $+20.0$ over no tool), matching the specialised
CHURRO-3B model, which reads each page in a single pass, under the same
harness ($+0.1$ [$-1.3$, $+1.4$] and $+0.1$ [$-1.1$, $+1.4$]).

\begin{table}[t]
  \centering
  {\small
    \setlength{\tabcolsep}{3pt}
    \begin{tabular}{@{}lcccc@{}}
      \toprule
      & \multicolumn{2}{c}{printed} & \multicolumn{2}{c}{handwritten} \\
      \cmidrule(lr){2-3}\cmidrule(lr){4-5}
      Model & no tool & tool & no tool & tool \\
      \midrule
      CHURRO-3B$^\dagger$ & 80.1 & -- & 69.3 & -- \\
      \midrule
      \gemmaLfull{}                                 & 66.9 & 69.4 & 49.0 & 51.3 \\
      \quad final (\cref{tab:results}) & \gainmid 73.5 & \gainmid 76.9 & \gainmid 55.2 & \gainmid 56.5 \\
      \addlinespace[3pt]
      \quad Churro SFT, text + vision           & \loss 25.4 & 71.0 & \loss 15.6 & \gainlo 54.1 \\
      \quad soup with agentic branch            & \loss 53.1 & \gainmid 78.0 & \loss 44.9 & \gainhi 66.5 \\
      \quad\quad + GSPO                         & \loss 61.6 & \gainhi \textbf{80.2} & 49.4 & \gainhi \textbf{69.4} \\
      \bottomrule
  \end{tabular}}
  \caption{Churro test (540 printed and 630 handwritten pages), official
    metric (normalised Levenshtein similarity,
    macro-averaged over language clusters); Gemma models with thinking and a
    128k-token budget. $^\dagger$Scored in our harness (greedy decoding,
      25k-token cap; \citet{semnani2025churro} report 82.3 and 70.1; most of
    the printed gap is dense Chinese newspapers on which it reaches the cap).
    Shading as in \cref{tab:results}, by the gain over \gemmaL{};
  bold: our best, on par with CHURRO-3B (+0.1, not significant).}
  \label{tab:churro}
\end{table}

\section{General capabilities}
\label{app:general}

\begin{table*}[t]
  \centering
  {\small
    \begin{tabular}{@{}lrcccr@{}}
      \toprule
      Benchmark & $n$ & Report & \gemmaLfull{} & Ours (final) & $\Delta$ [95\% CI] \\
      \midrule
      MMLU-Pro (2k subsample)           & 2,000 & 82.6 & 84.90 & 83.75 & {\boldmath\bfseries $-1.15$ [$-2.30$, $-0.05$]} \\
      GPQA Diamond                      &   198 & 82.3 & 82.32 & 81.31 & $-1.01$ [$-6.06$, $+4.04$] \\
      IFEval (strict, per prompt)       &   541 & 98.5 & 95.01 & 94.64 & $-0.37$ [$-2.22$, $+1.48$] \\
      MMMLU (14 languages $\times$ 200) & 2,800 & 86.3 & 84.21 & 84.43 & $+0.21$ [$-0.82$, $+1.25$] \\
      MMMU-Pro (standard-10 + vision)   & 3,460 & 73.8 & 73.01 & 71.16 & {\boldmath\bfseries $-1.85$ [$-3.03$, $-0.69$]} \\
      \bottomrule
  \end{tabular}}
  \caption{General benchmarks on \gemmaL{} vs.\ our final model, with thinking
    and a 128k-token budget (seed 1234). Report numbers are from
    \citet{gemmateam2026gemma4}. Bold deltas exclude zero under a 95\% paired
  bootstrap.}
  \label{tab:general}
\end{table*}

Adapting both the vision encoder and the language model on synthetic
transcriptions, averaging two branches, and running GSPO on OCR prompts could
degrade capabilities outside document reading. To check this, we compare our
final model against the base \gemmaL{} on five benchmarks from the Gemma~4
technical report \citep{gemmateam2026gemma4}: MMLU-Pro \citep{wang2024mmlupro}
(a category-stratified 2,000-question subsample), GPQA Diamond
\citep{rein2023gpqa} (198 questions), IFEval \citep{zhou2023ifeval} (541
prompts, strict per-prompt accuracy), MMMLU \citep{openai2024mmmlu} (200
subject-stratified questions in each of its 14 languages), and MMMU-Pro
\citep{yue2025mmmupro} (mean of its 1,730 standard 10-option and 1,730
vision-only questions). Both models run under the same harness with thinking
and a 128k-token budget (seed 1234), and we report paired bootstrap 95\%
confidence intervals.

\Cref{tab:general} shows that our recipe barely affects general performance.
Our base run closely tracks the scores reported by \citet{gemmateam2026gemma4},
except on IFEval where strict per-prompt accuracy is 95.0 against 98.5
reported (our loose instruction-level score is 97.5). Relative to the base
model, GPQA Diamond ($-1.01$), IFEval ($-0.37$) and MMMLU ($+0.21$) do not move
significantly, while MMLU-Pro drops by 1.15 points and MMMU-Pro by 1.85 points
(similar across its standard and vision settings, $-1.7$ and $-2.0$, and
$-1.67$ on the questions both models answer).

\section{Text localisation}
\label{app:bbox-capability}

\begin{table*}[t]
  \centering
  {\fontsize{8pt}{9.5pt}\selectfont
    \setlength{\tabcolsep}{3pt}
    \begin{tabular}{@{}lcccc@{}}
      \toprule
      & \multicolumn{3}{c}{VQA with position (300)} & Grounding (200) \\
      \cmidrule(lr){2-4}\cmidrule(l){5-5}
      Model & Score & Mean IoU & IoU $\geq$ 0.5 (\%) & IoU \\
      \midrule
      \gemmaLfull{} & 64.5 & 49.1 & 56.3 & 58.5 \\
      \quad\smark{bbox-read}SFT, text + vision
      & {\boldmath\bfseries $-21.4$ [$-23.9$, $-18.8$]}
      & {\boldmath\bfseries $-39.4$ [$-43.2$, $-35.6$]}
      & {\boldmath\bfseries $-49.7$ [$-55.7$, $-43.7$]}
      & {\boldmath\bfseries $-51.5$ [$-54.9$, $-48.0$]} \\
      \quad SFT, text only
      & $-0.1$ [$-2.1$, $+1.9$]
      & $+2.0$ [$-0.7$, $+4.8$]
      & $+3.0$ [$-1.3$, $+7.3$]
      & $+0.8$ [$-1.9$, $+3.6$] \\
      \quad\quad\smark{bbox-agent}+ GSPO
      & {\boldmath\bfseries $+2.4$ [$+0.8$, $+4.1$]}
      & {\boldmath\bfseries $+5.5$ [$+2.6$, $+8.5$]}
      & {\boldmath\bfseries $+6.7$ [$+2.3$, $+11.3$]}
      & $-3.0$ [$-6.2$, $+0.1$] \\
      \quad\smark{bbox-soup}soup of both
      & {\boldmath\bfseries $-2.5$ [$-4.2$, $-0.8$]}
      & {\boldmath\bfseries $-3.5$ [$-6.4$, $-0.6$]}
      & $-3.0$ [$-8.0$, $+1.7$]
      & {\boldmath\bfseries $-6.7$ [$-10.0$, $-3.6$]} \\
      \quad\quad + GSPO (final)
      & {\boldmath\bfseries $-2.2$ [$-3.9$, $-0.5$]}
      & {\boldmath\bfseries $-3.0$ [$-5.9$, $-0.1$]}
      & $-5.0$ [$-10.0$, $+0.3$]
      & {\boldmath\bfseries $-6.3$ [$-9.5$, $-3.1$]} \\
      \bottomrule
  \end{tabular}\souplinks{bbox}}
  \caption{Text localisation on OCRBench v2 (English) along our recipe, with
    thinking, a 128k-token budget and the \tool{} tool. The first row gives
    \gemmaL{}'s scores; the other rows give the paired difference to it
  [95\% CI]. Bold deltas exclude zero under a 95\% paired bootstrap.}
  \label{tab:bbox}
\end{table*}

No stage of our recipe trains the model to output coordinates: every target
is a transcription, and the only boxes the model sees are the crop arguments
of \tool{}. To check whether localisation survives, we evaluate each \gemmaL{}
model of
\cref{tab:results} on two English localisation tasks of OCRBench v2
\citep{fu2025ocrbenchv2}, scored with the official scripts. \emph{VQA with
position} (300 questions) asks for an answer and the bounding box of the text
it comes from, and scores $0.5\cdot$answer accuracy $+\,0.5\cdot$IoU;
\emph{text grounding} (200) asks for the box of a given string and scores
IoU. Boxes are $[x_1, y_1, x_2, y_2]$ normalised to $[0, 1000]$, and all
models run with thinking, a 128k-token budget and the \tool{} tool.

\Cref{tab:bbox} shows that the two branches move localisation in opposite
directions. Along the text-only branch, boxes get slightly better: GSPO
raises VQA-with-position IoU by 5.5 points over the base model, without
changing answer accuracy. Adapting the vision tower instead collapses
localisation: mean IoU falls from 49.1 to 9.8 and grounding from 58.5 to 7.0.
The boxes are well formed and in the requested order, and answer accuracy
barely moves (76\% against 80\% for the base model), but the boxes land in the
wrong place. The weight soup, which adds half of this vision update to the
base, recovers most of it ($-3.5$ IoU and $-6.7$ grounding instead of $-39.4$
and $-51.5$), and the final round of GSPO leaves it unchanged. Without the
tool the picture is the same: mean IoU and grounding go from 48.7 and 59.3 for
the base model to 10.1 and 7.5 after text + vision SFT, and to 43.6 and 52.4
for our final model.

The loss of localisation may be a symptom of the same effect that makes the
text + vision SFT model worse on hard pages (\cref{sec:results}): training
the vision encoder on transcription targets alone appears to reshape the
spatial information the language model relies on to find text, which matters
most on rotated, dense or photographed pages. We have not tested this link
directly.

\section{Replication on Qwen}
\label{app:qwen}

\begin{table*}[t]
  \centering
  \newcommand{\gr}[1]{{\color{black!50}#1}}
  {\small
    \setlength{\tabcolsep}{4pt}
    \begin{tabular}{@{}lccccc}
      \toprule
      & \multicolumn{3}{c}{Synthetic}
      & \multicolumn{2}{c}{Real, with tool\tg{tool gain}} \\
      \cmidrule(lr){2-4}\cmidrule(lr){5-6}
      Model & \wmt{} & NonLat & Glot & \test{} & \lthard{} \\
      \midrule
      \qwenfull{}                      & 90.1 & 80.5 & 75.5 & \rs{77.4}{+5.8} & \rs{15.6}{+2.0} \\
      \quad\smark{qwen-read}SFT, text + vision     & \gainmid 97.8 & \gainhi 95.8 & \gainhi 86.7 & \rs{75.9}{+2.5} & \gainhi \rs{41.8}{+8.8} \\
      \quad SFT, text only         & \gainlo 93.5 & \gainmid 87.2 & \gainlo 77.9 & \rs{78.5}{+3.3} & \gainmid \rs{22.2}{+6.0} \\
      \quad\quad\smark{qwen-agent}+ GSPO            & \gainlo 93.9 & \gainmid 87.9 & \gainlo 78.6 & \gainlo \rs{80.1}{+3.4} & \gainhi \rs{31.8}{+9.5} \\
      \quad\smark{qwen-soup}soup of both           & \gainmid 97.0 & \gainhi 94.0 & \gainmid 84.7 & \gainlo \rs{80.3}{+3.1} & \gainhi \rs{42.4}{+9.5} \\
      \quad\quad + GSPO            & \gainmid 97.1 & \gainhi 94.2 & \gainmid 84.9 & \gainlo \rs{\textbf{81.7}}{+4.0} & \gainhi \rs{\textbf{59.7}}{+17.6} \\
      \midrule
      \qwenSfull{}                     & 83.6 & 67.8 & 63.2 & \rs{61.3}{+0.9} & \rs{6.9}{+0.2} \\
      \quad our recipe             & \gainhi 95.8 & \gainhi 91.9 & \gainhi 80.4 & \gainhi \rs{\textbf{73.0}}{+5.2} & \gainhi \rs{\textbf{39.9}}{+22.5} \\
      \midrule
      \gr{\gemmaLfull{}, final}         & \gr{97.8} & \gr{95.9} & \gr{88.6} & \gr{\rs{77.9}{+10.9}} & \gr{\rs{69.5}{+43.6}} \\
      \gr{\gemmaLfull{}}                & \gr{92.7} & \gr{86.8} & \gr{82.7} & \gr{\rs{70.0}{+8.1}} & \gr{\rs{36.2}{+19.1}} \\
      \gr{\gemmaEfull{}, final}         & \gr{93.4} & \gr{87.6} & \gr{75.1} & \gr{\rs{62.3}{+7.4}} & \gr{\rs{27.1}{+17.5}} \\
      \gr{LightOnOCR-3-4B}         & \gr{86.7} & \gr{73.4} & \gr{59.4} & \gr{\makebox[2.9em][r]{75.6}\makebox[3.3em][l]{$^\dagger$}} & \gr{\makebox[2.9em][r]{1.1}\makebox[3.3em][l]{$^\dagger$}} \\
      \bottomrule
  \end{tabular}\souplinks{qwen}}
  \caption{The recipe on \qwen{} (top) and \qwenS{} (middle), laid out as
    \cref{tab:results}: synthetic benchmarks with greedy decoding, real pages
    with the \tool{} tool and the gain from it in grey. Shading is the gain
    over each block's base model. Grey, for reference: our final \gemmaL{}
    model, the base \gemmaL{}, our final \gemmaE{} model and LightOnOCR-3-4B,
    trained from \qwenS{} ($^\dagger$own prompt and decoding, no tool or
    thinking). With thinking, the Qwen models sample with their own settings
    (presence penalty 1.5); \qwen{} reads images at native resolution, up to
  10\,MP.}
  \label{tab:qwen}
\end{table*}

\subsection{\qwen{}}

To test whether the recipe transfers to another architecture, we apply it to
\qwen{}, a mixture-of-experts model with Gated-DeltaNet linear-attention
layers and a vision encoder that reads images at native resolution (up to
10\,MP in our setup). We keep the training data, GSPO pools, tool and
evaluation protocol of \gemmaL{}, and change only what the architecture
requires (\cref{app:training}).

\begin{figure}[t]
  \centering
  \includegraphics[width=\columnwidth]{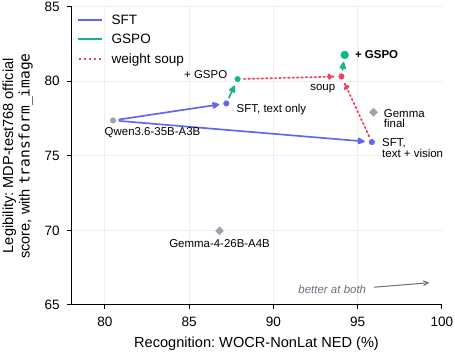}
  \caption{Recognition against legibility for the \qwen{} models of
    \cref{tab:qwen}, as in \cref{fig:quadrant}. Grey diamonds: \gemmaL{} and
  our final model trained from it.}
  \label{fig:quadrant-qwen}
\end{figure}

\Cref{tab:qwen,fig:quadrant-qwen} show that every stage behaves as it does on
\gemmaL{}. SFT including the vision tower drives recognition (\wmtnl{} 80.5 to
95.8, close to \gemmaL{}'s 96.5 from a base 6 points lower) and lifts
\lthard{} with the tool from 15.6 to 41.8, but does not help on \test{}
($-1.5$ with the tool); GSPO on the text-only SFT model improves
tool-assisted reading; the weight soup keeps most of both; and further GSPO
from the soup improves hard pages (\test{} $+1.4$ [$+0.1$, $+2.8$], \lthard{}
$+17.3$ [$+13.3$, $+21.4$]) without losing recognition (\wmtnl{} $+0.2$,
significant).

The main difference is in how hard pages are read. \qwen{} reads them much
better without the tool than \gemmaL{} (our final models: 77.7 vs.\ 67.0 on
\test{}, 42.1 vs.\ 25.9 on \lthard{}), so it gains less from the tool ($+4.0$
vs.\ $+10.9$ on \test{}, $+17.6$ vs.\ $+43.6$ on \lthard{}). With the tool,
it ends 3.8 points above our \gemmaL{} model on \test{} but below it on
\lthard{} ($-9.8$ [$-13.3$, $-6.3$]). Two reasons probably both contribute.
First, \qwen{} reads the page at native resolution, whereas \gemmaL{} sees at
most 2.6\,MP (\cref{sec:training}), so \qwen{} has less to gain from zooming
in. Second, \qwen{} is worse at detecting rotation, and so at turning pages
upright: after the recipe it ends with 84.1\% of the right-angle-rotated
\lthard{} photos upright, against 87.7\% for our final \gemmaL{} model (87.5\% vs
97.0\% on \fphard{}).

\subsection{\qwenS{}}
\label{app:qwen4b}

We also apply the recipe to a small dense model, \qwenS{}
\citep{qwen2026qwen35}. LightOnOCR-3-4B, a dedicated OCR model, is trained
from the same model \citep{lighton2026lightonocr3}, so the two compare
training recipes from the same starting point. We keep the training data,
hyperparameters, GSPO pools, tool and evaluation protocol of \qwen{}
(\cref{app:training}).

The final model reads the non-Latin languages of \wmt{} at 91.9 NED (base
67.8) and GlotOCR-24 at 80.4 (base 63.2; \cref{tab:qwen}). On real pages
with the tool, it gains 11.7 points [$+9.5$, $+13.8$] on \test{} and 33.1 on
\lthard{}. The base model gains almost nothing from the tool ($+0.9$ on
\test{}); the final model gains 5.2 [$+3.1$, $+7.3$], without the
distillation stage \gemmaE{} needs, as \qwenS{} already calls the tool,
though not to good effect.

Against LightOnOCR-3-4B, our model is 18.5 points higher on \wmtnl{}, 21.1
on GlotOCR-24 and 38.8 on \lthard{}, where LightOnOCR-3-4B reads almost
nothing. On \test{}, whose eight languages are all high-resource,
LightOnOCR-3-4B stays ahead (75.6 without the tool, against 73.0 for our model
with it and 67.8 without). Our model also beats our final \gemmaE{} model on
every benchmark, and with the tool it scores above the base \gemmaL{} with the
tool on both real-page benchmarks (73.0 vs.\ 70.0 on \test{}, 39.9 vs.\ 36.2
on \lthard{}).

\section{Extending to 75 scripts}
\label{app:glot75}

Our main recipe covers 25 scripts. To see whether it
extends further, we trained a separate \gemmaL{} model on 75 of GlotOCR's
158 scripts (Glot-75), those for which we found enough public web and
Wikipedia text: Adlm, Aghb, Arab, Armn, Avst, Bali, Beng, Bopo, Brah, Brai,
Bugi, Cakm, Cans, Cher, Copt, Cyrl, Deva, Dsrt, Egyp, Ethi, Geor, Glag, Goth,
Gran, Grek, Gujr, Guru, Hang, Hani, Hebr, Hung, Ital, Java, Jpan, Kali, Khar,
Khmr, Knda, Kthi, Lana, Laoo, Latn, Lepc, Limb, Lisu, Mlym, Mong, Mtei, Mymr,
Newa, Nkoo, Olck, Orya, Rohg, Runr, Shaw, Sinh, Sund, Sylo, Syrc, Talu, Taml,
Tang, Tavt, Telu, Tfng, Tglg, Thaa, Thai, Tibt, Ugar, Vaii, Wara, Xsux and Yiii
(ISO 15924). We render 1,000 synthetic pages per script (75k pages) with
our training renderer, from text with no overlap with GlotOCR, and train the
reading branch's text + vision LoRA on them, mixed with 47.5k examples of the
reading branch's data (replay) and 12k pages in minority languages written in
major scripts (e.g.\ Shan in Myanmar script, Kurdish in Arabic script). We
evaluate on all 158 GlotOCR scripts and count a script as read when its NED is
at least 50 (\cref{tab:glot75}).

\begin{figure}[t]
  \centering
  \includegraphics[width=\columnwidth]{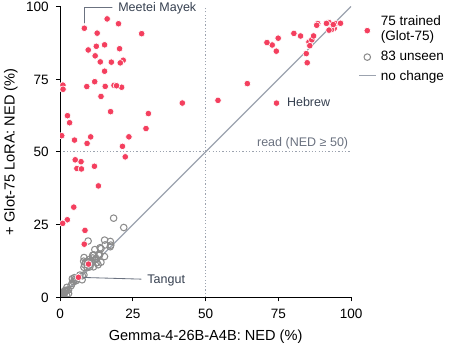}
  \caption{Per-script GlotOCR NED of \gemmaL{} ($x$) and of the Glot-75
    LoRA model ($y$). Trained scripts (red) rise above the diagonal: 36
    cross the reading bar of 50, none drops below it, and Hebrew loses most
    (74 to 67), to script confusion. The 83 unseen scripts (grey) stay near
  the diagonal, all below 30.}
  \label{fig:glot75}
\end{figure}

\paragraph{The recipe extends to the scripts it trains on.} Glot-75 NED rises
from 36.7 to 70.5, and the model reads 61 of the 75 scripts instead of the base model's 25
(\cref{fig:glot75}). The 83 scripts absent from training stay near 7: none is
learned without data.

\paragraph{Script confusion arises.} Each new script can attract
text from look-alike scripts: the model writes fluent text in the wrong
script (Thai as Lao, Urdu as Syriac, Hebrew as Kharoshthi). Trained on Glot-75
pages alone, \gemmaE{} loses 42 points on Thai and 27 on Devanagari. Replay prevents
most of this; the remaining confusions come mostly from minority languages
in a major script, and pages in such languages cut wrong-script lines on 8
major scripts from 81 to 55 of 799 (base: 5).

\paragraph{Adapter capacity is not the bottleneck.} LoRA rank 64 does no better
than rank 16 (69.9 vs.\ 70.5 Glot-75 NED), and on \gemmaE{} full fine-tuning does no
better than LoRA (54 vs.\ 58 scripts read). Format matters more: trained on
single-line crops of the same text instead of pages, \gemmaE{} reads 72
scripts instead of 58, although part of this gain likely comes from matching
GlotOCR, which is itself made of line crops.

\paragraph{Why our main model stays at 25 scripts.} New scripts only show at the
adapter's full strength: Glot-75 NED is 53.8 at $\alpha=20$, the scale at which
we serve the reading branch, and 70.5 at the training scale $\alpha=32$ (35
against 61 scripts read). At $\alpha=32$, the model scores 7.2 points lower on
\dev{} than at $\alpha=12$, as it carries the synthetic page format
onto real documents. Reading 75 scripts and reading hard pages pull apart in
one adapter; we leave combining them to future work.

\begin{table}[t]
  \centering
  {\small
    \setlength{\tabcolsep}{2.5pt}
    \begin{tabular}{@{}lcccc@{}}
      \toprule
      Model & Glot-75 & Read & Unseen-83 & Glot-24 \\
      \midrule
      \gemmaLfull{}                       & 36.7 & 25 & 6.8 & 82.7 \\
      \quad + Glot-75 LoRA             & 70.5 & 61 & 7.9 & 86.8 \\
      \midrule
      \gemmaEfull{}                       & 27.2 & 17 & 6.1 & 61.2 \\
      \quad + Glot-75 pages            & 61.4 & 58 & 7.4 & 68.0 \\
      \quad + Glot-75 line crops       & 79.5 & 72 & 8.4 & 77.6 \\
      \bottomrule
  \end{tabular}}
  \caption{Training on 75 scripts, scored on all 158 GlotOCR scripts (grapheme
    NED, greedy). Glot-75: the 75 trained scripts; Read: how many of them
    reach NED $\geq$ 50; Unseen-83: the other GlotOCR scripts; Glot-24: the
    GlotOCR-24 subset of \cref{tab:results}. \gemmaL{} rows add replay and minority-language
  pages; \gemmaE{} rows train on Glot-75 data only, 75k images each.}
  \label{tab:glot75}
\end{table}

\section{Controls}
\label{app:controls}

\begin{table*}[t]
  \centering
  {\small
    \setlength{\tabcolsep}{4pt}
    \begin{tabular}{@{}lccccccc@{}}
      \toprule
      & \multicolumn{3}{c}{Synthetic} & \multicolumn{2}{c}{\test{}} & \multicolumn{2}{c}{\fphard{}} \\
      \cmidrule(lr){2-4}\cmidrule(lr){5-6}\cmidrule(l){7-8}
      Model & NonLat & Tail-5 & Glot & no tool & tool & no tool & tool \\
      \midrule
      \gemmaLfull{}                                 & 86.8 & 66.0 & 82.7 & 61.8 & 70.0 & 40.0 & 64.1 \\
      \quad SFT, text + vision (reading branch)  & 96.5 & 93.2 & 88.1 & 58.6 & 66.5 & 27.4 & 59.4 \\
      \quad soup + GSPO (final)                  & 95.9 & 89.7 & 88.6 & 67.0 & 77.9 & 48.8 & 80.4 \\
      \quad\quad same, GSPO seed 1               & 95.9 & 89.7 & 88.4 & 66.3 & 78.0 & 47.9 & 80.2 \\
      \midrule
      \multicolumn{8}{@{}l}{\emph{Controls: one change to the recipe}} \\
      \quad reading branch, vision tower frozen  & 93.0 & 79.8 & 85.6 & 63.3 & 69.7 & 35.9 & 64.8 \\
      \quad reading branch + hard pages in SFT   & 96.7 & 93.7 & 88.1 & 59.5 & 65.2 & 35.8 & 54.3 \\
      \quad reading branch + GSPO, no soup       & 96.6 & 93.4 & 88.0 & 59.9 & 68.5 & 30.3 & 67.7 \\
      \quad\quad same, budget-matched (126 rounds) & 96.7 & 93.4 & 87.9 & 60.8 & 71.3 & 35.9 & 73.0 \\
      \quad soup without the agentic branch      & 95.2 & 89.0 & 88.1 & 63.8 & 71.4 & 39.1 & 67.9 \\
      \bottomrule
  \end{tabular}}
  \caption{Controls (\cref{sec:results}): our recipe (top) and variants
    that each change one thing (bottom). ``Seed 1'': our final GSPO stage
    rerun with another seed. ``Vision tower frozen'': the reading
    branch's second step (the full mix, 17,814 steps at LR $3\cdot10^{-4}$) as
    a text-only LoRA on the unmodified vision tower (the first step
    contributes only its vision adapter: its text adapter is discarded). ``Hard pages in
    SFT'': the reading branch with the 7,350 GSPO pool pages added to its SFT
    data. ``+ GSPO, no
    soup'': our final GSPO stage (same pool and 3,072 pages) run from the
    reading branch instead of the soup; ``budget-matched'' continues it for
    as many GSPO rounds, on the same pages, as our final model's lineage.
    ``Soup without the agentic branch'': the soup minus the agentic branch's
    update, i.e.\ half the reading branch's vision and text updates. Synthetic benchmarks (NonLat and Glot
    as in \cref{tab:results}): greedy decoding, grapheme NED; real pages:
    thinking, a 128k-token budget, without and with the \tool{} tool
    (\test{}: official MDPBench score; \fphard{}: grapheme NED). Tail-5: Khmer,
  Amharic, Burmese, Lao and Sinhala on \wmt{}.}
  \label{tab:controls}
\end{table*}

\Cref{tab:controls} gives the two controls of \cref{sec:results} in full,
and six more:
\begin{itemize}
  \item \textbf{Budget-matched GSPO.} The no-soup control has 48 GSPO
    rounds, against 126 in our final model's lineage (78 in the agentic
    branch, 48 after the soup). We continue it with the agentic branch's two
    GSPO stages (30 rounds on its first pool, 48 on its second), so that it
    trains on the same pages for as many rounds as our final model, though
    with its third pool first. It gains
    2.8 points on \test{} with the tool (71.3), but stays 6.6 [$-7.8$,
    $-5.3$] below our final model (\fphard{}: $-7.4$ [$-9.6$, $-5.2$]).
  \item \textbf{Soup without the agentic branch.} The soup halves the reading
    branch's vision update, while the no-soup control keeps it whole, so
    halving alone could explain the soup's legibility. Without the agentic
    branch's update, the soup reads hard pages about as well as the base
    model (with the tool: \test{} $+1.5$ [$0.0$, $+3.0$], \fphard{} $+3.8$
    [$-0.1$, $+7.6$]); the agentic branch's update adds 4.6 [$+3.2$, $+6.0$]
    and 8.4 [$+5.0$, $+11.8$] points.
  \item \textbf{Hard pages in the reading branch.} We add the 7,350 pool
    pages drawn by all of our final model's GSPO stages, as transcriptions,
    to both SFT steps of the reading branch. Recognition is unchanged, and
    reading \fphard{} without the tool improves (+8.4 [+5.5, +11.3]), but
    not with the tool: on \test{} it scores 65.2 ($-1.4$ [$-3.0$, $+0.3$])
    and on \fphard{} 54.3 ($-5.1$ [$-9.3$, $-1.0$]), 12.7 and 26.2 points
    below our final model.
  \item \textbf{GSPO without the tool.} Our final model gains 5.2 points
    on \test{} without the tool, but 3.6 of these come from the 75 pages on
    which the base model returns no answer (it loops in its thinking until
    the length cap); on the pages both models answer, it gains 2.0 points
    [+1.0, +3.0]. With the tool, it gains 4.9 points [+3.7, +6.1] on the
    pages both models answer. To separate GSPO from the tool, we run the
    agentic branch's second GSPO stage from the text-only SFT model twice,
    on the same 3,072 pages and rounds, with and without the tool in the
    rollouts. GSPO without the tool gains as much on \test{} without the
    tool (66.3 vs.\ 65.2; $+1.0$ [$+0.1$, $+2.0$]), so most of what GSPO
    buys without the tool does not depend on the tool. Training with the
    tool adds 2.0 points [+0.8, +3.3] on \test{} with the tool (76.3 vs.\
    74.3), and on \fphard{} 6.7 [+4.0, +9.4] with the tool and 2.3 [+0.0,
    +4.7] without it (rotated pages turned upright: 95\% vs.\ 90\%).
  \item \textbf{Non-agentic rotation and tiling.} To test whether external
    preprocessing replaces the agent loop (RQ2), we evaluate single-turn
    $2\times 2$ high-resolution tiling (the oriented full page followed by four
    5\%-overlapping quadrant crops, 5 images per page, no tool) on \test{}
    after either an off-the-shelf 4-way orientation classifier
    (\texttt{PP-LCNet\_x1\_0\_doc\_ori}; 86.4\% accuracy on upright pages,
    75.0\% on rotated) or oracle 4-way rotation from MDPBench's tags. With
    \texttt{PP-LCNet} and $2\times 2$ tiling, all three models trail their own
    tool arms (base 66.5 vs.\ 70.0, reading branch 63.4 vs.\ 66.5, and our
    final model 70.7 vs.\ 77.9, $-7.2$ [$-9.1$, $-5.4$]); rotating without tiling does not
    move base (62.1) or the reading branch (59.3). Most of the loss comes from
    mis-rotated upright pages (77 pages, where our final model drops to 24.8
    vs.\ 72.3 with the tool) and oblique photos (44.0 vs.\ 62.6). With oracle
    4-way rotation and $2\times 2$ tiling, the base model reaches 74.9 (still
      3.1 below our final model with the tool, confirming that
    RL adds gains beyond rotation and resolution) while our final model
    reaches 78.9, statistically tied with its own tool arm ($+0.9$ [$-0.1$,
      $+2.0$]; ahead on right-angle rotations, 80.0 vs.\ 75.3, behind on oblique
    photos, 54.1 vs.\ 62.6). An off-the-shelf rotation-and-tiling pipeline does
    not replace the agent loop, and the trained agent matches an oracle 4-way
    pipeline without ground-truth orientation.
  \item \textbf{Seeds.} Rerunning our final GSPO stage with another seed
    (other pages, rollouts and update order) gives 78.0 on \test{} with the
    tool ($+0.1$ [$-0.9$, $+1.1$] over our final model) and 80.2 on
    \fphard{} (80.4). Over three decoding seeds on \test{} with the tool, the
    soup costs 0.9, 1.6 and 1.7 points and the final GSPO stage adds 1.9,
    2.2 and 2.2 (all significant but the first); our final model varies by
    at most 0.5 points.
\end{itemize}

\section{Training details}
\label{app:training}

\paragraph{Reading branch (\gemmaL{}).}
We fine-tune with LoRA on both towers, in two steps. First, rank 16
($\alpha=32$) on every attention and dense MLP projection of the language model
(the router and routed experts stay frozen) and rank 64 ($\alpha=64$) on the
attention and MLP projections of the vision encoder, for 3 epochs on the page
transcriptions (16,821 steps at batch 8; AdamW, cosine schedule, 10\% warmup;
text LR $10^{-3}$, vision $4\cdot10^{-4}$). At this text learning rate,
right-to-left scripts lose accuracy, so we then merge the vision adapter at
full scale, freeze the vision tower and train a fresh rank-16 text adapter
($\alpha=32$) for 3 epochs on the full mix, thinking traces included, at LR
$3\cdot10^{-4}$ (17,814 steps). We serve it at $\alpha=20$. The LaTeX pages
have randomised page size and orientation, 1--3 columns, 8--14\,pt text,
headings, lists and tables; headings and lists are transcribed as Markdown,
and tables as HTML. The 44.9k page
transcriptions cover 26 languages: Bengali (4,000 pages); Kannada, Khmer,
Malayalam and Telugu (3,600 each); Amharic, Burmese, Lao and Sinhala (1,800);
Simplified and Traditional Chinese, English, Japanese, Korean and Russian
(1,500, of which 500 from NVIDIA); Gujarati, Hindi, Thai and Urdu (1,000); and
Arabic, Armenian, Georgian, Hebrew, Persian, Punjabi and Tamil (900).

\paragraph{Agentic branch (\gemmaL{}).}
Below, a round is one GSPO iteration (\cref{sec:training}): 64 pages with 8
trajectories each. The starting SFT model is a text-only LoRA trained on 18k
synthetic pages and served at $\alpha=12$, the scale at which GSPO trains it.
In the first pool (1,206 pages, 30 rounds), rotated pages are turned by a right
angle (75\%) or tilted by 10--35$^\circ$ (25\%); photographed pages fill
35--65\% of a photo, with folds, perspective, uneven lighting, blur and noise;
dense pages have 3--5 columns on A3 or are two-page spreads. We then continue
for 48 rounds on 3,072 of the 3,096 pages of a fresh, harder pool, with
table-heavy pages as a fifth stratum, photographed pages filling 65--90\% of the
frame, and only dense pages of at least 4,000 characters (278 optimiser steps
in total, LR $2\cdot10^{-5}$). GSPO from the soup trains the soup's rank-32
text adapter directly ($\alpha=32$, on the soup's vision tower) for 48 rounds
on 3,072 pages of a third pool of 5,328 (156 optimiser steps, LR
$1.5\cdot10^{-5}$).

\paragraph{GSPO details.} Rollouts use the evaluation sampler (temperature 1,
top-$k$ 64, top-$p$ 0.95) and stop at 24,576 tokens per request.
The reward is NED (0–1) minus 0.01 per tool call.
Groups whose rewards have a standard deviation of at most 0.02 are dropped;
the advantage is the reward minus its group mean, divided by one scale for the whole round.
The loss covers the tokens the model generated, not the tool results and
images in its context, and each round's sequences are used once. The trainer
optimises the policy renormalised over the tokens that the sampler keeps,
recomputing that set from its own logits; a sampled token that falls just
outside it, where the trainer's and vLLM's logits disagree, is added to it.
The sequence ratio compares the policy with the round's starting policy, which
the trainer computes before the update: it is the geometric mean of the token
ratios over the generated tokens. We clip it to $[1-3\cdot10^{-3},
1+4\cdot10^{-3}]$, about $10\times$ wider than \citet{zheng2025gspo}, because
MoE routing noise alone moves it by about $3\cdot10^{-3}$. A per-token
importance weight, the ratio of the trainer's to vLLM's probability truncated
at 2, corrects for the remaining mismatch between the two. There is no KL
penalty; the loss is summed over tokens and divided by a constant rather than
by sequence length, and the optimiser state carries over between rounds, at a
constant learning rate.

\paragraph{\gemmaE{}.}
Stage 1 is a single rank-16 LoRA on both towers (2 epochs, LR
$3\cdot10^{-4}$ for both), merged into the model at $\alpha=12$ before stage 2.
Stage 2 trains a fresh LoRA
on the distilled trajectories (2 epochs, 540 steps, LR $2\cdot10^{-4}$),
served at $\alpha=16$, half its training scale. Stage 3 runs the same 48 GSPO
rounds on the harder pool as \gemmaL{}, from the stage-2 adapter at
$\alpha=16$ (96 optimiser steps, LR $1.5\cdot10^{-5}$, i.e.\ the same LR
$\times\,\alpha/r$ as for \gemmaL{}).

\paragraph{\qwen{}.}
Text LoRA adapters cover the attention, Gated-DeltaNet and shared-expert
projections (routed experts stay frozen), and the model is sharded with FSDP2
across 8 GPUs. The reading branch follows \gemmaL{}'s two steps (vision rank
64 + text rank 16, then a fresh text adapter on the full mix), with text LR
$3\cdot10^{-4}$ and then $2\cdot10^{-4}$, since $10^{-3}$ diverges; we serve it
at $\alpha=20$. The text-only SFT model trains for 2 epochs at LR $10^{-4}$
and is served at $\alpha=12$. The agentic branch runs only the 48 GSPO rounds on
the harder pool (LR $2\cdot10^{-5}$), and the soup takes its round-30
checkpoint, the best on \dev{}. GSPO from the soup runs 48 rounds at LR
$1.5\cdot10^{-5}$, as for \gemmaL{}. Rollouts use \qwen{}'s sampler
(top-$k$ 20, top-$p$ 0.95, presence penalty 1.5), which the trainer
reproduces, presence penalty included.

\paragraph{Compute.} Every training and evaluation job runs on 8 NVIDIA H100
GPUs. Our \gemmaL{} recipe takes about 840 GPU-hours: 230 for the reading
branch, 370 for the agentic branch and 240 for GSPO from the soup. Overall,
the computation for this paper, including exploration, ablations and
evaluation, totalled about 10,000 GPU-hours on H100s. We train with PyTorch,
Hugging Face Transformers, PEFT and Accelerate, and run GSPO rollouts and all
evaluations with vLLM.

\section{Prompts}
\label{app:prompts}

\fvset{fontsize={\fontsize{8}{9.5}\selectfont}, breaklines, breaksymbolleft={}, breakindent=1em,
frame=single, framerule=0.3pt, rulecolor=\color{black!30}, framesep=3pt}

Each benchmark uses one fixed prompt, the same for every model we
evaluate.\footnote{Except the specialised OCR models, which use their own
  prompts: CHURRO-3B (\cref{app:churro}), HunyuanOCR-1.5 and LightOnOCR-3-4B
(\cref{tab:results}).} Our training data uses three other prompts, none of
which is an evaluation prompt (a unit test checks this), so the instruction our
models see at test time never appears in training. Only the tool paragraph is
the same in training and evaluation.

\paragraph{Evaluation.} \wmt{}, KHOB and LK-Acts use the page prompt; MDPBench,
\fphard{} and \lthard{} use the MDPBench prompt; GlotOCR, Fidel and the Burmese
lines use the line prompt; Churro uses its own prompt.

\paragraph{Decoding.} Without thinking (\wmt{}, GlotOCR and the real-document
sets of \cref{tab:realdoc}), we decode greedily with a repetition penalty of
1.10 and a frequency penalty of 0.05, up to 16k output tokens. With thinking
and the 128k-token budget, Gemma models sample with temperature 1, top-$k$ 64
and top-$p$ 0.95, and \qwen{} with temperature 1, top-$k$ 20, top-$p$ 0.95
and a presence penalty of 1.5, as their model cards recommend; each request
can generate up to 48k tokens. The Gemini models keep their default thinking
on every benchmark, and HunyuanOCR-1.5 and LightOnOCR-3-4B use their model
cards' decoding.

\begin{Verbatim}[label={\textrm{\fontsize{8}{9.5}\selectfont\color{black!75} Page prompt: \wmt{}, KHOB, LK-Acts}}]
You are an advanced multilingual OCR engine. Your goal is to transcribe the content of this document page with high fidelity. Rules:

1. Transcribe text exactly as it appears on the page, in the original language. Do not translate, summarize, or correct original spelling errors.

2. Layout: Use Markdown to preserve the visual structure (headers, paragraphs, bulleted and numbered lists) in human reading order.

3. Tables: Use HTML tags (e.g., <table>, <tr>, <th>, <td>) to render tables found in the text.

4. Output Only: Output the transcribed text directly without any comment or conversation filler.
\end{Verbatim}
\begin{Verbatim}[label={\textrm{\fontsize{8}{9.5}\selectfont\color{black!75} MDPBench prompt: MDPBench, \fphard{}, \lthard{}}}]
You are an advanced hybrid OCR engine capable of processing multilingual text mixed with mathematical notation. Your goal is to transcribe the content with high fidelity. Strict Rules:

1. Multilingual Precision: Transcribe text exactly as it appears in the original language. Do not translate, summarize, or correct original spelling errors.

2. Math Formatting: Identify all mathematical expressions and convert them into LaTeX.

3. Inline Math: Use single dollar signs ($x$) for inline math (formulas within a sentence).

4. Display Math: Use double dollar signs ($$x$$) for display math (standalone formulas on their own lines).

5. Layout & Structure: Use Markdown to preserve the visual structure (headers, paragraphs, lists).

6. Table Formatting: Use HTML tags (e.g., <table>, <tr>, <th>, <td>) to generate any tables found in the text.

7. Output Only: Output the transcribed text directly without any conversational filler.
\end{Verbatim}
\begin{Verbatim}[label={\textrm{\fontsize{8}{9.5}\selectfont\color{black!75} Line prompt: GlotOCR, Fidel, Burmese lines}}]
Transcribe the text in the image exactly as it appears. Output only the transcribed text, with no tags, commentary, or explanation.
\end{Verbatim}
\begin{Verbatim}[label={\textrm{\fontsize{8}{9.5}\selectfont\color{black!75} Churro prompt}}]
You are an expert in diplomatic transcription of historical documents from various languages. Your task is to extract the full text from a given page. Only output the transcribed text between <answer> and </answer> tags.
Follow these instructions:
1. You will be provided with a scanned document page.
2. Perform transcription on the entirety of the page, converting all visible text into the following format. Include handwritten and print text, if any. Include tables, captions, headers, main text and all other visible text.
3. If you encounter any non-text elements, simply skip them without attempting to describe them.
4. Do not modernize or standardize the text. For example, if the transcription is using “U+017F” instead of “s” or “U+0430” instead of “a”, keep it that way.
5. When you come across text in languages other than English, transcribe it as accurately as possible without translation.
6. Output the OCR result in the following format:
<answer>
extracted text here
</answer>
Remember, your goal is to accurately transcribe the text from the scanned page as much as possible. Process the entire page, even if it contains a large amount of text, and provide clear, well-formatted output. Pay attention to the appropriate reading order and layout of the text.
\end{Verbatim}

\paragraph{Tool use.} With the tool, the paragraph below follows the benchmark
prompt, with \texttt{\{rules\}} set to the range of the prompt's numbered rules
(1--4 for the page prompt, 1--7 for the MDPBench prompt, 1--6 for Churro;
training prompts have no numbered rules, so there it reads ``above''). A call
is executed only while the next prompt still leaves 16k tokens of the
128k-token budget free and the page stays within 64 images; otherwise, and
before the 40th request, the model receives the final-answer message instead
of further tool results. The tool is declared with the description below;
\cref{sec:training} lists its arguments. It uses Pillow: rotation expands the
canvas and fills the new corners with white, autocontrast cuts 0.5\% of the
histogram at each end, and sharpening is an unsharp mask (radius 1.5, 150\%,
threshold 2).

\begin{Verbatim}[label={\textrm{\fontsize{8}{9.5}\selectfont\color{black!75} Tool paragraph, appended to the benchmark prompt}}]
You also have access to the `transform_image` tool (`source_image_id="original"`, or `"img_1"`, `"img_2"`, ...).
Guidelines for using `transform_image`:
1. If `"original"` is rotated sideways (90°/270°), upside-down (180°), or tilted, call `transform_image` with `rotate_deg` (90, 180, or 270; for tilted text, the tilt angle, e.g. 45 or -30) so you can read it upright.
2. If the page has dense/small text, multiple columns, tables, shadows, or creases, call `transform_image` (you can emit 2–3 `transform_image` calls in a single turn, e.g. top half `ymin=0, xmin=0, ymax=520, xmax=1000` and bottom half `ymin=480, xmin=0, ymax=1000, xmax=1000` with `autocontrast=True, sharpen=True`) to inspect the text at high resolution before transcribing.
3. Once you have inspected the necessary regions, output ONLY the complete, final transcription of the entire document page following Rules {rules} above (no conversational preamble). Do NOT wrap regular multi-column prose into Markdown/HTML tables; only use `<table>` for genuine tables.
\end{Verbatim}
\begin{Verbatim}[label={\textrm{\fontsize{8}{9.5}\selectfont\color{black!75} Final-answer message}}]
You have used all available `transform_image` calls. Do not call any more tools. Using the original image and the transformed views above, output ONLY the complete, final transcription of the entire document page following Rules {rules}.
\end{Verbatim}
\begin{Verbatim}[label={\textrm{\fontsize{8}{9.5}\selectfont\color{black!75} Tool declaration}}]
transform_image: Applies geometric and photometric transforms to an image and returns the resulting image to inspect. Order of operations: (1) load `source_image_id` ('original', 'img_1', 'img_2', ...), (2) rotate counter-clockwise by `rotate_deg` (90, 180, or 270 for sideways or upside-down pages; any angle, e.g. 45 or -30, to straighten tilted text), (3) crop to normalized box `[ymin, xmin, ymax, xmax]` in [0, 1000] coordinates (0, 0, 1000, 1000 = full image), (4) apply `autocontrast`, `contrast_factor`, and `sharpen`.

source_image_id (string): ID of image to transform: 'original' or a previously returned 'img_1', 'img_2', etc.
rotate_deg (integer): Counter-clockwise rotation in degrees (negative = clockwise): 90, 180, or 270 for sideways or upside-down pages; any angle to straighten tilted text.
ymin (integer): Top edge in normalized [0, 1000] coordinates (default 0).
xmin (integer): Left edge in normalized [0, 1000] coordinates (default 0).
ymax (integer): Bottom edge in normalized [0, 1000] coordinates (default 1000).
xmax (integer): Right edge in normalized [0, 1000] coordinates (default 1000).
autocontrast (boolean): Whether to apply histogram autocontrast (useful for shadowed/underexposed photos).
contrast_factor (number): Contrast multiplier (1.0 = unchanged, 1.4 = boost contrast).
sharpen (boolean): Whether to apply unsharp mask sharpening (useful for small/blurred text).
\end{Verbatim}

For the localisation questions of \cref{app:bbox-capability}, the question
replaces the benchmark prompt and the tool paragraph becomes the one below.
Without the tool, the question is followed by the answer-format sentence alone.

\begin{Verbatim}[label={\textrm{\fontsize{8}{9.5}\selectfont\color{black!75} Tool paragraph for questions (OCRBench v2)}}]
You also have access to the `transform_image` tool (`source_image_id="original"`, or `"img_1"`, `"img_2"`, ...).
Guidelines for using `transform_image`:
1. If `"original"` is rotated sideways (90°/270°), upside-down (180°), or tilted, call `transform_image` with `rotate_deg` (90, 180, or 270; for tilted text, the tilt angle, e.g. 45 or -30) so you can read it upright.
2. If the text you need is small, dense, blurred, low-contrast, or in a cluttered region, call `transform_image` to crop and zoom into that region (you can emit 2–3 `transform_image` calls in a single turn, optionally with `autocontrast=True, sharpen=True`) and read it at high resolution before answering.
3. Any coordinates or bounding boxes you are asked to output refer to the original image, not to a transformed view.
4. Once you have inspected what you need, output ONLY the final answer to the question above, in the format it asks for (no conversational preamble).
\end{Verbatim}
\begin{Verbatim}[label={\textrm{\fontsize{8}{9.5}\selectfont\color{black!75} Answer-format sentence, without the tool}}]
Output ONLY the final answer to the question above, in the format it asks for (no conversational preamble).
\end{Verbatim}

\paragraph{Training.} Each training page, for SFT and for GSPO, gets one of the
three prompts below, drawn with probabilities 0.45, 0.45 and 0.1. With the
third, Markdown headings, bullets and HTML table tags are stripped from the
target transcription. Tool-use traces and GSPO rollouts append the tool
paragraph above.

\begin{Verbatim}[label={\textrm{\fontsize{8}{9.5}\selectfont\color{black!75} Training prompt 1 (p = 0.45)}}]
Read this document image and return its full transcription in human reading order:
- Keep the original script, language, and exact spelling without translating or correcting errors.
- Format document structure (headings, paragraphs, and lists) as Markdown.
- Render any tables using HTML tags (<table>, <tr>, <th>, <td>).
- Write inline equations as $...$ and standalone equations as $$...$$ in LaTeX.
- Return only the transcribed content with no introduction or commentary.
\end{Verbatim}
\begin{Verbatim}[label={\textrm{\fontsize{8}{9.5}\selectfont\color{black!75} Training prompt 2 (p = 0.45)}}]
Extract all visible text from this page image in reading order, preserving the original language and orthography verbatim. Represent headings, paragraphs, and lists in Markdown, format tables as HTML (<table>, <tr>, <th>, <td>), and write mathematical expressions in LaTeX ($...$ inline, $$...$$ display). Reply with the raw transcription only.
\end{Verbatim}
\begin{Verbatim}[label={\textrm{\fontsize{8}{9.5}\selectfont\color{black!75} Training prompt 3, plain-text targets (p = 0.1)}}]
Read all visible text from this page in natural reading order, keeping the original language and characters verbatim. Output plain text only, without Markdown syntax, HTML table tags, or extra commentary.
\end{Verbatim}

\end{document}